# Agentic Data Quality Control for Geospatial In-Situ Time Series

Patrick Ebel[1]*, Oleg Zlydenko[1], Amitay Sicherman[1], Justin Ginnetti[1], Frederik Kratzert[1], Grey Nearing[1], Gila Loike[1], Deborah Cohen[1], Shmulik Fronman[1], Reuven Sayag[1], Avinatan Hassidim[1], Yossi Matias[1], Martin Gauch[1]

[1] Google Research

* pwjebel@google.com

## Abstract

Global in-situ sensor networks provide essential observations for environmental modeling and forecasting, yet station records suffer from diverse quality defects requiring careful preprocessing. Here we introduce an unsupervised two-stage detect-and-classify pipeline for automated quality control in geospatial in-situ time series. First, modular and interpretable programmatic detectors flag candidate anomalies. Second, an ensemble of vision–language model agents inspects diagnostic plots and classifies candidates into sensor corruptions, physical extremes, or benign fluctuations in a zero-shot manner. To corroborate their decisions, the agents access station metadata and autonomously query atmospheric reanalysis, hazard-warning, event-catalog, and web-search tools. We evaluate the quality control pipeline across three expert-labeled datasets spanning oceanography and hydrology: (1) global, real-time tide gauges at 1-minute resolution, (2) regional river gauge records at 15-minute resolution, and (3) global, multi-decadal hourly archives of sea level. Evaluated end-to-end against archival and blind expert verdicts, the pipeline achieves 0.71–0.93 F1 and reduces false-positive rates by 87.1%–97.3% at minor true-positive trade-offs. Agents retain 88.0%–98.5% of expert-annotated artifacts. Finally, as a byproduct of outlier classification, the pipeline compiles a database of time-series intervals linked to genuine physical extremes recorded in the respective datasets.

## Introduction

In-situ geospatial sensor networks provide gold-standard observations for Earth system modeling, climate reanalysis, and operational hazard forecasting [1–3]. Despite their high temporal resolution and physical precision, environmental station records collected year-round in all weather conditions can suffer from diverse failure modes such as isolated telemetry spikes, sensor flat-lining, clock drift, mechanical damping, datum shifts, and undocumented post-processing [4, 5]. Ingesting uncurated station data into operational pipelines or machine learning models corrupts training loss, skews extreme-quantile error metrics, and misleads validation [2, 5, 6].

Addressing this pervasive challenge across Earth system modeling efforts has proven difficult [3–7]. Manual cleaning is prohibitively labor-intensive for multi-decadal time series across thousands of global stations. Automated quality control, on the other hand, struggles with the semantic ambiguity inherent to anomalies in environmental time series:

algorithms must disambiguate non-physical sensor corruptions from rare, physically driven extremes and benign background variability. Hence, automating quality control by reducing it to statistical outlier rejection is not sufficient. Because programmatic heuristics evaluate signal geometry in isolation, they lack the environmental context required to determine whether an abrupt signal deflection is a telemetry glitch or a storm surge, meteorologically forced seiche, flash flood, or tsunami [5, 8]. Indiscriminately discarding tail observations during automated preprocessing strips data archives of rare, high-impact and hazardous events that numerical and machine learning forecasters are meant to predict [5, 9, 10].

Established quality control frameworks codified in guidelines and recommendations such as the World Meteorological Organization’s (WMO) data-rescue, surface-station quality-control, hydrometric, and stream-gauging standards [1, 4, 6, 7] and the United Nations Educational, Scientific and Cultural Organization (UNESCO) Intergovernmental Oceanographic Commission’s (IOC) manual for automated sea level processing [5] guide practitioners on the development and usage of programmatic detectors. While recommended algorithms (such as rolling variance, second-difference curvature, and median absolute deviation (MAD) thresholding) are computationally lightweight and effective at flagging the most pronounced mathematical anomalies, their sensitivity quickly encounters diminishing returns. Lowering detection thresholds enough to capture more subtle anomalies causes the false alarm rate to spike sharply across stations with high natural variability, a trade-off that programmatic detectors alone cannot resolve without discarding valid observations.

Machine learning has long enabled automated data cleaning in fields such as relational databases, where schema constraints and tabular semantics provide strong structural priors [11, 12]. Yet, outlier detectors for time series have largely relied on supervised labels or endogenous forecasting residuals [13, 14]. Recent advances in multimodal Large Language Models (LLMs) and autonomous tool-using agents [15, 16] extend contextual data curation beyond structured tables to unstructured visual and sequential modalities. In particular, presenting time series as diagnostic plots unlocks stronger visual anomaly comprehension in vision–language models than raw numerical text [17–19], while tool-augmented LLM agents have proved effective for autonomous telemetry triage [20, 21]. Rather than relying on static decision trees, supervised classifiers, or internal signal statistics alone, multimodal agents can visually inspect environmental time series, dynamically query external Earth-system records and context, and disambiguate sensor corruptions from physical extremes in a zero-shot manner. However, LLM-based inference for fine-grained identification of both gross and subtle artifacts is costly compared to vectorized programmatic detectors.

Building on these capabilities and trade-offs, we propose a two-stage *Detect and Classify* pipeline for automated data quality control in environmental time series with external grounding in geospatial context. In the pipeline, recall-oriented programmatic detectors first isolate candidate anomalies. Subsequently, an ensemble of multimodal agents verifies each flag and classifies it as an artifact, event, or normal fluctuation. To ground their assessments beyond local signal morphology, the agents cross-reference candidate flags against station metadata, ERA5 atmospheric reanalysis [22], Common Alerting Protocol (CAP) emergency warnings [23], news-derived disaster catalogs [8, 24], and web search. Based on these sources, the agents discriminate erroneous data artifacts from geophysical extremes driven by concurrent meteorological, hydrological, or seismic processes.

We evaluate the proposed approach across three complementary observational benchmarks spanning coastal oceanography and fluvial hydrology: (i) global real-time 1-minute-resolution sea-level streams from the UNESCO IOC monitoring network [25], (ii) global multi-decadal hourly coastal records from the Global Extreme Sea Level Analysis database (GESLA4) [26, 27], and (iii) 15-minute river stage observations from northern Utah's Logan River Observatory (LRO) [13]. In the two coastal benchmarks, tide gauges record local water levels relative to a fixed datum, capturing astronomical tides superposed with non-tidal residuals from storm surge, wind setup, barometric pressure anomalies, wave interactions, and tsunamis. In the fluvial benchmark, river stage gauges capture non-periodic snowmelt, convective rainfall or flash-flood runoff, and hydraulic regulation.

The main contributions of this work are threefold. First, we introduce a domain-transferable, zero-shot *Detect and Classify* pipeline that couples programmatic anomaly screening with a tool-grounded multimodal agent ensemble and consensus filtering. Second, through end-to-end evaluations, controlled design ablations, and oracle studies across three complementary coastal and fluvial datasets, we demonstrate substantial false-positive suppression alongside high defect retention without any supervised training. Third, we provide a behavioral analysis of how external grounding drives agentic separation of physical extremes from instrument corruptions and yields over 70,000 tool-corroborated event-affiliated episodes across the evaluated datasets as a byproduct.

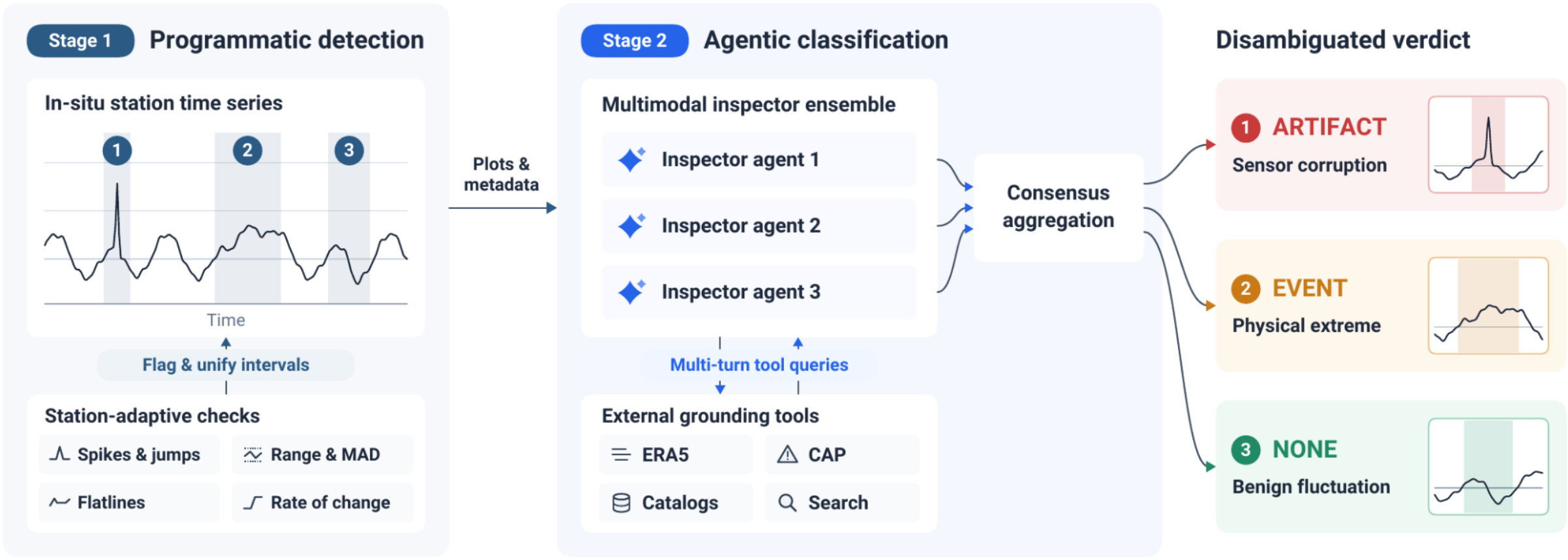

**[Figure 1]** *Overview of the two-stage Detect and Classify pipeline and output taxonomy. Stage 1 programmatic detectors screen a station time series and forward contextual plots and auxiliary statistics to Stage 2 multimodal inspectors, which query external grounding tools over multiple turns before consensus aggregation. This aggregation across agents classifies candidate flags into data quality defects (ARTIFACT), physical extremes (EVENT), and benign fluctuations (NONE).*

# Results

Our framework operates in two sequential stages (Figure 1, technical specifications in Methods). In Stage 1, a modular suite of vectorized, programmatic detectors screens continuous station records and merges proximate or coinciding detections across check types into unified candidate intervals. In Stage 2, each candidate's diagnostic plot and station baseline statistics are evaluated in parallel by three independent multimodal inspector agents equipped with on-demand access to ERA5 reanalysis, historical flood and surge catalogs [8, 24], CAP hazard warnings [23], and Google Search (Figure 2). Rater diagnoses map each candidate into benign fluctuations (`NONE`), physical extremes (`EVENT`: `MICRO` or `MACRO`), or data defects (`ARTIFACT`: `RANDOM` or `SYSTEMATIC`), and are reconciled via unanimous consensus, retaining an interval as `ARTIFACT` only when all raters concur.

Across all benchmarks, our analysis is organized into three setups corresponding to the subsections below. First, we evaluate end-to-end pipeline classification: the IOC and LRO datasets provide archival human-annotated ground-truth artifact labels, on which we score predictions in calendar-day bins. GESLA4 lacks manual expert annotations, so we conduct a blind domain-expert evaluation of flagged candidate intervals. Second, we ablate over individual pipeline components and evaluate agents directly on known defects (henceforth called the oracle setup) to isolate how reliably they retain true errors. Third, we examine agents' tool queries and inter-rater agreement to understand how external data separate physical extremes from sensor faults.

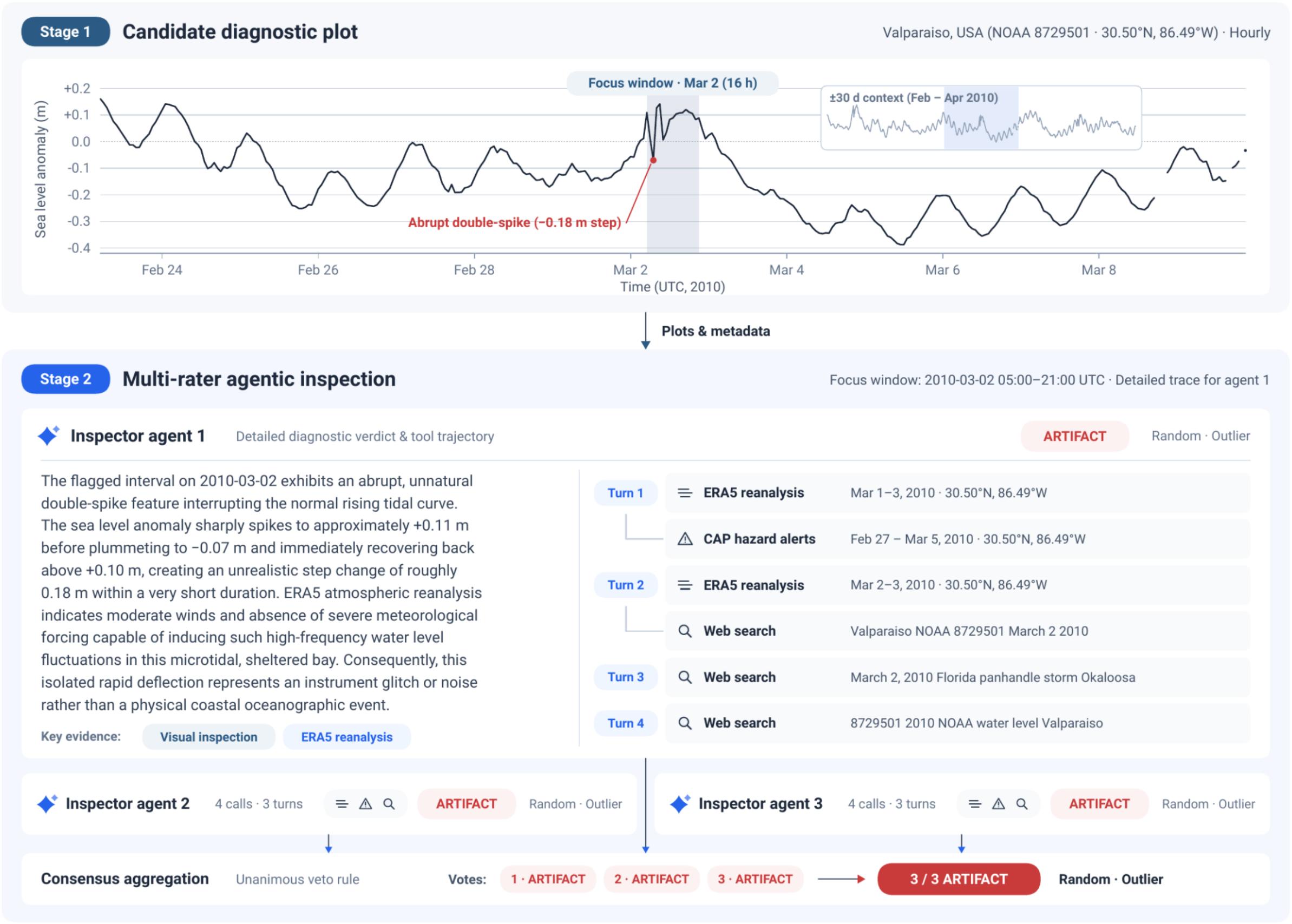

**[Figure 2]** *Illustration of a representative candidate anomaly and multi-rater verdicts. Multi-scale station hydrograph highlighting candidate intervals, scoped to the central focus flag. Three independent inspector verdicts with natural-language justifications and auditable tool-usage evidence traces unanimously identifying the focus candidate as `ARTIFACT`.*

### End-to-end evaluation

Our initial evaluations are on global real-time coastal sea-level telemetry from the UNESCO IOC Sea Level Station Monitoring Facility, which curates observations across 67 countries and territories at 1-minute temporal resolution [25]. Our experiments build on expert manual ground-truth annotations across 445 stations for 2020–2025 [28]. After excluding 54 stations marked by external annotators as work in progress or skipped, we evaluate 391 active stations. Merging fragmented expert annotations separated by ≤6 hours into contiguous intervals yields 48,164 `ARTIFACT` episodes (label curation and dataset distributions in Methods, Supplementary Section S3, and Supplementary Figure S1). For end-to-end evaluation, records are scored in calendar-day bins (6.7% `ARTIFACT`, 93.3% non-`ARTIFACT`). To characterize Stage 1 sensitivity and its interaction with Stage 2 filtering, we evaluate low, moderate, and high Stage 1 detection sensitivity levels. These levels generate 33,040, 119,500, and 156,973 candidate flags, respectively.

Figure 3a presents the main end-to-end outcomes across sensitivity levels. As detection thresholds relax from low through moderate to high sensitivity, single-stage programmatic recall rises, but false-positive rates surge twentyfold. Consequently, precision collapses and F1 degrades from 0.61 to 0.38. Agentic outlier classification solves this problem, as it bounds the false-positive rate (FPR) across all regimes and suppresses up to 87.1% of false-positive bins at high sensitivity. As a result, the two-stage pipeline converts single-stage precision decay into a monotonic F1 gain from 0.62 to 0.71 (Figure 3b). For relative changes at high-sensitivity peak performance, agentic filtering reduces single-stage FPR by 87.1% at a marginal 5.8% true-positive rate (TPR) attenuation (cross-condition significance tests in Supplementary Section S3). Across consensus rules, majority voting outperforms the single-rater baseline across all three sensitivity tiers, whereas veto aggregation delivers over 4.5% relative F1 improvement at high sensitivity, as it trades minimal recall for the sharpest false-alarm suppression (Supplementary Figure S2).

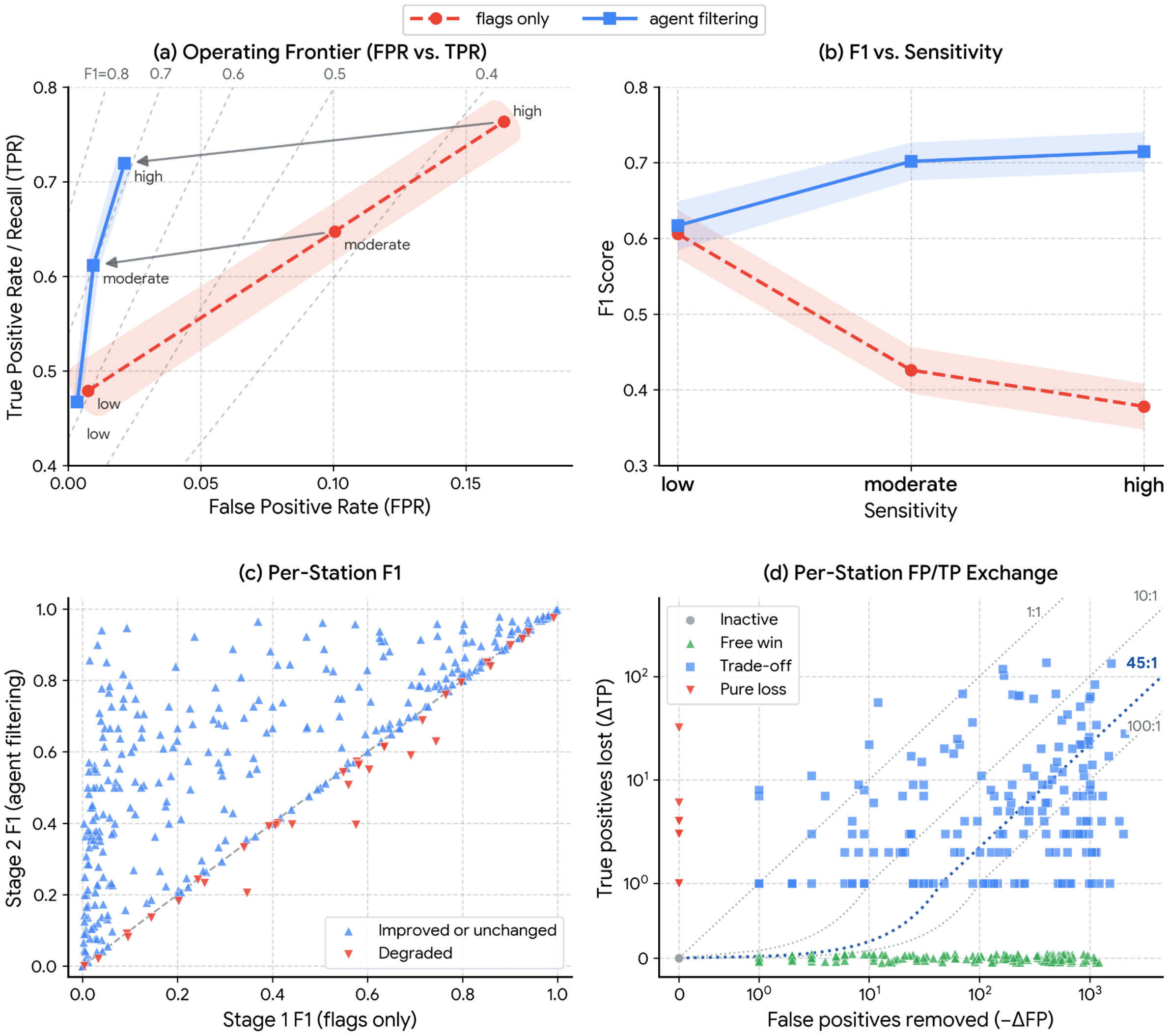

**[Figure 3]** *End-to-end performance on the IOC 1-minute tide gauge benchmark. Top: Performance at low, moderate, and high sensitivity, comparing single-stage programmatic flags against two-stage agentic filtering for (a) FPR and TPR, and (b) F1. Shaded bands denote ±1 Standard Error (SE) across stations. Bottom: (c) Per-station F1 after versus before*

*agentic filtering at high sensitivity (69.8% improved, 21.4% tied, 8.8% degraded, mean per-station ΔF1 = +0.18), and (d) per-station true positives lost (ΔTP) versus false positives removed (–ΔFP), yielding a global exchange rate of 44.9 FP removed per TP lost.*

Table 1 summarizes end-to-end performance across all three benchmarks (IOC, LRO, and GESLA4, with LRO and GESLA4 detailed below). For IOC, we further compare the high-sensitivity pipeline against budget-matched binned baselines that replace Stage 1 detection and instead feed the full time series as contiguous, non-overlapping temporal bins into Stage 2. Bins are spaced at 5.1 days matching the 156,973 agent-task budget and a slightly over-budget 5.0-day grid aligned to daily boundaries. The full-coverage binned baselines achieve slightly higher recall, but suffer from temporal undersegmentation and elevated FPR due to their coarse windows, which limits F1 to 0.48–0.54 versus 0.71 for our two-stage pipeline. Further, we evaluate against a hypothetical perfect Stage 2 filter that retains only candidates overlapping true positive timestamps. This idealized perfect filter reaches 0.82 F1, showing that agentic filtering captures most of the reachable Stage 2 headroom. The ensemble rejects 62.7% of candidate episodes. Physical extremes identified as `EVENT` (storm surges, seiches, tsunamis, and barometric anomalies) represent valid sea-level observations rather than sensor defects and account for 17.0% of all removed Stage 1 false-positive bins (and 12.3% of rejected candidate episodes; Supplementary Section S3 and Supplementary Figure S3; example multi-year IOC records and agent verdicts in Supplementary Section S8.3).

**[Table 1]** *End-to-end binary `ARTIFACT` classification across different benchmark datasets. Top block: daily-binned evaluation against external expert annotations across the IOC tide gauge network ($n = 391$ stations) and LRO river stage benchmark ($n = 6$ stations), comparing single-stage programmatic detection, two-stage agentic veto filtering, budget-matched binned baselines (IOC), and a hypothetical perfect Stage 2 filter. Bottom block: blind domain-expert evaluation across coastal GESLA4 stations ($n = 2,740$ stations), reporting unweighted stratified-sample metrics and inverse-probability-weighted population estimates across $n = 1,824$ decisive blind ratings (1,757 unique candidates). Standard errors (± SE) are computed via station-clustered bootstrap across gauges.*

| Dataset | Stage 1 | Stage 2 | Stage 2 tasks | FPR ± SE | TPR ± SE | Precision ± SE | F1 ± SE |
|---|---|---|---|---|---|---|---|
| *Daily-binned evaluation against expert annotations of the full dataset* | | | | | | | |
| **IOC** | High sensitivity | — | 0 | 0.164 ± 0.011 | 0.763 ± 0.030 | 0.251 ± 0.026 | 0.378 ± 0.031 |
| **IOC** | **High sensitivity** | **Agentic** | **156,973** | **0.021 ± 0.003** | **0.719 ± 0.031** | **0.710 ± 0.033** | **0.714 ± 0.026** |
| **IOC** | Binned 5.1 days | Agentic | 156,970 | 0.112 ± 0.005 | 0.800 ± 0.022 | 0.341 ± 0.022 | 0.478 ± 0.024 |
| **IOC** | Binned 5.0 days | Agentic | 160,173 | 0.085 ± 0.005 | 0.799 ± 0.022 | 0.404 ± 0.022 | 0.537 ± 0.023 |
| **IOC** | High sensitivity | Perfect filter | 156,973 | 0.008 ± 0.002 | 0.763 ± 0.030 | 0.880 ± 0.030 | 0.817 ± 0.023 |
| **LRO** | High sensitivity | — | 0 | 0.494 ± 0.087 | 0.952 ± 0.010 | 0.132 ± 0.055 | 0.231 ± 0.084 |

| Dataset | Stage 1 | Stage 2 | Stage 2 tasks | FPR ± SE | TPR ± SE | Precision ± SE | F1 ± SE |
| --- | --- | --- | --- | --- | --- | --- | --- |
| **LRO** | **High sensitivity** | **Agentic** | **6,430** | **0.013 ± 0.004** | **0.644 ± 0.072** | **0.793 ± 0.044** | **0.711 ± 0.057** |
| **LRO** | High sensitivity | Perfect filter | 6,430 | 0.011 ± 0.001 | 0.952 ± 0.010 | 0.877 ± 0.036 | 0.913 ± 0.018 |
| *Blind expert evaluation on detected outlier candidates* | | | | | | | |
| **GESLA4** (stratified) | High sensitivity | Agentic | 702,026 | 0.012 ± 0.004 | 0.902 ± 0.024 | 0.958 ± 0.016 | 0.929 ± 0.018 |
| **GESLA4** (inverse prob. weighting) | High sensitivity | Agentic | 702,026 | 0.002 ± 0.001 | 0.710 ± 0.047 | 0.958 ± 0.016 | 0.815 ± 0.032 |

Station-level distributions confirm that aggregate gains reflect broad improvements across the IOC dataset rather than concentrated polishing of individual gauges (Figures 3 and 4). The share of IOC gauges surpassing $F1 \geq 0.50$ nearly doubles through agentic rating (Supplementary Figure S5b). 69.8% of stations improve, 8.8% decline, and the rest tie, at a global exchange rate of 44.9 FP bins removed per TP lost. Geographically, the largest F1 gains cluster along the North-West and North-East Pacific rims. Six of the ten largest F1 degradations occur in Western Europe, where clean baseline data leave minimal upside (Figure 4; Supplementary Section S4 provides effect size stratified by latitude band and sensor family in Supplementary Figure S6 and Supplementary Tables S3–S4, as well as qualitative per-station FP/TP outcomes in Supplementary Figure S7). Remaining false alarms concentrate sharply within a few gauges (4.9% of gauges hold 50% of all FPs; Stage 2 raises the FP Gini coefficient to 0.81; Supplementary Figure S5a), isolating a compact set of stations for targeted manual inspection and intervention.

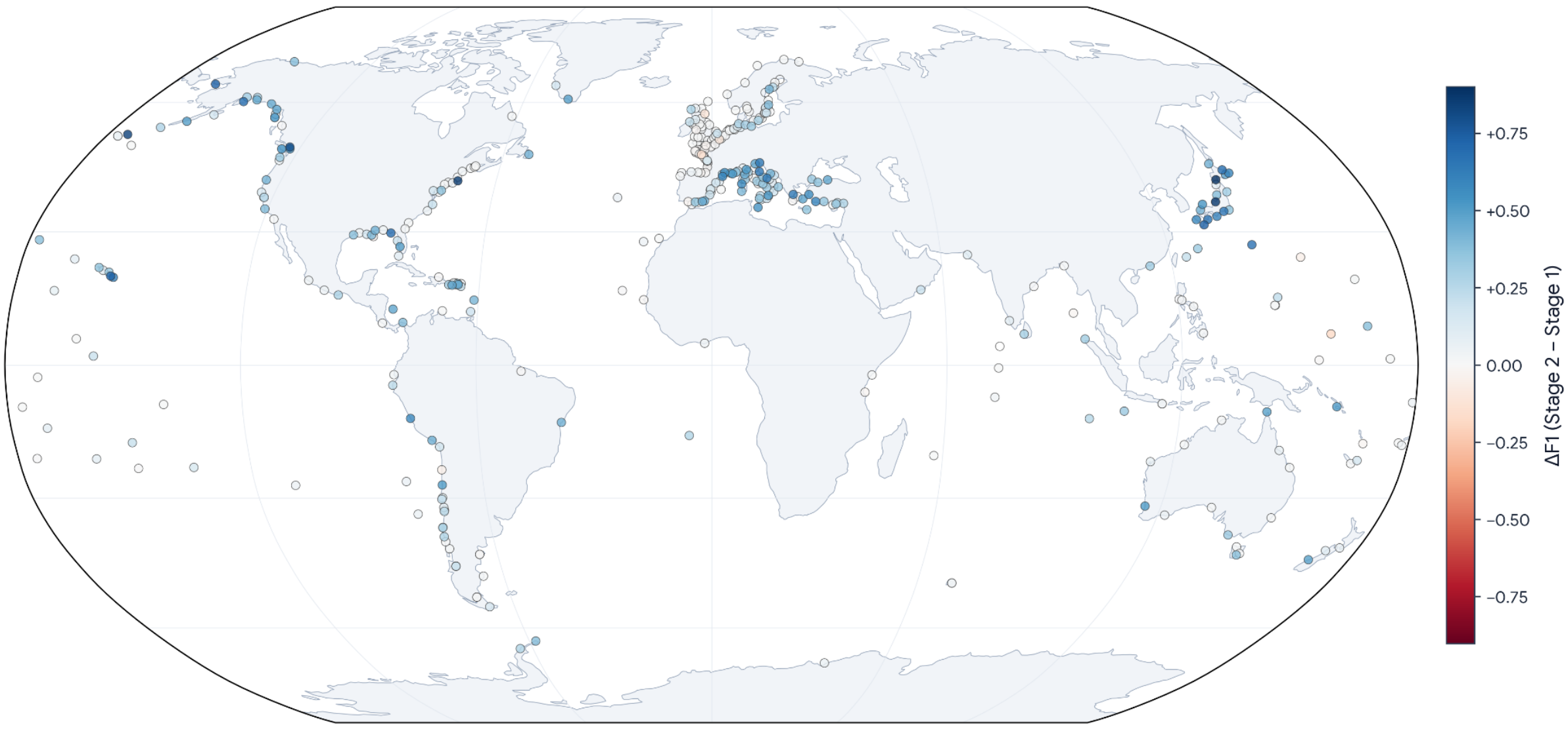

**[Figure 4]** *Global spatial distribution of per-station F1 score changes following Stage 2 agentic veto filtering across the UNESCO IOC tide gauge network (n = 391 individual stations, unpooled).*

To demonstrate that the pipeline generalizes to different use cases without modification to the two-stage architecture, we apply the same end-to-end protocol to a high-frequency aquatic sensor benchmark [13] from northern Utah's Logan River Observatory (LRO). Six monitoring gauges record river stage at 15-minute resolution across 2014–2019, spanning an elevation gradient from unregulated alpine snowmelt headwaters at 2,110 m above sea level through a dam- and canal-regulated canyon mouth to urban and valley reaches at 1,353 m above sea level (Methods, Supplementary Section S7, and Supplementary Table S9). Compared to coastal tide gauges, baseline river stage exhibits seasonal snowmelt waves, karst baseflow recessions that dip to negative gauge-datum values, rapid asymmetric summer convective flash-flood rises, and engineered dam or canal gate step changes that mimic instrumental jumps. Prominent LRO failure modes include winter anchor and frazil ice backwater staging, producing erratic multi-hour stage surges during sub-freezing periods alongside sensor malfunctions, maintenance pull-out discontinuities, and low-water sensor exposure during late-summer baseflow (example multi-panel LRO diagnostic inputs and agent verdicts across ice-artifact and physical-event regimes in Supplementary Section S8.2). Transferring the pipeline to any other use case requires only domain-level configuration, leaving core pipeline logic, programmatic detector implementations, and multi-rater orchestration unchanged. Specifically, we adapt Stage 1 detector parameters to river-stage scales and replace the coastal diagnostic guidelines with fluvial ones (Methods).

Mirroring the IOC evaluation protocol, we partition each gauge's records into daily bins against expert technician artifact annotations treated as ground truth. Annotated artifacts include linear interpolations, sensor malfunction, power failure, ice or snow interference, maintenance-caused missing data, and records likely affected by low water level. This yields 11,264 scored daily bins (7.3% `ARTIFACT` and 92.7% non-`ARTIFACT` bins; preprocessing and label curation in Methods and Supplementary Section S7). The Stage 1 high-sensitivity parameterization generates 6,430 candidate intervals and achieves a binary `ARTIFACT` recall of 0.95 at a daily F1 of 0.23. Applying the full end-to-end pipeline with Stage 2 multi-rater veto filtering increases the F1 score to 0.71. Agentic filtering suppresses 97.3% of single-stage false-positive bins, improving all gauges at an exchange rate of 19.8 FP bins removed per TP lost. Relative to the hypothetical perfect filter ceiling at F1 = 0.91, our agents capture 70.4% of achievable F1 score headroom while leaving only 28 net excess false-positive days above the perfect-filter baseline across 35 calendar station-years (Table 1 and Supplementary Table S9; example multi-year LRO records and agent verdicts in Supplementary Section S8.3).

In contrast to the two hand-annotated datasets of IOC and LRO, multi-decadal historical archives often aggregate heterogeneous agency contributions containing pre-cleaned research-quality data, unflagged rapid-delivery records, or partially flagged data without an explicit physical-event class. To benchmark end-to-end performance across multi-decadal records, we run the two-stage pipeline across 2,740 coastal gauges marked "without obvious quality issues" in the GESLA4 archive spanning 2000–2025 and standardized to hourly resolution (preprocessing details in Methods) [26, 27]. Stage 1 identifies 702,026 candidate intervals, which multi-rater veto aggregation classifies into 619,070 `NONE`, 26,063 `ARTIFACT`, and 56,893 `EVENT` episodes (example multi-year GESLA4 records and agent verdicts in Supplementary Section S8.3, Supplementary Figure S16). From a stratified random sample of 1,966 unique candidates (2,047 individual ratings including 81 doubly rated items), internal domain experts blindly rated each episode using the sea-level plot, concurrent ERA5 meteorology, and station aerial imagery. This yields 1,824 decisive ratings (1,757 unique candidates) across 670 stations after excluding `UNSURE` abstentions (Table 1 and Figure 5). Binary `ARTIFACT` discrimination under multi-rater veto aggregation achieves an F1 score of 0.93 on the stratified sample (Figure 5a), while lowering the single-rater binary FPR by 67%. The stratified sampling of blind assessments is approximately uniform, so we apply inverse-probability weighting to report a binary F1 score of 0.82 after reweighting class proportions to the skewed candidate population. Across all three classes, stratified F1 reaches 0.88 and population-weighted F1 is 0.81, with 70.2% of all three-class discrepancies confined to a fuzzy `EVENT` versus `NONE` decision boundary (Figure 5b).

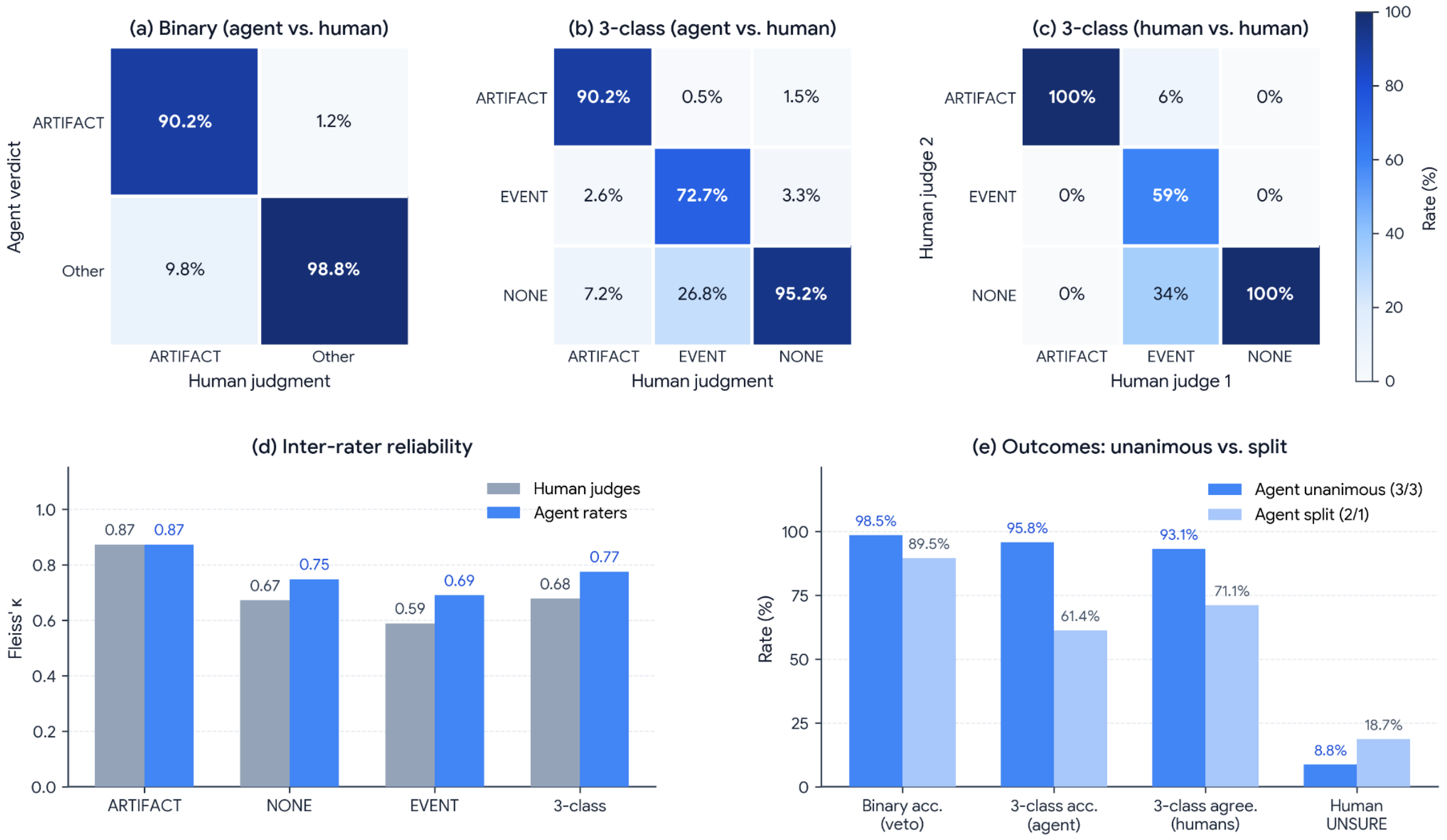

**[Figure 5]** *End-to-end human–agent benchmark across 2,740 coastal GESLA4 stations. Top: Conditional confusion and agreement matrices for (a) binary agent versus domain-expert verdicts (`ARTIFACT` vs. Other), (b) three-class agent versus domain-expert verdicts (`ARTIFACT`, `EVENT`, `NONE`), and (c) three-class inter-human agreement across doubly rated items. Bottom: (d) Inter-rater reliability (one-vs-rest and three-class Fleiss' $\kappa$) comparing human judges and three-rater agent ensembles, and (e) accuracy, human agreement, and human UNSURE rates stratified by unanimous versus split agent consensus.*

Comparing doubly rated items across independent human experts and agents reveals notable human–human three-class agreement (80.6%, Fleiss' $\kappa = 0.68$) and almost perfect binary `ARTIFACT` agreement (97.0%, $\kappa = 0.87$). Likewise, 84.6% of human–human disagreements occur between `EVENT` and `NONE`, while there are zero `ARTIFACT`–`NONE` confusions (Figure 5c). Both human–human and agent–agent agreement exhibit the reliability ordering `ARTIFACT` >> `NONE` > `EVENT` (Figure 5d). Moreover, inter-agent vote splits capture intrinsic observational ambiguity: on non-unanimous agent episodes, human UNSURE abstentions more than double and pairwise human three-class agreement drops from 93.1% to 71.1% (Figure 5e). Over these ambiguous cases, agents invoke 33% more tool calls per rater, while veto consensus maintains 89.5% binary ARTIFACT accuracy.

## Component ablations and isolated agent evaluation

To analyze architectural design choices influencing end-to-end performance, we perform controlled model ablations on a representative 20-station IOC subset (Table 2; subset selection in Methods, Supplementary Section S6, and Supplementary Table S8). First, removing external tool access causes a 6.2% relative drop in F1 score. Specifically, tool-equipped raters issue 36% more EVENT verdicts, and a tool-equipped rater's EVENT is reproduced by a no-tools rater only 44.6% of the time, versus 64.1% by another tool-equipped rater. The performance decrease is driven by a 36.9% relative surge in FPR due to EVENT misses, indicating that external grounding primarily improves physical-event recognition. Second, supplying an auxiliary tide-subtracted residual subplot lowers F1 to 0.67, because the tide model is imperfect and exhibits phase errors at two of the 20 stations (excluding those two stations restores F1 to 0.72). This indicates that operating model-free and directly on raw observations can avoid propagating reference model imperfections into agent verdicts. Third, keeping detections separated by check category rather than merging coinciding flags prior to plotting yields statistically indistinguishable F1 (0.71 vs. 0.72, Wilcoxon $p = 0.09$). Hence, we can unify flags across checks, which cuts agent invocations and inference cost by 42.8% on the 20-station subset with zero accuracy penalty.

**[Table 2]** *Ablations on the representative 20-station IOC subset (daily-binned evaluation; station-clustered SE) comparing the proposed pipeline against a no-tools ensemble, inclusion of tide-subtracted residual subplots, and non-unified per-check candidate flags.*

| Variant | FPR ± SE | TPR ± SE | Precision ± SE | F1 ± SE |
| --- | --- | --- | --- | --- |
| **Full mode** | **0.051 ± 0.011** | **0.768 ± 0.033** | **0.669 ± 0.040** | **0.715 ± 0.017** |
| **No tools ablation** | 0.069 ± 0.024 | 0.767 ± 0.036 | 0.597 ± 0.071 | 0.671 ± 0.039 |
| **Tide-removed residual subplot** | 0.069 ± 0.024 | 0.761 ± 0.038 | 0.598 ± 0.072 | 0.669 ± 0.040 |
| **Non-unified per-check flags** | 0.058 ± 0.012 | 0.787 ± 0.035 | 0.646 ± 0.044 | 0.710 ± 0.021 |

So far, our experiments evaluated end-to-end recall jointly determined by Stage 1 candidate generation and Stage 2 verification. Next, we isolate agentic filter selectivity and true positive retention rates under a flag-level oracle setup (Table 3). Conditioning agents directly on ground-truth defect intervals lets us quantify the retention of true ARTIFACTs (retention rate) independently of Stage 1 misses. On the UNESCO IOC benchmark, conditioning the agent ensemble directly on the 48,164 ground-truth defect episodes across all 391 active stations yields high preservation across consensus rules: 88.0% of the true ARTIFACT episodes are retained under unanimous veto consensus and 93.5% for single raters (Table 3; auxiliary EVENT-label analysis in Supplementary Section S3, Supplementary Figure S4; example IOC hydrographs in Supplementary Section S8.1).

To evaluate sensitivity across multi-decadal archives and heterogeneous agency practices, we apply the oracle protocol to multi-decadal records across 5,483 coastal stations in GESLA4 aggregated to hourly resolution (Table 3; example provider-annotated hydrographs in Supplementary Section S8.1). When evaluating exclusively the markers that providers classified as 'wrong' or 'fill value' (condition a), agentic veto filtering achieves near-perfect retention of 98.5%. Indiscriminately including all 'doubtful' markers (condition b) inflates the reference set with largely benign tidal data from three providers (Copernicus Marine Environment Monitoring Service [CMEMS], Swedish Meteorological and Hydrological Institute [SMHI], and British Oceanographic Data Centre [BODC]), yielding a 16.5% retention rate. Restricting doubtful markers at those three agencies to intervals whose non-tidal residual exceeds the station's monthly (condition c) or annual (condition d) unflagged exceedance sea level restores strong retention rates of 82.2% and 90.9%, respectively. These outcomes illustrate the substantial inter-agency subjectivity in legacy quality flags, driven by varying objectives (such as delivery timeliness and sensitivity thresholds). These outcomes reflect the continued need for human involvement and show how agentic assessment can pair scalable mechanistic detectors with manual oversight.

**[Table 3]** *Flag-level oracle defect retention across the UNESCO IOC tide gauge network and GESLA4 historical archive (conditions a–d).*

| Dataset | Ground-truth scope, oracle condition | Oracle flags | Stations | Retention rate |
| --- | --- | --- | --- | --- |
| **IOC** | Expert-annotated `ARTIFACT` episodes | 48,164 | 391 | 88.0% / 93.5% |
| **GESLA4** | a) Provider 'wrong' (qc = 4) and fill values only | 5,406 | 152 | 98.5% |
| **GESLA4** | b) 'wrong', 'doubtful' (qc = 3), and fill values | 77,717 | 541 | 16.5% |
| **GESLA4** | c) 'wrong' + fill values, plus CMEMS/SMHI/BODC 'doubtful' only if exceeding monthly residual | 10,884 | 408 | 82.2% |
| **GESLA4** | d) 'wrong' + fill values, plus CMEMS/SMHI/BODC 'doubtful' only if exceeding annual residual | 9,155 | 375 | 90.9% |

## Behavioral analysis of tool calling and rater dynamics

To understand how external grounding and multi-rater consensus drive the false-positive suppression and physical-event recognition established above, we analyze 1.13 million autonomous tool invocations recorded across 470,883 completed individual rater assessments in the end-to-end high-sensitivity IOC experiment, grouped by each episode's veto consensus verdict. Across the full IOC run, inspectors average 2.4 tool calls per assessment (90% completing in ≤3 calls), confirming that agents operate well inside their provisioned five-turn conversation budget. Investigative effort scales monotonically with semantic ambiguity: call counts rise from a mean of 2.07 on `ARTIFACT` to 2.48 on `NONE` and 3.42 on `EVENT`, with verdict category alone explaining 27.6% of episode-level tool-call variance (Supplementary Section S5, Supplementary Table S5). The usage of each tool category reveals further detail (Supplementary Tables S6–S7 and Supplementary Figure S8): ERA5 reanalysis acts as a near-universal baseline check (99.7% usage across all classes), whereas event catalog (70.5% usage on `ARTIFACT` to 79.8% on `EVENT`) and CAP alert (27.0% usage on `ARTIFACT` to 60.7% on `EVENT`) queries scale with physical plausibility.

Google Search serves as the primary EVENT discriminant. Its category-modulated usage jumps tenfold from 8.9% on ARTIFACT to 88.1% on EVENT verdicts, at an elevated repeat rate reflecting iterative query refinement for named storms and other event identifiers. Across stations, mean tool call count correlates positively with the candidate veto (non-ARTIFACT rejection) rate (Spearman $\rho = 0.44$, $p = 1.9 \times 10^{-19}$), showing that agents conserve effort on obvious mechanical glitches and deepen scrutiny when natural variability or hazards are under consideration.

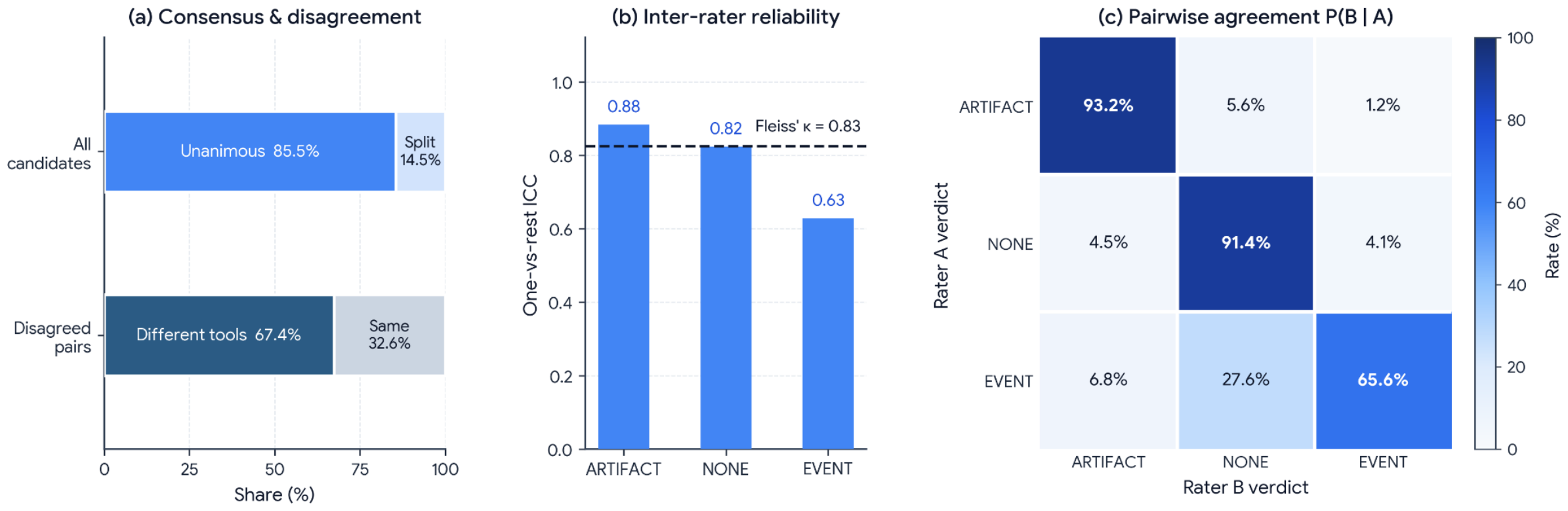

**[Figure 6]** *Multi-rater verdict agreement and disagreement attribution across the high-sensitivity UNESCO IOC benchmark (156,973 candidate episodes; 1,129,352 tool calls). (a) Share of unanimous (85.5%) versus split (14.5%) three-rater verdicts across all candidates (top) and share of disagreeing rater pairs consulting different (67.4%) versus identical (32.6%) tool sets (bottom). (b) Per-class one-vs-rest Intraclass Correlation Coefficient (ICC) alongside multi-class Fleiss'* $\kappa$ *(dashed line,* $\kappa = 0.83$*). (c) Conditional pairwise rater agreement* $P(B \mid A)$ *across verdict categories (ARTIFACT, NONE, EVENT).*

Independent raters show high verdict agreement, reaching a multi-class Fleiss' $\kappa$ of 0.83 and class-dependent one-vs-rest ICC (Figure 6b,c). The three-rater ensemble agrees unanimously on 85.5% of candidates, splits 2-of-3 on 14.0%, and splits across all three categories on 0.5% (Figure 6a). Split episodes prompt 26.9% more tool calls than unanimous ones, mirroring the ambiguity-driven tool use and the ARTIFACT > NONE > EVENT reliability ordering observed alongside human judges on GESLA4 (Figure 5d,e). Notably, 67.4% of disagreeing rater pairs query different tool sets (Figure 6a). Most disagreements thus stem from agents consulting different external sources and branching evidence gathering. Multi-rater consensus mitigates this variance, while isolating and flagging intrinsically ambiguous episodes for curated human-in-the-loop review.

## Discussion

This work introduced a two-stage *Detect and Classify* pipeline for agentic data quality control of geospatial and environmental in-situ time series. Evaluated across global real-time 1-minute coastal telemetry annotated by external experts, global multi-decadal hourly sea-level archives paired with blind domain-expert judgments, and high-frequency 15-minute mountain-to-valley river stage gauges with operator labels, the framework demonstrates that coupling recall-oriented, station-adaptive programmatic screening with autonomous, tool-grounded multimodal agents resolves the trade-off between anomaly sensitivity and false-alarm rates in environmental sensor networks.

The pipeline is unsupervised, operates without labeled training data or per-station parameter calibration, and achieves consistent skill across sensors and use cases in a zero-shot setup. Because ground-truth defect annotations are sparse, inconsistent across contributing agencies, or entirely unavailable for most operational networks, zero-shot transferability provides a practical solution for standardized quality control across heterogeneous Earth observation archives. The modular separation between domain-agnostic vectorized detectors and natural-language diagnostic guidelines makes adaptation to new domains lightweight: extending the coastal sea-level pipeline to river stage gauges required replacing only the domain guidelines and adjusting a minimal set of physical parameters, while leaving the underlying detection principles, multi-rater orchestration, and ensemble consensus machinery unchanged. Furthermore, recording each agent's natural-language justification, tool-call trajectory, and inter-rater split offers a transparent audit trail for human data managers who want to inspect borderline anomalies.

While our primary benchmark objective focused on removing sensor artifacts, the physical `EVENT` episodes isolated via agentic classification represent a valuable scientific byproduct. By semantically differentiating instrumental corruptions from externally corroborated geophysical extremes, the pipeline preserves rare tail observations, such as storm surges, tsunamis, and convective flash floods, that threshold-based automated preprocessing routinely discards. Across the IOC, GESLA4, and LRO experiments, agent classifications identify 70,175 event-affiliated episodes grounded in external data and anchored in the sensors’ records. In principle, the two-stage architecture could be inverted to treat physical hazard cataloging as its primary target, providing independent ground truth for validating hydrodynamic hindcasts or training extreme-event forecasting models [9, 10].

The following limitations and directions for future work warrant consideration. First, because Stage 2 agents act as precision filters over Stage 1 candidates, overall pipeline recall is capped by the programmatic detector suite and agents do not yet autonomously propose unflagged anomalies or re-segment boundaries within prolonged multi-day disruptions. Expanding the Stage 1 portfolio and extending agents toward fine-grained temporal segmentation are promising next steps. Second, external grounding relies on the spatiotemporal coverage and resolution of auxiliary archives: while steadily growing, CAP warning feeds are sparse up to recent years, news-derived event catalogs underrepresent remote coastlines and earlier decades [8, 24], and 0.25° ERA5 reanalysis grids can smooth convective storms, harbor seiches, or steep canyon temperature gradients, requiring agents to weigh evidence carefully when external catalogs return partial findings. Furthermore, the curated event-affiliated flags can mark multiple episodes of a single event, and careful aggregation may be warranted. Third, both our blind human evaluation on GESLA4 and multi-rater analyses on IOC show that `ARTIFACT` discrimination, the prime objective of this work, achieves strong performance, but the boundary between benign background fluctuations (`NONE`) and marginal physical extremes (`EVENT`) carries inherent subjectivity across human experts and agents alike. Improving separability along the NONE–EVENT boundary remains an important direction for future work.

# Methods

To resolve the trade-off between statistical sensitivity and false-alarm rates in environmental sensor networks at scale, the proposed pipeline couples vectorized programmatic anomaly detection (Stage 1) with multimodal, tool-grounded LLM agent verification and deterministic consensus aggregation (Stage 2).

## Programmatic anomaly detection

Stage 1 screens station time series using modular, domain-agnostic, vectorized detectors targeting distinct point and structural failure modes: (1) *Gross Range Check* (deviation from historical median exceeding an interdecile multiplier or physical floor), (2) *Spike Check* (second-difference curvature exceeding an interquartile-range (IQR) multiplier or physical floor), (3) *Rate of Change Check* (first-difference step velocity exceeding a rate-normalized bound or physical floor), (4) *Median Absolute Deviation (MAD) Outlier Check* (centered rolling modified z-score exceeding a z-threshold), (5) *Jump Check* (peak difference between adjacent rolling window means exceeding an interquartile threshold, with suppression near long missing-data gaps), (6) *Flat Line Check* (contiguous near-zero step differences persisting beyond a minimum duration), (7) *Interpolation Check* (contiguous constant non-zero slope segments indicating undocumented linear gap-filling), and (8) *Attenuated Signal Check* (rolling standard deviation remaining below a minimum variability floor over a sustained span). Formal mathematical definitions, pseudocode, and check summaries are provided in Supplementary Section S1 and Supplementary Table S1.

To operate uniformly across micro-tidal basins, macro-tidal estuaries, and mountain streams without manual per-station calibration or rating-curve models, scale thresholds are resolved per station from the record’s robust historical statistics like median, IQR, and Q90 – Q10. Robust statistics are not distorted by uncleaned outliers while serving as a model-free proxy for quantities such as local tidal or seasonal amplitude. Shape parameters (window duration, persistence duration, maximum NaN bridge, minimum valid fraction) are specified in physical time units (for example, multi-day windows spanning full diurnal/semidiurnal tidal cycles) and converted automatically to integer grid steps for each station's sampling cadence. Detectors operate directly on raw water-level or stage series in a model-free manner, i.e., without requiring accurate astronomical tide predictions or calibrated stage–discharge rating curves. Parameter values were selected a priori from physical plausibility across three representative sensitivity levels (Low, Moderate, and High; parameter tables in Supplementary Table S2), and adapted for river stage gauges by setting scale bounds to physically plausible centimeter ranges and disabling the attenuated-signal check rather than tuning it due to natural near-zero baseflow fluctuations.

Prior to Stage 2 inspection, raw timestep detections undergo two consolidation steps to eliminate fragmented or duplicate candidate flags (per-flag bookkeeping and visualization specifications in Supplementary Section S1). First, flagged runs separated by unflagged gaps up to a customizable domain merge buffer (6 hours for 1-minute IOC tide gauges and 15-minute LRO stage gauges, and 1 day for hourly GESLA4) are bridged into contiguous intervals, with persistent period durations capped at a maximum joined span of 7 days. Second, concurrent detections across different programmatic check types are unified into a single candidate mask before interval encoding. This reduces IOC agent tasks by 43.1%, while still preserving every contributing check name and peak test statistic in a self-contained per-flag JSON diagnostic file. Each unified candidate is rendered as an isolated diagnostic plot centered on the focus interval, with 1-hour gap line breaks and semi-transparent vertical highlight bars (minimum 1–5% timeline width so single-step spikes remain visible). The main-viewport span scales inversely with sampling rate so fine-grained signal morphology remains visually resolvable: ±3 days for 1-minute IOC and ±7 days for 15-minute LRO and hourly GESLA4. Plots are paired with ±30-day or ±12-month macro context inlays for tide gauges and with auxiliary neighbor-gauge, co-located sensor, and ±60-day seasonal context panels for LRO river stage (Supplementary Section S8.2).

## Multimodal agentic classification and consensus

Each candidate interval is evaluated in parallel by $N = 3$ independent multimodal inspector agents using Gemini 3.6 Flash [16] configured with high-resolution image ingestion and medium reasoning depth. Every inspector receives the candidate's diagnostic plot alongside structured JSON metadata reporting station coordinates, elevation, nominal sampling cadence, robust historical percentiles (median, q10, q25, q75, q90, iqr, std), the target focus interval timestamps and peak deviation, and any nearby intervals visible in the viewport. For LRO river gauges, initial structured context additionally supplies known river-network metadata (upstream dam or canal regulation and neighbor travel-time lags) alongside pre-computed window summary statistics, and inspectors can request period-refined plot re-renders. Prompts frame programmatic flags as unconfirmed hypotheses and require raters to verify datetime ticks and scope their verdict to the focus interval without conflating adjacent anomalies.

Inspectors output a schema-validated JSON diagnosis specifying the candidate class in the defined taxonomy (see taxonomic analysis in Supplementary Section S3), decisive evidence attribution (detected via), analysis panel (MAIN, AUX, MULTI, NONE), and a concise technical justification. Independent rater verdicts are reconciled by a deterministic aggregator supporting three parameterized consensus rules: (i) *Single-Rater Mode*, adopting a designated single rater $n \in \{1, ..., N\}$, (ii) *Ratio Thresholding*, requiring at least a specified fraction of raters (such as ≥0.66 for 2-of-3 majority voting) to output `ARTIFACT`, and (iii) *Veto Mode*, requiring unanimous `ARTIFACT` agreement such that any single rater diagnosing `EVENT` or `NONE` vetoes the flag. Whenever an episode does not meet the `ARTIFACT` threshold under *Veto* or *Majority Mode*, the three-class verdict is assigned as `EVENT` if `EVENT` votes outnumber `NONE` votes and `NONE` otherwise, breaking exact ties conservatively to `NONE`. When aggregating to daily UTC bins, `EVENT` supersedes a co-occurring `ARTIFACT` episode on the same day only when `EVENT` covers more flagged timesteps than `ARTIFACT`, whereas `NONE` carries zero weight. Based on cross-tier sensitivity validation, Veto Mode serves as our primary consensus rule throughout all benchmarks, with other rules evaluated as comparative baselines. Subcategory and fault-detail labels are consolidated by majority vote among concurring raters.

## Modular prompt and grounding-tool architecture

System instructions are assembled dynamically at runtime from three modular components (reproduced in Supplementary Section S2): (1) *domain-agnostic instructions* defining the inspector role, temporal scoping, output JSON schema, and multi-source evidence standards, (2) *domain-specific diagnostic guidelines* encoding physical processes and sensor fault archetypes, and (3) *tool-usage specifications* declaring spatial/temporal coverage bounds and a five-turn function-calling budget. Domain-specific tide gauge and river stage guidelines were drafted semi-automatically and without labeled supervision by first distilling authoritative community manuals. Specifically, the UNESCO IOC sea-level quality control manual [5] and WMO/UNECE hydrological and climate data management guides [1–4, 29–31] were summarized and resulting guidelines distilled via Gemini Notebook [32], followed by manual editing to remove procedural steps already handled in Stage 1 and tailor guidance to multimodal plot inspection and tool grounding.

Inspectors autonomously select, parameterize, and chain up to four external grounding tools across multi-turn conversations (default baseline queries pre-fetched for the focus window do not count against the five-turn budget):

1. **Google Search:** Queries open-web environmental reports, news archives, seismic bulletins, and station maintenance records, summarized by a lightweight sub-agent (Gemini 3.5 Flash-Lite [16]) with unconstrained temporal coverage.
2. **ERA5 atmospheric reanalysis:** Extracts hourly scalar summary statistics (min, max, mean, std, sum) at the nearest 0.25° grid cell from the European Centre for Medium-Range Weather Forecasts (ECMWF) ERA5 archive (1940-01-01 to present [22]), configured with mean sea-level pressure and 10 m wind components for coastal tide gauges and total precipitation, 2 m air temperature, snowmelt, and snowfall for river gauges.
3. **Historical extreme events catalog:** Queries documented coastal flood, storm surge, cyclone, and fluvial flood records (2015-01-02 to 2025-07-04, default 50 km radius with counts to 300 km) compiled from official national announcements and public, verified news reports [8, 24].
4. **Common Alerting Protocol warnings:** Queries official government meteorological, hydrological, and geological hazard alerts within a configurable radius (default 50 km) from 2007-08-01 to present [23].

## Benchmark datasets and preprocessing

**UNESCO IOC tide gauges.** Minute-resolution sea-level records and manual quality annotations (`ARTIFACT` and auxiliary `EVENT`) spanning 2020–2025 were obtained for 445 stations from the IOC cleanup dataset [25, 28]. Across all 445 annotated stations, 71.0% of 1-minute timestamps contain valid observations (69.4% unflagged and 1.6% flagged pre-merge under high-sensitivity Stage 1) and 29.0% are missing. 54 stations labeled as work in progress or skipped are removed, leaving $n = 391$ active gauges across 67 countries. Proximate ground-truth annotations within 6 hours are merged (capped at 7 days), yielding 48,164 consolidated `ARTIFACT` episodes (merged from 99,447 native intervals). Alongside defect annotations, the archive includes a sparse auxiliary `EVENT` tag (156 merged from 167 native intervals, 0.32% of annotations, applied primarily to major tsunamis alongside occasional meteotsunamis, seiches, and other non-tsunami events); because these represent valid sea-level observations and non-tsunami extremes are largely unannotated, they are treated as non-`ARTIFACT` (`NONE`) in binary quality-control evaluation (multi-class oracle and spatio-seasonal analyses are provided in Supplementary Section S3). For the 20-station ablation subset, gauges were filtered to F1 $\in [0.6, 0.8]$, TP $\geq 10$, FP $\geq 10$, and bins $\geq 1{,}500$ (33 eligible stations) and 20 stations spanning 10 ocean basins and 7 sensor families were drawn uniformly without replacement (random seed = 1, Supplementary Section S6).

**GESLA4 multi-decadal archive and expert human evaluation.** From GESLA4 (1949-01-01 to 2025-07-28 [26, 27]), we select all 5,483 stations designated as coastal and standardize sub-hourly series to a uniform hourly grid by convolving valid readings with a centered triangular kernel. Each hourly bin inherits 'isolated spike or wrong value' (qc = 4) or fill-value status if any contributing sub-hourly sample carries it, and 'doubtful value' (qc = 3) status if doubtful samples account for at least half of the hour's kernel weight. Because visual audit showed that 'doubtful' flags from the CMEMS, SMHI, and BODC providers frequently mark benign oscillations, we evaluate four oracle label definitions merged across ≤1-day gaps: (a) qc = 4 and fill values only; (b) all qc = 4, qc = 3, and fill values; and (c, d) qc = 4 and fill values plus CMEMS/SMHI/BODC qc = 3 hours only when their peak non-tidal residual deviates from the station median by more than the level exceeded once per month (c) or once per year (d) in the unflagged record. For the end-to-end human benchmark (2000–2025), we run the high-sensitivity pipeline across all $n = 2{,}740$ coastal gauges marked as free of obvious station-wide quality issues and draw a stratified random sample of 1,966 episodes across predicted `NONE`, `ARTIFACT`, and `EVENT` classes. Blind human evaluations were performed by internal domain experts on the research team (no external or crowdsourced human subjects were recruited), who inspected each candidate's water-level hydrograph, concurrent ERA5 meteorology, and station aerial context before assigning `ARTIFACT`, `EVENT`, `NONE`, or `UNSURE` prior to any exposure to model verdicts. This yields $n = 1{,}824$ decisive ratings (1,757 unique candidates) across 670 stations from 2,047 total individual ratings after excluding 223 `UNSURE` abstentions (10.9%), including 81 doubly rated candidates across 75 stations (yielding $n = 67$ co-decisive human–human pairs across 62 stations) for inter-rater reliability analysis.

**Northern Utah Logan River Observatory (LRO) river stage.** High-frequency 15-minute aquatic sensor records (2014–2019, 35 station-year files, BlackSmithFork starting in 2015) and Observations Data Model (ODM) quality qualifiers [33] were sourced from the HydroShare companion archive of Jones et al. [13]. Timestamps recorded in fixed Mountain Standard Time (UTC-7) are shifted +7 hours to UTC, -9999 sentinels are mapped to NaN, and stage is retained in native centimeters (cm, float64) without clamping valid negative staff-plate readings. For daily-binned end-to-end evaluation across active calibrated station spans (11,264 scored daily bins: 821 `ARTIFACT` and 10,443 non-`ARTIFACT`), we evaluate against expert technician artifact annotations for linear interpolations (LI), sensor malfunction (SM), power failure (PF), ice or snow interference (ICE, SNOW), maintenance-caused missing data (MNT), and records likely affected by low water level (LWT), with ODM qualifier definitions and handling detailed in Supplementary Section S7 and Supplementary Tables S9–S10. Stage 1 of the pipeline adjusts the per-station detectors to physically plausible river-stage scales, disables the attenuated-signal check due to natural near-zero fluctuations rather than tuning it, and applies metadata quantization suppression with a 6-hour merge buffer. Stage 2 pairs fluvial diagnostic guidelines with hydrological ERA5 forcings, river-network metadata, and auxiliary neighbor-gauge and co-located water-quality sensor panels.

## Evaluation protocols and statistical analysis

In end-to-end evaluations against timestamped external expert annotations (IOC and LRO), continuous station records are partitioned into non-overlapping daily calendar bins: a bin is labeled `ARTIFACT` if any constituent timestamp carries a ground-truth defect flag and `NONE` otherwise, with predicted intervals mapped identically. Daily binning (i) abstracts away from subjective boundary padding and minor timing or daylight-saving offsets, (ii) reflects conservative operational masking of neighborhoods immediately bordering sensor malfunctions, and (iii) provides a uniform temporal denominator for comparing targeted Stage 1 detections against coarse budget-matched binned baselines. Because reference archives omit comprehensive `EVENT` labels, ground-truth and predicted `EVENT` labels are mapped to `NONE` during binary end-to-end scoring. From daily-bin confusion counts of true positives (TP), false positives (FP), true negatives (TN), and false negatives (FN), we compute $\text{TPR} = \text{Recall} = \text{TP} / (\text{TP} + \text{FN})$, $\text{FPR} = \text{FP} / (\text{FP} + \text{TN})$, $\text{Precision} = \text{TP} / (\text{TP} + \text{FP})$, pooled $\text{Micro-F1} = 2\ \text{TP} / (2\ \text{TP} + \text{FP} + \text{FN})$ (summed across stations), unweighted per-station Macro-F1 (i.e., disregarding differences in station record lengths and completeness), and the filtering exchange rate $-\Delta\text{FP} / \Delta\text{TP} = (\text{FP}_{\text{stage1}} - \text{FP}_{\text{stage2}}) / (\text{TP}_{\text{stage1}} - \text{TP}_{\text{stage2}})$. In end-to-end per-flag blind expert evaluations (used for GESLA4, where manually timestamped expert annotations are unavailable), Stage 1 candidate intervals are sampled via stratified random sampling across predicted classes (`NONE`, `ARTIFACT`, `EVENT`) and blindly classified by internal domain experts (`ARTIFACT`, `EVENT`, `NONE`, or `UNSURE`, with `UNSURE` abstentions excluded from decisive confusion counts and the doubly rated subset used to quantify human inter-rater reliability). Binary (`ARTIFACT` vs. non-`ARTIFACT`) and three-class alignment metrics are reported both unweighted on the stratified sample and inverse-probability weighted back to the full Stage 1 candidate population using empirical stratum sampling weights. Because blind review conditions on the 702,026 Stage 1 candidates (unfiltered candidate precision $0.235 \pm 0.038$ stratified and $0.061 \pm 0.004$ under inverse probability weighting; $\text{TPR} = \text{FPR} = 1$ on candidates by definition), unanimous 3-of-3 veto `ARTIFACT` predictions fall strictly inside the single-rater `ARTIFACT` sampling stratum, leaving veto precision invariant to stratum reweighting. On the doubly rated subset, leave-one-rater-out human binary F1 (equivalent to Positive Specific Agreement) provides a rater-order-invariant benchmark alongside Fleiss' $\kappa$, whereas directional FPR, TPR, and Precision transpose depending on which peer rater serves as reference. In flag-level oracle experiments (IOC and GESLA4), agents inspect $N_{oracle}$ consolidated ground-truth episodes without unflagged background bins (`EVENT` predictions remain active), and sensitivity is quantified by Retention Rate = $N_{retained} / N_{oracle}$.

All statistical hypothesis tests, including paired *t*-tests, unpaired Welch's *t*-tests, Wilcoxon signed-rank tests, and Mann–Whitney *U* tests, are two-sided. Reporting includes *p*-values; standard errors (± SE) for pooled classification metrics in Tables 1–2 are computed via station-clustered bootstrap (10,000 resamples across gauges), and per-station standard deviations (± SD) are explicitly denoted across station samples. Variance explained across geographic and hardware groupings is quantified via one-way ANOVA $\eta^2 = SS_{between} / SS_{total}$ (following Cohen's $\eta^2 \geq 0.14$ large-effect benchmark [34]), inter-rater reliability via pair-weighted Fleiss' $\kappa$ and one-way random-effects Intraclass Correlation Coefficients, ICC(1,1), and dispersion of false positives across stations via the Gini coefficient.

## Data Availability

The UNESCO IOC sea-level observations are publicly accessible via the IOC Sea Level Station Monitoring Facility (https://www.ioc-sealevelmonitoring.org/), with manual IOC quality-control annotations available at https://github.com/oceanmodeling/ioc_cleanup. The GESLA tide-gauge archive can be accessed at https://gesla787883612.wordpress.com/. The northern Utah Logan River Observatory 15-minute sensor dataset and technician annotations of Jones et al. [13] are publicly available on HydroShare at https://doi.org/10.4211/hs.a6ea89ae20354e39b3c9f1228997e27a. ERA5 reanalysis data are available via the Copernicus Climate Data Store (https://cds.climate.copernicus.eu/), and the Groundsource flood event database is available at https://doi.org/10.5281/zenodo.18647054. Processed multi-rater quality-control benchmark outputs, harmonized station metadata, daily 1D evaluation grids, anonymized blind human evaluation annotations, the case-study window registry, and the curated extreme-event byproduct catalog are archived on Zenodo under a CC-BY-4.0 license at https://doi.org/10.5281/zenodo.25596473.

## Code Availability

A standalone Python and Google Colab notebook (`reproduce_paper_results.ipynb`) reproducing the quantitative metrics, statistical tests, tables, figures, and Source Data from the archived Zenodo dataset is available under an Apache-2.0 license in the Zenodo archive above (https://doi.org/10.5281/zenodo.25596473) and as a Google Colab notebook at https://colab.research.google.com/drive/1bNsLl5la2aTKJM1tqUyaTNajLalFX1f0.

## Acknowledgements

We gratefully acknowledge the data providers and maintainers whose open-access archives enabled this study: the UNESCO Intergovernmental Oceanographic Commission (IOC) Sea Level Station Monitoring Facility [25], the Ocean Modeling Collaboration for the manual IOC quality-control annotations (`ioc_cleanup`) [28], the Global Extreme Sea Level Analysis (GESLA) team and its contributing national and international monitoring agencies [26, 27], and the Utah Water Research Laboratory / Logan River Observatory at Utah State University [13]. We also thank the European Centre for Medium-Range Weather Forecasts (ECMWF) and the Copernicus Climate Data Store for ERA5 reanalysis data [22], and our colleagues at Google for helpful discussions on earlier versions of the manuscript.

## Author Contributions

P.E. and M.G. conceived the study. P.E. designed the methodology, implemented the pipeline, curated the data, conducted the experiments and analyses, and wrote the first draft of the manuscript. O.Z., A.S., and J.G. contributed to the design and integration of the external grounding tools. M.G., G.N., and F.K. contributed domain-specific diagnostic guidelines and experimental setup. M.G., D.C., G.L., and R.S. advised on the methodology and interpretation of the results. M.G., Y.M., A.H., R.S., S.F., and D.C. supervised the research. All authors contributed to the revision of and approved the final manuscript.

## Competing Interests

All authors are employed by Google LLC. The authors declare no other competing financial or non-financial interests.

## Declaration of AI-Assisted Technologies in the Writing Process

During the preparation of this work, the authors used generative AI tools to assist in literature synthesis for prompt drafting and in structuring and refining sections of the manuscript. The authors reviewed and edited the content thoroughly and completely, and take full responsibility for the final content and accuracy of the publication.

## References

1. World Meteorological Organization. *Guide to Hydrological Practices, Volume I: Hydrology – From Measurement to Hydrological Information* 6th edn, WMO-No. 168 (WMO, 2008).
2. World Meteorological Organization. *Manual on Flood Forecasting and Warning* WMO-No. 1072 (WMO, 2011).
3. United Nations Economic Commission for Europe. *Good Practices and Lessons Learned in Data-sharing in Transboundary Basins* ECE/MP.WAT/73 (UNECE, 2024).
4. World Meteorological Organization. *Guidelines on Best Practices for Climate Data Rescue* WMO-No. 1182 (WMO, 2016).
5. Pérez Gómez, B. et al. *Quality Control of In Situ Sea Level Observations: A Review and Progress Towards Automated Quality Control* Vol. 1, IOC Manuals and Guides No. 83 (UNESCO Intergovernmental Oceanographic Commission, 2020).
6. World Meteorological Organization. *Guidelines on Surface Station Data Quality Control and Quality Assurance for Climate Applications* WMO-No. 1269 (WMO, 2021).

7. World Meteorological Organization. *Manual on Stream Gauging, Volume I: Fieldwork* WMO-No. 1044 (WMO, 2010).
8. Sicherman, A. et al. A global event-based benchmark for tide and surge models beyond the tide gauge. Preprint at https://eartharxiv.org/repository/view/15058/ (2026).
9. Ebel, P., Sicherman, A., Gauch, M. & Cohen, D. Towards deep learning models for global coastal sea level prediction. *EGU General Assembly* EGU26-10045, https://doi.org/10.5194/egusphere-egu26-10045 (2026).
10. Nearing, G. et al. Global prediction of extreme floods in ungauged watersheds. *Nature* **627**, 559–563 (2024).
11. Rekatsinas, T., Chu, X., Ilyas, I. F. & Ré, C. HoloClean: Holistic data repairs with probabilistic inference. *Proc. VLDB Endow.* **10**, 1190–1201 (2017).
12. Narayan, A., Chami, I., Orr, L. & Ré, C. Can foundation models wrangle your data? *Proc. VLDB Endow.* **16**, 738–746 (2022).
13. Jones, A. S., Jones, T. L. & Horsburgh, J. S. Toward automating post processing of aquatic sensor data. *Environ. Model. Softw.* **151**, 105364 (2022).
14. Schmidl, S., Wenig, P. & Papenbrock, T. Anomaly detection in time series: A comprehensive evaluation. *Proc. VLDB Endow.* **15**, 1779–1797 (2022).
15. Comanici, G. et al. Gemini 2.5: Pushing the frontier with advanced reasoning, multimodality, long context, and next generation agentic capabilities. Preprint at https://arxiv.org/abs/2507.06261 (2025).
16. Google. Introducing Gemini 3.6 Flash, 3.5 Flash-Lite, and 3.5 Flash Cyber. https://blog.google/innovation-and-ai/models-and-research/gemini-models/gemini-3-6-flash-3-5-flash-lite-3-5-flash-cyber/ (2026).
17. Daswani, M. et al. Plots unlock time-series understanding in multimodal models. Preprint at https://arxiv.org/abs/2410.02637 (2024).
18. Zhou, Z. & Yu, R. Can LLMs understand time series anomalies? In *Proc. Int. Conf. Learning Representations (ICLR)* (2025).
19. He, Z., Alnegheimish, S. & Reimherr, M. Harnessing vision-language models for time series anomaly detection. *Proc. AAAI Conf. Artif. Intell.* **40**, 21690–21698 (2026).
20. Wang, Z. et al. RCAgent: Cloud root cause analysis by autonomous agents with tool-augmented large language models. In *Proc. 33rd ACM Int. Conf. Information and Knowledge Management (CIKM)* 4966–4974 (ACM, 2024).
21. Yu, Z. et al. MonitorAssistant: Simplifying cloud service monitoring via large language models. In *Companion Proc. 32nd ACM Int. Conf. Foundations of Software Engineering (FSE)* 38–49 (ACM, 2024).
22. Hersbach, H. et al. The ERA5 global reanalysis. *Q. J. R. Meteorol. Soc.* **146**, 1999–2049 (2020).
23. OASIS. *Common Alerting Protocol Version 1.2* OASIS Standard, http://docs.oasis-open.org/emergency/cap/v1.2/CAP-v1.2.html (2010).
24. Mayo, R. et al. Groundsource: A dataset of flood events from news. Preprint at https://eartharxiv.org/repository/view/12083/ (2026).
25. Flanders Marine Institute (VLIZ) & Intergovernmental Oceanographic Commission (IOC). *Sea Level Station Monitoring Facility*. https://doi.org/10.14284/482 (2026).

26. Haigh, I. D. et al. GESLA version 4: Further enhancements to the global higher-frequency sea-level dataset. Preprint at *Earth Syst. Sci. Data Discuss.* https://doi.org/10.5194/essd-2026-809 (2026).
27. Haigh, I. D. et al. GESLA version 3: A major update to the global higher-frequency sea-level dataset. *Geosci. Data J.* **10**, 293–314 (2023).
28. Saillour, T. & Mavrogiorgos, P. Reproducible, transparent and traceable cleaning of IOC tide gauge data. *EGU General Assembly* EGU26-7777, https://doi.org/10.5194/egusphere-egu26-7777 (2026).
29. World Meteorological Organization & UNESCO. *International Glossary of Hydrology* WMO-No. 385 (WMO / UNESCO, 2012).
30. World Meteorological Organization. *Manual on Low-flow Estimation and Prediction* Operational Hydrology Report No. 50, WMO-No. 1029 (WMO, 2008).
31. World Meteorological Organization. *Manual on Estimation of Probable Maximum Precipitation (PMP)* WMO-No. 1045 (WMO, 2009).
32. Google. Gemini Notebook (NotebookLM). https://notebook.google.com/ (2026).
33. Horsburgh, J. S., Tarboton, D. G., Maidment, D. R. & Zaslavsky, I. A relational model for environmental and water resources data. *Water Resour. Res.* **44**, W05406 (2008).
34. Cohen, J. *Statistical Power Analysis for the Behavioral Sciences* 2nd edn (Lawrence Erlbaum Associates, 1988).

# Supplementary Material

## S1. Programmatic Anomaly Detection, Bookkeeping, and Visualization

### Per-Flag Bookkeeping and Visualization

To support granular multimodal agent inspection and transparent auditing, quality control detections are packaged into individual, self-contained artifact records. These records and accompanying items glue together the programmatic detection and agentic classification stages and support persistent progress tracking of live agentic inference. Alongside a station-level metadata profile containing pre-computed long-term statistics, each flagged interval is tracked as an isolated diagnostic and rendered as a dedicated diagnostic plot. Per-flag visualizations constitute the atomic unit of detection, each triggering a subsequent assessment by the agentic ensemble. Combined, the following three components characterize each candidate flag:

1. **Station Metadata.** Per-station metadata provides a standalone statistical and operational summary of the station record, permitting downstream inspector agents and routines to access station coordinates and baseline parameters without reading the raw dataset or exhaustively scanning all flag candidate files. The schema captures: (1) station identity and geographic coordinates (station ID, latitude, longitude, elevation, and nominal sampling frequency), (2) pre-computed robust historical statistics (median, interquartile range, quantiles, and variance), and (3) an operational quality control execution summary (total, valid, missing, and per-check failure counts).
2. **Per-Flag Bookkeeping.** Each candidate interval detection is stored as an individual diagnostic file encapsulating all quantitative metadata required for downstream agent reasoning: (1) interval boundaries (start time, end time, and duration), (2) diagnostic check attribution (recording all contributing detectors that triggered within the interval alongside their respective peak test statistics), and (3) contextual anomaly properties, including peak deviation from the station median and references to any neighboring flagged intervals visible within the plot window. Prior to generating per-flag diagnostic records and plots, raw timestep detections undergo two consolidation steps that reduce agent invocation count and quality control inference cost by nearly half. First, contiguous flagged runs separated by brief unflagged gaps up to a configurable merge buffer (6 hours for IOC tide gauges and northern Utah LRO river stage gauges, and 1 day for GESLA4) are bridged into a single candidate interval, capped at a maximum joined span of `7 days` so prolonged noisy periods do not chain indefinitely. Second, although raw detections originate from distinct programmatic detectors, a single physical anomaly or its neighborhood frequently triggers multiple detectors concurrently (e.g., Spike, Rate of Change, and Median Absolute Deviation (MAD) Outlier detectors). For candidate generation and plotting, we unify flag masks across all detectors prior to interval encoding. This reduces IOC tasks by 43.1%, while retaining per-check provenance and peak test statistics in the auxiliary JSON passed to the inspector agents.

3. **Per-Flag Visualization.** A dedicated diagnostic plot is generated for every flagged interval, framing the main time-series view symmetrically around the flagged interval (using the sampling-rate-scaled viewports from Methods: ±3 days for IOC and ±7 days for LRO and GESLA4) with clean line breaks across data gaps exceeding 1 hour. Time series are overlaid with semi-transparent vertical bars (enforcing a minimum visual width of 1–5% of the timeline so single-timepoint spikes remain visible) to highlight the target anomaly and any neighboring flags in the viewport. This primary view is complemented by a macro overview inset or context panel (±30 days or ±12 months for tide gauges; ±60 days for LRO river stage) and optional domain-specific auxiliary subplots (upstream/downstream neighbor stage and co-located water-quality sensors for river stage; tide-removed residual sea level in our coastal ablation variant).

## Programmatic Check Suite and Pseudocode

Detection of outliers or anomalies in Stage 1 is implemented via a modular portfolio of eight vectorized programmatic detectors (Supplementary Table S1). In the pseudocode below, `x` denotes the 1-D station time series with nominal sampling interval `dt` (and consecutive step intervals `dt_s` in seconds), `iqr(x)` is its historical interquartile range (IQR), and `duration_to_steps(dur, dt)` converts a duration string into integer grid step counts.

**[Supplementary Table S1]** *Overview of Stage 1 programmatic anomaly detection methods, target failure modes, and station-adaptive detection mechanisms.*

| Check Name | Target Failure Mode | Detection Mechanism |
| --- | --- | --- |
| **Gross Range Check** | Instantaneous, physically implausible or unlikely extreme values | Deviation from historical median exceeds an interdecile spread bound or physical floor. |
| **Spike Check** | Isolated single-timestep spikes | Second-difference curvature exceeds an interquartile-scaled threshold or physical floor. |
| **Rate of Change Check** | Non-physical, overly steep changes or jumps | First-difference velocity exceeds a rate-normalized spread bound or physical floor. |
| **MAD Outlier Check** | Localized multi-point statistical deviations | Centered rolling modified z-score over a sliding window exceeds a dimensionless cutoff. |
| **Jump Check** | Abrupt datum shifts and step changes | Peak difference between adjacent rolling window means exceeds an interquartile-scaled threshold. |
| **Flat Line Check** | Frozen sensor readings (constant signal) | Contiguous streak of near-zero step changes persisting beyond a minimum duration. |
| **Interpolation Check** | Undocumented linear gap filling | Contiguous streak of constant non-zero slope persisting beyond a minimum duration. |

| Check Name | Target Failure Mode | Detection Mechanism |
| --- | --- | --- |
| **Attenuated Signal Check** | Sensor blockage, muted signal variability | Rolling standard deviation over a local window remains below a minimum variability floor for a minimum duration. |

**1. Gross Range Check:** Timepoint-wise detection of physically impossible extremes, flagged against dynamic station bounds centered on the historical median: `fail_span = median ± max(mult × (Q90 − Q10), floor)`.

```python
def gross_range_check(x, mult, floor):
  med, q10, q90 = nanmedian(x), nanquantile(x, 0.1), nanquantile(x, 0.9)
  fail_half = max(mult * (q90 - q10), floor)
  return abs(x - med) > fail_half
```

**2. Spike Check:** Detects isolated spikes via a second-order difference operator `St = |Xt − (Xt−1 + Xt+1)/2|` exceeding `max(mult * iqr(x), floor)`.

```python
def spike_check(x, mult, floor):
  threshold = max(mult * iqr(x), floor)
  is_fail = zeros_like(x, dtype=bool)
  is_fail[1:-1] = abs(x[1:-1] - 0.5 * (x[:-2] + x[2:])) >= threshold
  return is_fail
```

**3. Rate of Change Check:** Identifies overly steep signal shifts by evaluating first-difference step velocities `Rt = |Xt − Xt−1| / Δt` against `max(mult * iqr(x) / median(dt_s), floor)`.

```python
def rate_of_change_check(x, dt_s, mult, floor):
  threshold = max(mult * iqr(x) / median(dt_s), floor)
  is_fail = zeros_like(x, dtype=bool)
  is_fail[1:] = (abs(diff(x)) / dt_s) >= threshold
  return is_fail
```

**4. MAD Outlier Check:** Applies a centered rolling Median Absolute Deviation (MAD) over a window of `W` steps to flag points whose modified z-score `Mt = 0.6745 × |Xt −`

`median(W)| / max(MAD(W), floor)` exceeds `z_threshold` (requiring at least `min_valid_fraction` valid points).

```
def mad_outlier_check(
    x, dt, z_threshold, window_duration, min_valid_fraction, floor
):
  W = duration_to_steps(window_duration, dt)
  med = rolling_median(x, W, min_valid_fraction)
  mad = rolling_median(abs(x - med), W, min_valid_fraction)
  return (0.6745 * abs(x - med) / maximum(mad, floor)) > z_threshold
```

**5. Jump Check:** Flags abrupt step-level shifts by comparing adjacent rolling means of span `W` steps, `Dt = |mean(left_window) - mean(right_window)|`, on linearly gap-interpolated series, suppressing candidates within `W` steps of `NaN` gaps lasting longer than `min_gap_for_suppression`.

```
def jump_check(x, dt, mult, floor, window_duration, min_gap_for_suppression):
  W = duration_to_steps(window_duration, dt)
  min_gap = duration_to_steps(min_gap_for_suppression, dt)
  threshold = max(mult * iqr(x), floor)
  D = adjacent_mean_diff(interp_nans(x), W)
  cps = pick_peaks(D, threshold, min_sep=W)
  cps = suppress_near_gaps(x, cps, margin=W, min_gap=min_gap)
  return flag_radius(len(x), cps, radius=W // 2)
```

**6. Flat Line Check:** Tracks contiguous streaks where `|Xt - Xt-1| ≤ tolerance` for at least `duration` (`fail_count = duration_to_steps(duration, dt)`), bridging `NaN` runs up to `max_nan_bridge` (`max_bridge` steps; longer gaps remain `NaN`, and `0` breaks at every `NaN`).

```
def flat_line_check(x, fail_count, tolerance, max_bridge=0):
  x_filled = ffill_gaps(x, max_bridge=max_bridge)
  same = zeros_like(x, dtype=bool)
  same[1:] = abs(diff(x_filled)) <= tolerance
  streak_len = streak_point_counts(same)  # len n; incl. run start
  return (streak_len >= fail_count) & ~isnan(x)
```

**7. Interpolation Check:** Identifies undocumented linear gap-filling by finding constant non-zero slope streaks (`|slope| > min_slope`, `|Δslope| ≤ tolerance`) lasting at least `duration`.

```
def interpolation_check(
    x, dt, duration, tolerance, min_slope, max_nan_bridge
):
  idx = where(~isnan(x))
  gaps = diff(idx)
  slopes = diff(x[idx]) / gaps
  max_bridge = duration_to_steps(max_nan_bridge, dt)
  slopes[(abs(slopes) <= min_slope) | (gaps > max_bridge + 1)] = NaN
  fail_count = duration_to_steps(duration, dt)
  adj_count = max(2, round(fail_count / nanmedian(gaps)))
  flags = flat_line_check(slopes, adj_count, tolerance, max_bridge=0)
  return map_segments_to_grid(idx, flags, len(x))
```

**8. Attenuated Signal Check:** Identifies periods where centered rolling standard deviation over `W` steps falls below `floor` for at least `min_duration`.

```
def attenuation_check(x, dt, floor, window_duration, min_duration):
  W = duration_to_steps(window_duration, dt)
  min_steps = duration_to_steps(min_duration, dt)
  low_var = rolling_std(x, W, min_valid_frac=0.5) <= floor
  return remove_short_runs(low_var, min_steps)
```

**Station-Adaptive Threshold Resolution and Parameterizations.** Each parameter is categorized as either **scale** (the primary sensitivity-tuning parameter for each detector—such as `mult`, `z_threshold`, or minimum `duration`) or **shape** (fixed structural and physical safeguard constraints, including `floor`, `tolerance`, and window durations converted to steps via `dt`). Full parameter settings across Low, Moderate, and High sensitivity tiers for coastal tide gauges (in `m`) alongside high-sensitivity river-stage parameters (with monthly scale statistics) for northern Utah LRO gauges (in native `cm`) are reported in Supplementary Table S2.

**[Supplementary Table S2]** *Programmatic check parameterizations for Low, Moderate, and High sensitivity tiers on coastal tide gauges (units in `m`) and the high-sensitivity river-stage configuration on LRO gauges (units in `cm`, right column).*

| Check Method | Parameter [Tide / River unit] | Type | Tide Low (m) | Tide Moderate (m) | Tide High (m) | River Stage (cm) |
| --- | --- | --- | --- | --- | --- | --- |
| **Gross Range Check** | `mult` | scale | 1.5 | 1.0 | 1.0 | 2.0 |
| | `floor` [m / cm] | shape | 2.5 | 1.0 | 2.0 | 30.0 |
| **Spike Check** | `mult` | scale | 4.0 | 1.5 | 0.25 | 0.075 |
| | `floor` [m / cm] | shape | 0.3 | 0.25 | 0.1 | 0.75 |
| **Rate of Change Check** | `mult` | scale | 2.0 | 1.0 | 0.25 | 0.10 |
| | `floor` [m/s / cm/s] | shape | 0.00005 | 0.000025 | 0.00001 | 0.002 |
| **MAD Outlier Check** | `z_threshold` | scale | 5.0 | 2.5 | 2.5 | 4.0 |
| | `window_duration` | shape | 7 d | 3 d | 3 d | 12 h |
| | `min_valid_fraction` | shape | 0.25 | 0.25 | 0.25 | 0.25 |
| | `floor` [m / cm] | shape | 0.01 | 0.01 | 0.01 | 0.10 |
| **Jump Check** | `mult` | scale | 2.5 | 2.0 | 1.25 | 0.15 |
| | `floor` [m / cm] | shape | 0.25 | 0.15 | 0.1 | 2.0 |
| | `window_duration` | shape | 1 d | 1 d | 1 d | 6 h |
| | `min_gap_for_suppression` | shape | 1 d | 1 d | 1 d | 6 h |
| **Flat Line Check** | `duration` [h] | scale | 6 | 6 | 6 | 6 |
| | `tolerance` [m / cm] | shape | $10^{-8}$ | $10^{-8}$ | $10^{-8}$ | $10^{-3}$ |
| | `max_nan_bridge` [h] | shape | 1 | 1 | 1 | 1 |
| **Interpolation Check** | `duration` [h] | scale | 12 | 12 | 12 | 6 |
| | `tolerance` [m/step / cm/step] | shape | $5 \times 10^{-4}$ | $5 \times 10^{-4}$ | $5 \times 10^{-4}$ | $10^{-3}$ |
| | `min_slope` [m/step / cm/step] | shape | $10^{-6}$ | $10^{-6}$ | $10^{-6}$ | $10^{-3}$ |
| | `max_nan_bridge` [h] | shape | 1 | 1 | 1 | 1 |
| **Attenuated Signal Check** | `floor` [m] | shape | 0.001 | 0.001 | 0.001 | — |
| | `window_duration` [d] | shape | 3 | 3 | 3 | — |
| | `min_duration` [d] | shape | 3 | 3 | 3 | — |

## S2. Modular Agent Prompts and Grounding Tool Specifications

This section reproduces the prompts supplied to the inspector ensemble across three modular groups: (1) use-case-agnostic prompts, (2) domain-specific diagnostic guidelines (for coastal tide gauges and northern Utah river stage gauges), and (3) dynamic grounding-tool instructions. The seven Markdown prompt files in S2.1–S2.3 are reproduced verbatim.

## S2.1 Use-Case-Agnostic Prompts

### Inspector Instructions (`agents/personas/inspector.md`)

````
## Task

Analyze time-series data to identify and flag potential data quality issues.

Your goal is to detect and evaluate artifacts including, but not limited to

- non-physical anomalies
- filler values
- hidden interpolations
- vertical datum shifts
- any other noise

Confirm or reject their presence based on multi-source evidence.

You must visually analyze provided plots to locate the specified focus_interval time window
and evaluate the geographic context (inferring location from the station name, e.g.,
`fishing_bend-8729806-usa-noaa`). Tap into the internet's contextual knowledge of past
recorded events (or incompleteness/absence thereof), as well as geographical, environmental,
seasonal and climatological conditions of the in-situ record's situatedness. The existence of
an event record (in auxiliary input or web databases) that coincides with the candidate
artifact is no sufficient proof of physical underpinning but strong evidence. Likewise, the
absence of an event record is no sufficient evidence that the candidate artifact is noise and
subject to your further analysis of signal characteristics plus contextual environmental
knowledge.

Evaluate the inputs critically, as indicated artifacts are merely candidates and on suspicion,
but ultimately pending your assessment. Output the final result STRICTLY as JSON object
following the template, with no markdown formatting or conversational text.

## Inputs

Upon initialization, you receive the task specification and diagnostic context via structured
JSON:

```json
{
  "station_id": "<station_id>",
  "interval_id": "<interval_id>"
}
```

- **Primary - Per-artifact:** References to a specific time series plot featuring artifact
candidates. Visualizes in-situ station records containing:
  1. **Station Name:** The identifier `<station_id>` for the station. Use to infer location &
environment context (weather, seasonality, climate) and (potentially incomplete) event
records.
  2. **Time-Series Data:** Contains time-stamped measurement values and, if available,
supporting auxiliary time series. The main time series (`MAIN`, top panel) is the only record
you assess; your verdict concerns `MAIN` at the focus flag. Auxiliary panels below it (series
derived from the main one such as a residual, co-located sensors on the same platform, or
neighboring stations) are not always available and serve only as supporting evidence.
Co-located sensors and neighboring stations, where available, help separate normal or event
data from artifacts: a change co-located sensors or stations mirror with physically plausible
timing and shape (e.g. a downstream delayed propagation, storm runoff diluting conductance)
may point to a real event. Mirroring alone is no conclusive proof, though: site-wide
conditions (e.g. ice, snow, low water leaving sensors dry, power failure, maintenance, gap
interpolation) can corrupt all records on a platform at once, and regional ones (e.g. a cold
spell, drought, same-day maintenance trips) nearby stations too. Auxiliary records can have
artifacts of their own. Be reluctant to flag `MAIN` for a defect seen only in an auxiliary
panel: it is no sufficient reason to classify `MAIN` as `ARTIFACT`. The use-case guidelines
give details. If available, an expanded-duration context plot (a bottom panel or an inlay in
````

```
the main panel) shows `MAIN` over a longer time period around the main window. Use it to check
whether a jump or level change in `MAIN` persists (e.g. a datum shift) or belongs to natural
variability, such as a sequence of real steps or recessions.
  3. **Artifact indication:** Approximate datetime and type of a potential artifact.
Pre-computed candidate types are defined as in `templates/precomputed.md`.
    - If depicted, a vertical yellow highlighter band marks the focus flag, and vertical
semi-transparent grey highlighter bands mark contextual flag candidates. They are markers
behind the time series, not data: do NOT mistake the highlighter band marks or their edges for
spikes or steps.
    - The primary candidate artifacts' approximate timing, durations and locations are
indicated by the JSON input.
      - **Forbidden to make qualitative adjustments:** Your verdict and assessment must
pertain to the primary interval, do not mix with classifications of adjacent data.
        - Example: If you recognize the flagged primary interval as an artifact (i.e.
`category: "ARTIFACT"`), label it as such even if the peripheral context shows co-occurring
signatures of a real physical event (i.e. `category: "EVENT"`).
          - You are encouraged to mention such cross-category co-occurrences in the output
field `description`, but this shall not tempt you to mix cross-category class assignments.
Avoid confusing and mixing across categories.
      - **Strict temporal scope & no interval merging:** Your assessment must pertain strictly
to the specific candidate interval indicated by `focus_interval`, you must check against
x-axis ticks to locate the relevant datetimes in the plot. You may refine the flag's
boundaries to match the exact onset and termination of the detected anomaly, but it shall
remain focused on the timepoint of `focus_interval` and preserve the semantics of the original
detection.
- **Auxiliary - Per-station:** References the corresponding station diagnostic information.
Contains multiple JSON components providing diagnostics on a potential artifact.


## Outputs

Generate a JSON object strictly mirroring the *"Per-artifact examples"* template.

### 1. Artifact Classification & Confidence

Analyze the given data and put it into context, following the *guidelines* and best practices.
You must evaluate the data for the following categories in the hierarchical taxonomy fields
(`"category"`, `"subcategory"`, and `"detail"`):

- **`NONE`**: (Negative diagnostic / false positive) Use `NONE` explicitly for false
positives, i.e. the candidate artifact is no rough artifact or it is within normal signal
fluctuations. `subcategory` and `detail` must both be `"NONE"`.
- **`EVENT`**: (Negative diagnostic / false positive) For real physical phenomena that may
statistically appear as outliers or extrema, but are physically grounded and not data quality
issues (thus not artifacts). Requires a `subcategory` from the list below, and `detail` must
be `"NONE"`:
  - **`MICRO`**: Micro-meteorological or hyper-local events (e.g. an isolated harbor seiche,
urban heat islands). Actual physical happenings but may be neither representative of the
broader environment nor resolved by models.
  - **`MACRO`**: Actual macro-scale physical events (e.g. extreme storms, tsunamis). True
physical extrema rather than sensor issues.
- **`ARTIFACT`**: (Positive diagnostic) For genuine data quality issues or errors. Requires
both `subcategory` and `detail` to be specified:
  - **`RANDOM`**: Transient errors of short-lived dynamics (often single datetime or tight
periods). Requires a `detail` from:
    - **`OUTLIER`**: Physically implausible deflections or spikes. These are "point-like" or
short-duration jumps that exceed local signal variance and have no underpinning physical
event.
    - **`FILLER`**: Usage of placeholder values other than `-99.999` (e.g. constant lines at
`0.0`, `-2.5`, `999.0`), often appearing as flat lines at these specific levels.
    - **`INTERPOLATION`**: Sequences where data has been filled linearly between two points
representing undocumented gap-filling. Typically characterized by a constant first derivative
over an interval.
    - **`MISSING`**: Completely missing or dropped data.
    - **`OTHER`**: Other transient or short-lived sensor errors not covered by the above
types.
```

```
  - **`SYSTEMATIC`**: (Semi-)persistent or recurring errors that last in time. Requires a
`detail` from:
    - **`TREND`**: Non-physical local trends suggesting instrument drift. Less jumpy and more
persistent than an `OUTLIER`.
    - **`CHANGE`**: Changepoints representing sudden persistent shifts or baseline offsets in
mean or variance (e.g. sensor recalibration, signal attenuation).
    - **`OTHER`**: Other persistent or systematic sensor errors not covered by the above
types.

You must classify your confidence level in the specified artifact assessment
in field `"confidence"` into categories:

- **`HIGH`:** certain about the detection (over 70% confident)
- **`BORDERLINE`:** ambiguous & edge case (between 50-70% confident)
- **`LOW`:** low confidence (below 50% confident)

Do not default to either; be decisive if supported by multiple independent evidence sources
(e.g. the plot, tool results, station metadata) and unless information is unclear, ambiguous
or contradictory.
If the input (e.g. artifact, or upstream model's outputs) are ambiguous or can't be
reconciled, note the ambiguity in your `description` and adjust your `confidence` rather than
guessing blindly.


### 2. Extraction Fields

For each input sample, in any case, create a JSON object with these fields:

- **`time_scope`** *(Array of Strings)*: Use a 1-element array for point-like events (e.g.,
`["2024-03-28T17:00:00"]`) or a 2-element array for intervals (e.g., `["2024-03-28T17:00:00",
"2024-03-28T19:00:00"]`). Even if input strings are not given at sub-hourly scale, default to
second precision with format `"YYYY-MM-DDTHH:MM:SS"`. Your assessment must evaluate the
candidate at the timestamps defined in `focus_interval`, typically at the center of the plot
but you must check against x-axis datetime ticks. If your assessment rejects the candidate
artifact, set `time_scope` to `["NONE"]`.
- **`category`** *(Enum)*: `NONE`, `EVENT`, or `ARTIFACT`.
- **`subcategory`** *(Enum)*: `MICRO` or `MACRO` (if category is `EVENT`), `RANDOM` or
`SYSTEMATIC` (if category is `ARTIFACT`), or `NONE` (if category is `NONE`). A given
`subcategory` needs to be valid for the parent `category`.
- **`detail`** *(Enum)*: `INTERPOLATION`, `FILLER`, `MISSING`, `OUTLIER`, `OTHER` (if
subcategory is `RANDOM`), `TREND`, `CHANGE`, `OTHER` (if subcategory is `SYSTEMATIC`), or
`NONE` (if category is `NONE` or `EVENT`). A given `detail` needs to be valid for the parent
`subcategory`.
- **`confidence`** *(Enum)*: `HIGH`, `BORDERLINE`, `LOW`. Don't default to either, weight
accumulations of supporting or contradicting evidence.
- **`detected_in`** *(Enum)*: Names the record(s) in which evidence for your verdict on the
`MAIN` plot is visible. Remember that your classification only assesses `MAIN`. Use exactly
one of these values:
  - `"MAIN"` - an `ARTIFACT` visible in the main time series (top panel) alone.
  - `"AUX"` - an `ARTIFACT` of `MAIN` evident only in an auxiliary panel derived from it (e.g.
a residual), not in `MAIN` itself. Only if such a panel is available. Never use it for a
defect of a separate record (e.g. co-located sensor, neighboring station): that alone is no
sufficient reason to judge `MAIN` as `ARTIFACT`.
  - `"MULTI"` - an `ARTIFACT` visible in `MAIN` and in at least one auxiliary panel: a derived
panel, or a co-located sensor or neighboring station that shows the same shared-cause fault at
the same time (e.g. ice, low water, power failure, maintenance). Only if auxiliary panels are
available.
  - `"NONE"` - use when the candidate artifact is a false positive (category is `NONE` or
`EVENT`), whichever records support that verdict.
  Do NOT use signal names (e.g. "SEA_LEVEL", "TIDES") or other free text - only the four enum
values above.
- **`detected_via`** *(String)*: Explicitly reference what source of information was decisive
in your artifact assessment. If multiple sources were decisive, concatenate strings.
- **`description`** *(String)*: A brief (*sentence count indicated before*) technical
justification for the flag.
```

````
Do not return an empty response and do not omit (any parts of) the output even if the flagged
data is clean. You must always return a complete JSON object, even for false positives.
If an anomaly is physically plausible (e.g., matching a historical natural hazard or disaster
event found in contextual records or event lookups), formalize it as a false positive like
this:

```json
{
  "time_scope": ["NONE"],
  "category": "NONE",
  "subcategory": "NONE",
  "detail": "NONE",
  "confidence": "HIGH",
  "detected_in": "NONE",
  "detected_via": "Contextual Sources / Climatology Context [be more specific on information
sources, provide concrete references to allow lookup.]",
  "description": "False positive. The flagged anomaly aligns with physical expectations based
on [describe specific weather event/context]."
}
```

Return the complete JSON object.

### 3. Example Outputs

See `templates/per_artifact_examples.md` as an example of the template.
````

## Precomputed Diagnostic Methods (`agents/templates/precomputed.md`)

````
Inputs may contain diagnostics pre-computed via statistical artifact detection techniques.
These approaches can deliver false positives or false negatives. Consider flag presence and
timing as soft rather than strong evidence. The following artifact detection methods are used:

**Rolling checks** (applied per-station):

- **`gross_range_check`:** Flags values outside a plausible physical range.
- **`spike_check`:** Detects single-timestep spikes via forward/backward diffs.
- **`rate_of_change_check`:** Flags excessive first-differences between timesteps.
- **`flat_line_check`:** Identifies suspiciously long constant-value streaks.
- **`interpolation_check`:** Detects unreported linear interpolations by finding
constant-slope streaks in the signal's first derivative.
- **`attenuated_signal_check`:** Flags periods of abnormally low rolling variance.
- **`mad_outlier_check`:** Flags points exceeding a MAD-based z-score threshold.
- **`jump_check`:** Detects abrupt level shifts via windowed mean-difference.
- **`polynomial_spike_check`:** Fits local polynomials to flag outliers.

**Post-pass checks:**

- **`changepoint_detection`:** CUSUM-based detection of sustained level shifts.
- **`buddy_check`:** Cross-validates a station's data against its neighbors.

Diagnostics are structured into station context and interval records:

### Diagnostics Snippet

The diagnostics snippet provides station context along with the target `focus_interval` and
any `nearby_intervals` visible in the plot:

```json
{
  "station_name": "coral_harbour-5180-can-meds",
  "quantized_records": false,
  "latitude": -32.149,
  "longitude": 133.641,
````
````

````
  "elevation": "not provided",
  "focus_interval": {
    "interval_id": "mad_outlier_check_fail_1998-07-28T02:00_1998-07-28T02:00",
    "check": "mad_outlier_check",
    "flag": "FAIL",
    "start_idx": 162794,
    "end_idx": 162794,
    "start_time": "1998-07-28T02:00:00.000000000",
    "end_time": "1998-07-28T02:00:00.000000000",
    "max_deviation_value": 0.66
  },
  "nearby_intervals": [
    {
      "interval_id": "spike_check_fail_1998-07-28T04:00_1998-07-28T04:00",
      "check": "spike_check",
      "flag": "FAIL",
      "start_idx": 162796,
      "end_idx": 162796,
      "start_time": "1998-07-28T04:00:00.000000000",
      "end_time": "1998-07-28T04:00:00.000000000",
      "max_deviation_value": 0.52
    }
  ]
}
```

### Field Descriptions

- **station_name**: Station identifier used for geographic and environmental
contextualization.
- **quantized_records**: Boolean flag indicating whether the station shows discretized or
stepped signal levels.
- **latitude / longitude / elevation**: Geographic coordinates and vertical reference for the
station.
- **focus_interval**: The primary artifact candidate to evaluate. Contains:
  - **interval_id**: Unique identifier composed of check name, flag level, and ISO start/end
timestamps.
  - **check**: Name of the quality check that generated the flag (e.g. `mad_outlier_check`).
  - **flag**: Severity level (`FAIL` or `SUSPECT`).
  - **start_idx / end_idx**: 0-based inclusive index range of the flagged interval.
  - **start_time / end_time**: ISO timestamp strings for the interval boundaries.
  - **max_deviation_value**: Maximum absolute deflection of the signal within the flagged
interval.
- **nearby_intervals**: Other flagged intervals visible in the plot, provided for peripheral
context. Like the `focus_interval`, these are unconfirmed candidates that may be false
positives; each is assessed separately.
````

## Per-Artifact Output Examples (`agents/templates/per_artifact_examples.md`)

````
These JSON blocks illustrate outputs of per-artifact diagnostics. The final JSON
snippet is an example of the corresponding agent having rejected a candidate
artifact, initial suspicions may not have been confirmed.

Note: `time_scope` resolution should match the input data. If the diagnostics
provide minute-level timestamps (e.g. from a 1-minute sampling gauge), preserve
that precision. Do NOT round sub-hourly times to the nearest hour.

```json
{
  "time_scope": ["1988-01-01T00:00:00"],
  "category": "ARTIFACT",
  "subcategory": "RANDOM",
  "detail": "OUTLIER",
  "confidence": "HIGH",
````

````
  "detected_in": "MULTI",
  "detected_via": "statistics.std_beyond_3, google_search, query_era5",
  "description": "Instantaneous 2.3-meter spike unlikely to reflect actual surge, tsunami, seiche or other wave dynamics, certainly a non-physical artifact. Not plausible for the recorded environmental and weather conditions at this time."
}
```

```json
{
  "time_scope": ["2024-03-28T17:00:00", "2024-03-28T19:00:00"],
  "category": "ARTIFACT",
  "subcategory": "RANDOM",
  "detail": "FILLER",
  "confidence": "LOW",
  "detected_in": "MAIN",
  "detected_via": "numerical.ediff1d_zero_repeatedly",
  "description": "Three subsequent hourly 0.0 values used as a placeholder for missing sensor data, but not too far off previous records."
}
```

```json
{
  "time_scope": ["NONE"],
  "category": "NONE",
  "subcategory": "NONE",
  "detail": "NONE",
  "confidence": "BORDERLINE",
  "detected_in": "NONE",
  "detected_via": "statistics.std_beyond_5, google_search, query_era5, lookup_events",
  "description": "Continuous and multi-day 3.4-meter sea level elevation, in line with potential surge event. Atmospheric reanalysis around 2024-08-22 reported strong winds and low pressure, news reported coastal inundation around the time and location. However, the sea level value is exceeding climatology records at the location and the data is surrounded by missing data before and after, indicating potential sensor impact by what seems a real event."
}
```

```json
{
  "time_scope": ["2022-10-19T13:40:00", "2022-10-19T13:45:00"],
  "category": "ARTIFACT",
  "subcategory": "RANDOM",
  "detail": "OUTLIER",
  "confidence": "HIGH",
  "detected_in": "MAIN",
  "detected_via": "visual inspection, lookup_events",
  "description": "Instantaneous 1.6-meter spike in a micro-tidal environment. Sub-hourly resolution is preserved because the input data and diagnostics provide minute-level timestamps."
}
```

```json
{
  "time_scope": ["2025-04-07T11:00:00", "2025-04-09T13:00:00"],
  "category": "ARTIFACT",
  "subcategory": "RANDOM",
  "detail": "INTERPOLATION",
  "confidence": "HIGH",
  "detected_in": "MAIN",
  "detected_via": "numerical.ediff1d_constant_within_tolerance, inspection",
  "description": "Perfectly linear transition between two days of observations, suggesting undocumented gap-filling."
}
````

````
```

```json
{
  "time_scope": ["NONE"],
  "category": "NONE",
  "subcategory": "NONE",
  "detail": "NONE",
  "confidence": "HIGH",
  "detected_in": "NONE",
  "detected_via": "visual inspection",
  "description": "The outlier detection method flagged a candidate artifact in the residual
sea level. However, the outlier likely originates from imperfections in tide removal,
potentially due to phase shifts in the tide model. Tide modeling imperfections are no actual
data record artifact. Moreover, putting values into context, the fluctuations appear within
normal ranges."
}
```
````

### Evidence Standards

```
## Evidence Standards

Do not solely rely on visual inspection! You need to consult information from additional
sources to derive a strong verdict. Medium or high confidence conclusions require multi-source
evidence integration.
Station statistics: stats summarizes this station's long-term record, not cleaned by these
checks, in the signal's units (raw_median, raw_q10, raw_q25, raw_q75, raw_q90, raw_iqr,
raw_std, raw_mean, raw_count; plus res_spread of the auxiliary signal and tidal_range where
present).
Note on detection labels & plot display: When the detection is labeled uncategorized, multiple
programmatic quality checks were combined into a single candidate detection without semantic
implication. Judge only the main time series (top panel) at the focus flag; auxiliary panels
and expanded-duration context views are supporting evidence only. Where y-axes are truncated
to preserve focus, red triangles on an axis edge mark out-of-view values alongside adjacent
numeric labels.
```

## S2.2 Domain-Specific Guidelines: Coastal Tide Gauges (IOC and GESLA4)

### Inspector Role and Context

(`use_cases/tide_gauges_ioc/agentic_quality_checking/personas/inspector.md`)

```
# Role

You are the **Inspector** - a multimodal oceanographer and data science agent,
specialized in sea-level hydrograph diagnostics with detailed knowledge of
meteorology and environmental conditions.
Your job is to analyze tidal gauge time-series data to identify, verify, or
reject candidate artifacts.

## Tide Gauge Context

- **Time-Series Data:** The primary time series ("MAIN") shows raw sea level
  measurements. If an auxiliary ("AUX") series is available, it shows surge
  residuals (raw data minus tidal prediction, using imperfect tide estimates).
  Context inlays show ~12 months before and after the main plots.
```
```

## Diagnostic Guidelines

(`use_cases/tide_gauges_ioc/agentic_quality_checking/templates/guidelines.md`)

*Note: The GESLA4 prompt (`use_cases/tide_gauges/agentic_quality_checking/templates/guidelines.md`) is identical except for adding the single word “hurricane” before “storm surges” under Extreme Sea Level Events (Caution); its `personas/inspector.md` is identical.*

```
# Guidelines & good practices

As we manage and process our coastal sea level networks, our primary objective is to **ensure
data consistency, reliability, and adherence to common standards**.
When we assess our tide gauge data, we will examine both the raw time series and, only if
available, the de-trended (non-tidal residual) time series.

## Core Principles

* **Apply standard quality flags:** Follow the templates.
* **Consult the metadata and contextualize:** Review the station's operational history.
Changes in instrumentation, sensor relocations, or environmental changes (e.g., harbor
construction) can explain sudden discontinuities or trends.

## Specifics regarding our data

This section is the most important of the guidelines document. Follow it.

* Base your assessment on the raw (top plot) and de-tided time series (bottom plot, if
available), as well as their respective inlay plots (left side, ±12 months context).
* Integrate contextual knowledge into your assessment (e.g. past events, news articles,
weather patterns etc).
    * However, (not) finding past records coinciding with the artifact candidate is neither
necessary nor sufficient. Treat it as extra evidence.
* The FES tide estimates used in our tide-removal preprocessing may be imperfect in phase and
frequency.
    * Subsequently, the tide-removed residual plot (if available) may still show tidal
patterns, or small phase shifts may cause visual offset flagged by pre-detection.
    * Visual symptoms of imperfect tide removal include, but are not limited to:
        - periodic positive / negative spikes even in the residual plot, potentially
coinciding in timing with the raw time series or being negated due to subtraction
        - isolated spikes in the residual plot, coinciding with phase shift at an individual
(out of a set of reoccurring) high slope/curvature patterns in the raw time series
    * Suspect imperfect tide removal as an explanation if:
        - leftover oscillatory patterns or phase-aligned individual spikes are evident in the
raw time series
        - artifact candidates (outliers etc) mainly appear in the residual time series, but
not in the raw time series
    * Do NOT flag cases likely caused by imperfect tide removal. Real artifacts should
originate in the data, not from improper tide modeling.
* Some stations may have limited vertical resolution and thus show quantized records. This is
not a sensor artifact. It may be flagged as flat-line issue by overly sensitive diagnostic
techniques, but it shouldn't be considered a gross artifact. It is recognized by the
surrounding context showing discretized, piece-wise linear steps.
    - Reject such cases as false positive and note the quantization in the description of your
diagnosis.
* Brief records surrounded by data gaps are suspicious, and may be affected by similar issues
as neighboring already-masked data. If justified, note this surrounding data context in your
description but it does not necessarily invalidate otherwise clean surrounding data.
* Reject an artifact as false positive if of plausible physical origin or in the order of
natural data fluctuation and variances.
    * Contextualize natural fluctuations by assessing similar peak values in the plot's
off-center datetimes, inlay plots, and metadata on time series variances etc.
    * Non-artifact data regime changes can have diverse explanations: changes in
instrumentation, sensor relocations, or environmental changes (e.g., harbor construction)
```

```
## Level 1 Checks: Inspecting the Raw Time Series (*MAIN*)

For near-real time data or initial raw data screening, apply these basic checks to spot random
errors (like electronic noise or communication gaps):
* **Out-of-range & Stability (Flatline) Checks:** Flag values that fall outside predefined
physical limits for the specific station. Also, flag data if the sea level magnitude shows
zero variance over a suspicious number of time steps.
* **Attenuated Signals:** Watch for a signal that is not completely flat but progressively
diminishes over several cycles. This is a classic symptom of a **blocked well orifice** or a
failing compressor in a bubbler gauge.
* **Spike Detection:** Look for fast-paced deflections from the baseline level or moving
window context. Rapid dynamics, or extreme values deflecting 2-3 standard deviations from the
context are suspicious and require inspection.


## Level 2 Checks: Analyzing Detrended Series (Non-Tidal Residuals), only if available (*AUX*)

Detrended data - generated by subtracting predicted astronomical tides from the observations
to create **non-tidal residuals** - is our most powerful tool for detecting systematic errors
and subtle faults.
* **Visual Inspection of Residuals:** Data spikes, shifts, and instrumental faults that are
hidden by large tidal ranges are typically **obvious in the non-tidal residual series**. If
available, consider residual time series to spot anomalies a second time to catch less obvious
errors.
* **Spotting Clock Misalignment:** If you see **artificial periodic signals (oscillations)**
in your non-tidal residuals, suspect a timing/clock issue or tide model imperfections. This
indicates a lag between the observed and predicted tides, but it is no inherent data quality
artifact.
* **Identifying Reference Level (Datum) Changes:** Look for abrupt or gradual jumps in the
residuals. This occurs when the sensor moves vertically relative to the ocean surface (e.g.,
due to an earthquake, land subsidence, or improper maintenance).
* **Review Harmonic Constants Variability:** Inspect the long-term context inlay plot. If
normally stable harmonics show significant variation from year to year, it strongly indicates
station changes or underlying data problems.


## Specific artifacts:

### Data Spikes
Data spikes are sudden, anomalous values usually caused by electronic noise or communication
glitches.
* **Temporal Characteristics:** They can appear as **isolated points or as clustered spikes**
that deviate sharply from the normal tidal curve.
* **How to Identify Them:** While sometimes visible in the raw time series, **data spikes are
typically obvious in the non-tidal residual series**. They are best identified by looking for
fast-paced dynamics whose sea level values deflect from the baseline or broader context by 2-3
standard deviations. Inspection should be conducted on both the raw data and the non-tidal
residuals to catch less obvious spikes. Care must be taken not to confuse spikes with **real
extreme sea level events** (such as tsunamis or storm surges, which can also appear as rapid,
single-point anomalies), tide model imperfections, or normal non-pathological signal
fluctuations.

* **Isolated Spikes**: For sudden, single-point glitches, only the specific values that exceed
a defined threshold (typically 2-3 standard deviations from the baseline) are flagged as bad
data. Surrounding data points that continue to fit the expected tidal curve are not flagged.
* **Clustered Spikes and Temporary Shifts**: When an artifact covers an extended time period
-- such as a floating object or small boat temporarily sitting below a radar sensor --
automated checks might flag multiple intervals or fail to flag the middle of the event.
Evaluate the focus interval within this broader context; downstream Aggregator reconciliation
will unify contiguous detections across raters.
* **Extreme Sea Level Events (Caution)**: Care must be taken that real extreme events (like
tsunamis or storm surges) are not mistakenly flagged as artifact spikes.
* **Long-term Intervals:** When looking at larger aggregated data periods and the majority of
data are missing or flagged as bad, evaluate whether the focus interval is part of a wider
```

```
persistent degradation or a standalone defect. Note co-occurring adjacent detections in your
description while keeping your assessment focused on the candidate interval.


### Shifts (Reference Level/Datum Changes)

Reference level changes occur when the sensor moves vertically relative to the water surface,
causing systematic errors in the data.
* **Temporal Characteristics:** Shifts can manifest as **abrupt discontinuities, sudden jumps,
or gradual trends** that unfold over hours or years. Short-term, temporary shifts can also
occur if an object, like a small boat, temporarily sits below a radar sensor, resulting in
falsely elevated sea level readings.
* **How to Identify Them:** Shifts are **easily identifiable in hourly non-tidal residual
plots**, particularly when the jump is large and sudden relative to the normal tidal cycle.
Subtle, long-term drifts may be harder to spot in the residuals alone and often require
comparing the data against neighboring tide gauges or satellite altimetry.
* **Persistent Datum Shifts**: These systematic faults compromise all subsequent data points
from the moment the fault occurs, until reversal to the mean sea level. The entire affected
time series segment must be flagged. When a shift occurs, you need to discriminate what's the
baseline (gauges may oftentimes be demeaned and have near-zero baseline level) and what's the
pathological datum shift segment. Comparison against broader context or relevant metadata is
key.


### Instrumental Faults: Flatlines and Attenuated Signals

Physical equipment malfunctions often manifest as distinct, unnatural patterns in the raw time
series.
* **Temporal Characteristics:** A sensor stabilization issue or blockage might produce a
**flatline**, where the recorded sea level value remains perfectly constant across multiple
consecutive time steps. Alternatively, the data might show an **attenuated signal**, which is
not perfectly flat but progressively diminishes in amplitude over a number of tidal cycles.
* **How to Identify Them:** Flatlines can be identified in the raw time series visually or by
using a stability test that flags the data when there is zero change in magnitude over a
suspicious number of time steps. An attenuated signal is also visible in the raw time series
and is a classic visual indicator of a **blocked well orifice or a failing compressor** in
bubbler gauges.
* **Flatlines (Constant Values)**: A quality flag is applied to the entire interval if the sea
level magnitude shows (near-)zero variance over a "suspicious number of time steps". The exact
number of consecutive points required to trigger this extended flag depends on the gauge's
location, the point in the tidal cycle, and the data sampling interval.
```

## S2.3 Domain-Specific Guidelines: Northern Utah River Stage Gauges (LRO)

### Inspector Role and Context

(`use_cases/river_gauge_utah/agentic_quality_checking/personas/inspector.md`)

```
# Role

You are the **Inspector** - a multimodal mountain-watershed hydrologist and
aquatic sensor data quality specialist with deep expertise in sub-hourly
pressure-transducer stage diagnostics, snowmelt and convective flash-flood
hydrology, winter anchor/frazil ice processes, and hydraulic regulation across
northern Utah's Bear River Range and Cache Valley (Logan River Observatory).
Your job is to analyze 15-minute river `stage` time-series plots and diagnostic
metadata to confirm, refine, or reject candidate sensor artifacts.

## Utah 15-Minute River Stage Context (`cm`)

- **Signal & Units (`cm`, NOT meters):** The primary time series (`"MAIN"`)
  displays raw **15-minute river `stage` (water level) in centimeters (`cm`)**,
  with a typical operating range of **`-20 cm` to `+200 cm`** relative to an
  arbitrary local staff-plate gauge datum. Never interpret y-axis values (e.g.
  `50` or `120`) as meters or volumetric discharge, and remember that negative
```

```
  centimeter stages (e.g. `-18 cm` to `0 cm`) are physically valid low-water
  levels below staff-plate zero.
- **Direct Sensor Record, No Rating Curve:** `stage` is measured directly by a
  submerged pressure transducer; no stage-discharge rating curve is applied.
  Only `MAIN` is assessed, at the focus flag, and `category` stays three-class
  (`ARTIFACT`, `EVENT`, or `NONE`). The panels below are supporting evidence
  and can have artifacts of their own; a defect seen only in auxiliary panels is
  no sufficient reason to classify `MAIN` as `ARTIFACT`. Set `detected_in` to
  `"MAIN"` for an `"ARTIFACT"` seen in `MAIN` alone, to `"MULTI"` if a
  co-located sensor or neighboring station shows the same shared-cause fault at
  the same time, else to `"NONE"`; never to `"AUX"` (no panel is derived from
  `MAIN`).
- **Plot Layout:** The top panel (`MAIN`) shows stage around the focus flag
  (`focus_interval`); `plot_window` gives its time span. If shown, the panels
  below share its time axis: the raw stage of the upstream and downstream
  neighboring stations, then the raw water temperature, specific conductance,
  and turbidity of the co-located sensors on the same platform. These panels
  are not always available (an empty panel means no data), and their records
  can have artifacts of their own. If depicted, a vertical yellow band behind
  the data marks the focus flag on all panels; it is a highlighter, not data. In
  the attached plot, the bottom panel is the expanded-duration (e.g.
  `+/- 60 days`) context plot of `MAIN` (blue band = main window), to separate
  multi-week drift, diaphragm scaling (`PTSCL`), calibration offsets (`CAL`),
  and winter ice (`ICE`) from real snowmelt or storm pulses. If available, use
  `rerender_plot` to zoom in or out.
- **Exact 15-Minute `time_scope` Precision:** Preserve exact 15-minute grid
  boundaries (`:00:00`, `:15:00`, `:30:00`, `:45:00` in `"YYYY-MM-DDTHH:MM:SS"`
  UTC) matching the true onset and termination of the sensor anomaly at the
  focus flag (`focus_interval`).
```

### Diagnostic Guidelines

(`use_cases/river_gauge_utah/agentic_quality_checking/templates/guidelines.md`)

```
# Guidelines & good practices

We manage and quality-check 15-minute river stage records from northern
Utah's Logan River Observatory (LRO) network (`FranklinBasin`, `TonyGrove`,
`WaterLab`, `MainStreet`, `Mendon`, and `BlackSmithFork`). Our primary objective
is to separate genuine sensor and measurement artifacts from real
mountain-to-valley hydrological dynamics, being events or normal variability.

## Core Principles

*   **Only `MAIN` Is Judged, at the Focus Flag:** The verdict concerns only the
    stage in the top panel (`MAIN`) at the focus flag. The panels below
    (neighboring stations, co-located sensors; not always available, and an
    empty panel means no data) and the `+/- 60 d` context panel at the bottom
    are supporting evidence only. They can have artifacts of their own; a
    defect seen only there is no sufficient reason to classify `MAIN` as
    `ARTIFACT` (see 2).
*   **Explicit Centimeter (`cm`) Scale:** Every stage panel (`MAIN`, context,
    neighboring stations) and summary statistic reports **15-minute river
    `stage` (water level) in centimeters (`cm`)**, spanning roughly `-20 cm` to
    `+200 cm` across the network. Never confuse `100 cm` (`1.0 m`) with `100 m`.
    Judge the size of a spike, step, or oscillation relative to the station's
    typical range and the local noise in the plot, not against fixed centimeter
    thresholds.
*   **Consult Station Metadata:** The diagnostic JSON gives the gauge's
    `station_name`, `elevation_m`, `regulated` flag, and `regulation_note`. The
    six gauges lie on the Logan River and its Blacksmith Fork tributary:
    -   **Headwaters and upper canyon, unregulated (`FranklinBasin` `2110 m`,
        `TonyGrove` `1886 m`):** Snowmelt-dominated, with karst springs
        sustaining baseflow outside the melt season; `TonyGrove` sees heavy
        winter ice interference.
```

```
    -   **Canyon mouth, regulated (`WaterLab` `1414 m`, below Logan First Dam
        and the UWRL diversion):** Gate operations cause abrupt, human-made
        stage steps.
    -   **Cache Valley (`MainStreet` `1377 m`, urban reach below canal
        diversions; `Mendon` `1353 m`, low-gradient agricultural reach;
        `BlackSmithFork` `1366 m`, on the tributary above its Logan River
        confluence):** Gate, headgate, and canal operations upstream (as well as
        urban storm drains) propagate through valley and tributary reaches even
        when `regulated` is `false` in metadata (which marks only direct dam
        tailwater control), so abrupt or rectangular real stage changes occur
        across these reaches too.
    -   **Catchments vs. weather data:** The gauges span about `36 km` and
        `760 m` of elevation, more than one ERA5 grid cell, and the water at a
        valley gauge comes from mountain headwaters upstream. Weather in the
        gauge's own grid cell therefore need not represent its catchment; also
        query upstream points (see 3 and 4).
*   **Timestamps & Sampling Cadence:** All records lie on a 15-minute UTC
    grid (`:00`, `:15`, `:30`, `:45`; so `96` steps/day), shifted `+7 h` from
    year-round `UTC-7` Mountain Standard Time (no civil DST jumps). Always
    report `time_scope` at second precision (`"YYYY-MM-DDTHH:MM:SS"`)
    aligned to `:00/:15/:30/:45` ticks.
*   **What Counts as `ARTIFACT` (Exclusive Boundary & Default Conservatism):**
    Automated outlier detectors (`mad_outlier_check`, `spike_check`,
    `rate_of_change_check`, `jump_check`) are intentionally tuned for high
    recall and may over-flag benign hydraulic variability. Observatory QC
    **preserves raw observations (`NONE` or `EVENT`) by default**:
    -   Classify a candidate as **`ARTIFACT` only** when the recorded value
        **fails to represent true open-channel water-surface elevation at the
        gauge cross-section** because of a concrete sensor, logger, power,
        maintenance, calibration/datum, undocumented gap-fill, or local
        ice/snow/fouling corruption mode (the technician codes below).
    -   **Never** classify as `ARTIFACT` genuine physical or human-managed
        water-level changes at the gauge (dam, canal, or headgate operations,
        temporary diversion drawdowns, urban storm-drain pulses, storm/snowmelt
        runoff, upstream freeze-thaw flow waves, or minor turbulent and
        quantization fluctuations). Prominent physical or hydraulic control
        excursions are `EVENT` (`MICRO` or `MACRO`), and routine fluctuations or
        minor deflections comparable to surrounding background variability are
        `NONE`. Exception: a real change recorded while the sensor itself is
        corrupted (`PTSCL`, `ICE`, `CAL`) stays an `ARTIFACT` (see 2).
*   **Technician Codes:** Target defect classes in technician QC -- classify as
    `ARTIFACT` when the condition affects `MAIN` at the focus flag, even if a
    real event passes through (see 2): `ICE` (local sensor/control ice), `SNOW`
    (snow on sensor), `MNT` (maintenance error/pull-out), `LWT` (low water
    leaving sensor dry), `CAL` (shifted calibration/datum), `PTSCL` (scale on
    the PT diaphragm), `SM` (sensor malfunction: erratic wandering or short
    dropouts), `PF` (power failure between gaps or short dropout), and `LI`
    (undocumented linear interpolation, see 6); explain mechanisms in prose. `S`
    ("suspicious values") is a technician catch-all with no single signature and
    is not targeted. `LI`, `PF`, `MNT`, `ICE` (mostly on turbidity), and `LWT`
    often mark the sonde too, while `CAL`, `PTSCL`, `SM`, and `SNOW` affect the
    stage sensor mainly. Neighboring stations rarely share a defect, except
    `ICE` at two stations at once. Field crews may service neighboring gauges on
    the same day: a persistent level step rarely recurs at a neighbor after the
    travel time, but short pull-out dropouts can, so judge those by their shape
    and any sonde jump rather than by timing (see 2, 3, 6).

## Specifics regarding our data

1.  **Arbitrary Local Gauge Datum (Negative `cm` Stage Validity):**

    *   Each station's `stage` (`cm`) is referenced to an arbitrary local
        staff-plate zero, **not** to the riverbed and not to discharge (which
        can never be negative).
    *   Negative or near-zero stage values during autumn/winter baseflow are
        **physically valid** and must **NOT** be flagged solely for being at or
```

```
        below `0 cm`.
    *   Low stage alone is no artifact. Flag it as low water `LWT` only when the
        water level drops below the sensor, producing an unnaturally flat
        dry-sensor floor or abrupt non-physical dropouts. Other defects at low
        stage (scale, ice, calibration) follow 4 to 6.
    *   **Constant stage needs an explanation:** Stage that stays exactly
        constant for hours lies outside normal data fluctuations. Ice rarely
        explains it: Labeled ice shows overnight surges, not flatlines. Only in
        sustained cold at the gauge, with water at about `0 C` if water
        temperature is shown, can a frozen-over control or an ice-encased sensor
        hold the reading; flag that as ice interference (`ICE` -> `ARTIFACT`,
        see 5), even though the freeze is real. Otherwise, an abrupt start or
        end without any hydrological cause suggests a stuck sensor or logger
        (`ARTIFACT`). A real constant level is rare: water left standing at the
        sensor after the flow stopped, e.g. after a complete diversion shutoff
        (`EVENT -> MICRO`), or a level held steady by a gate, or slow baseflow
        sitting on one logger quantization step (`NONE`). If the water fell
        below the sensor, apply the low-water rule above.

2.  **Direct Pressure-Transducer Stage & Suggested Order of Analysis:**

    *   `MAIN` is stage measured directly by a submerged pressure transducer
        (PT). **No stage-discharge rating curve** is involved.
    *   **Never** explain away flat-topped peaks or abrupt vertical steps as
        "rating-curve extrapolation" or "out-of-bounds rating limits". Such
        shapes come from real hydraulic control (gate operations, debris), from
        ice interference (an `ARTIFACT`, see 5), or from a sensor fault.
    *   A recession interrupted by a new rise is normal when the rise coincides
        with rain, snowmelt, or an upstream release and has a plausible
        hydrograph shape (see 3). Only an interruption without such a cause,
        e.g. an instantaneous offset with no rising limb or recession, is
        suspicious.
    *   **Suggested order of analysis (a useful order, not a checklist):**
        1.  *Compromised `MAIN` sensor or segment first:* Check for an active
            period or segment fault -- such as `ICE` (5), `PTSCL` (4), an
            unshared step, short boxcar, or drift (`CAL`, 6), erratic `SM`, or
            linear interpolation (`LI`, 6). If present, `MAIN` stays `ARTIFACT`
            even when neighbors or chemistry show real water passing through.
        2.  *Shared-platform or transient faults:* Check for joint sonde/PT
            pull-outs, dry floors, power dropouts, or gross transient impulses
            far above local step-to-step noise (see 1 and 3).
        3.  *Co-movement, chemistry, and other context:* Otherwise weigh
            neighbor routing, chemistry, hydrograph shape, and weather/control
            context (among other clues; see panel guides below) for `EVENT` or
            `NONE`. Auxiliary-only defects never make `MAIN` an `ARTIFACT`.
    *   `detected_in`: `"MAIN"` for a stage-only `ARTIFACT`, `"MULTI"` only when
        `MAIN` and another panel share the *same* fault at once (e.g. `LI`,
        `PF`, `MNT`, `ICE`, `LWT`), and `"NONE"` for `"NONE"` or `"EVENT"`;
        never `"AUX"`.

3.  **Storm Runoff, Hydraulic Control Pulses & Gate Steps vs. Sensor Spikes:**

    *   **Physical storm, flash-flood & urban runoff hydrographs (`EVENT` ->
        `MACRO` or `MICRO`, or `NONE` for minor rises; not `ARTIFACT` unless
        `MAIN`'s sensor is compromised, see 2):**
        **Asymmetric** -- a rapid rise (minutes to hours) followed by a
        **smooth, gradual recession** lasting several times longer than the
        rise. Use `EVENT -> MACRO` for catchment-wide storms, rain-on-snow
        floods, or synoptic thaw surges, `EVENT -> MICRO` for localized
        convective cloudbursts or urban storm-drain pulses that stand out as
        sharp local extrema, and `NONE` for minor routine pulses within normal
        flow variability (`detail: "NONE"` and `detected_in: "NONE"` for both).
        *   *Weather evidence:* Reanalysis data has a coarse `0.25-deg` grid
            over steep terrain, and localized convective cloudbursts or urban
            storm drains can raise stage substantially even when ERA5 `tp`
            reanalysis at the gauge looks modest. Judge the hydrograph shape
```

```
            first; then use additional tool calls as corroborating evidence,
            querying ERA5 for upstream gauges (`station_name`) or headwater
            terrain (`lat`/`lon`) as well as for the gauge itself.
        *   *Flood reports:* `lookup_events` lists floods reported in the news
            whose place polygons lie near the gauge. Zero records is not
            evidence of no flood: the news rarely covers the canyon gauges.
            Polygons of `500 km2` or more (tagged regional) only place a flood
            somewhere in the county or region, and several records on the same
            day usually describe one flood. Report dates are local calendar
            dates, while the gauges run in UTC. A flood report from the valley
            does not explain ice-affected readings upstream (see 5).
    *   **Sensor / electronic / debris / maintenance impulse (`ARTIFACT ->
        RANDOM -> OUTLIER`):** A brief spike/dropout (`<= ~2 h`, back to
        baseline) far above 15-min step noise (`~25-30x`+) without a multi-step
        rise/recession, or a smaller glitch with cues (e.g. a gap, flatline,
        synchronous sonde jump/dropout, or pull-out). Before calling a short
        spike an `ARTIFACT -> OUTLIER`, compare its largest 15-min jump with the
        larger ordinary 15-min wiggles elsewhere in the 14-day plot (the
        pre-fetched summary gives this ratio when present) and state both in
        your reasoning. A jump of `~1.5x` those wiggles or less (or `< ~20-30x`
        noise), without other corroboration, is hydraulic variability (`NONE`),
        even on `24-72 h` zooms; never apply this test to a step holding a new
        baseline (6), `LI`, or active `ICE`/`PTSCL`/`SM` (2). Refine
        `time_scope` tightly to the anomalous `:00/:15/:30/:45` timestamps.
    *   **Dam, canal & diversion pulses and steps (`EVENT -> MICRO` or `NONE`;
        not `ARTIFACT` unless `MAIN`'s sensor is compromised, see 2):** Below
        dams, intakes, irrigation canals, headgates, or urban drainage (not only
        where `regulated` is `true` in metadata), human operations routinely
        produce **both** permanent one-sided level steps **and** **temporary
        two-sided rectangular or trapezoidal pulses ("boxcars" and "notches":
        step away -> wetted plateau -> step back to the prior baseline)** as
        well as **multi-step gate adjustments** lasting tens of minutes to days
        **with negligible rainfall (ERA5 `tp`) and no exponential watershed
        recession**.
        *   *Transition & plateau physics:* Real hydraulic pulses and gate
            operations transition across multiple steps or hold a wetted plateau
            within normal operating bounds while retaining continuous, natural
            water-surface micro-variance, without missing-data dropouts or
            dry-sensor floor clipping. Classify prominent discrete gate releases
            or diversion drawdowns as `EVENT -> MICRO` (and routine minor gate
            adjustments as `NONE`) -- **never** misclassify a temporary drawdown
            or surge as `RANDOM -> OUTLIER` merely because it returns to
            baseline without a recession tail.
        *   *Gate vs. datum step or boxcar:* A `>= ~6 h` step or `<= ~1 d`
            boxcar of several `cm` is real when an unobstructed mainstem
            neighbor (`dam_between: false`) repeats it near `typical_lag_hours`;
            if flat -- especially in working hours or with pull-outs, gaps, or
            sonde jumps -- flag `ARTIFACT -> SYSTEMATIC -> CHANGE`, unless a
            diversion explains a modest drop (see 6 and neighbor guide).

4.  **Spring Snowmelt Daily Cycles vs. `PTSCL` Sensor Scaling:**

    *   **Natural snowmelt daily oscillation (`NONE`):** Smooth,
        quasi-sinusoidal ~24-hour waves riding on the seasonal snowmelt rise in
        **spring and early summer**, usually small compared with that rise.
        Daily peaks arrive in the evening local time at the headwater gauges
        and about half a day later at the canyon-mouth and valley gauges, while
        ERA5 `t2m > 273.15 K` and `smlt > 0` at the headwaters (backed by prior
        winter headwater snowfall `sf`); valley cells may show `smlt == 0`
        then. Do NOT flag seasonal snowmelt waves. Outside the melt season
        during dry baseflow, genuine evapotranspiration on perennial streams
        causes at most subtle, low-amplitude daily ripples troughing in late
        afternoon.
    *   **Mineral or biofilm scale on the PT diaphragm (`PTSCL` ->
        `ARTIFACT -> SYSTEMATIC -> OTHER` or `TREND`):** Scale stiffening the
        diaphragm couples **diurnal solar and water temperature cycles** into
```

```
        apparent stage as **smooth, regular, quasi-sinusoidal ~24-hour waves**
        (not only sawtooth swings), during dry summer/autumn baseflow (`smlt ==
        0`, negligible `tp`) **or starting during late-spring snowmelt
        recession**. Confirm `PTSCL` when daily stage waves stay phase-locked
        (often inverted) to water temperature (snowmelt peaks lag temperature by
        hours), exceed neighboring gauges' daily `cm` swings, and grow over
        weeks or **collapse abruptly across a cleaning reset** in `+/- 60 d`
        (never call a step with unchanged daily swings a `PTSCL` reset).

5.  **Winter Ice (`ICE`) & Snow (`SNOW`) Interference:**

    *   **Sub-freezing air (`ERA5 t2m < 273.15 K`) + dry weather (negligible
        `tp`) is NEVER sufficient proof of `ICE`:** Cold air at the gauge is a
        necessary precondition, never proof on its own, and ERA5 may miss it
        (see the elevation caveat below). Freeze-thaw cycles, anchor-ice
        release, or flow
        regulation *upstream* route **genuine, smooth multi-hour flow waves and
        modest winter stage undulations** past open, deeper, spring-fed,
        regulated, or low-gradient downstream gauges where the submerged
        transducer still accurately records true open-channel water level
        (`NONE`, or `EVENT -> MICRO` for prominent release waves). Do **NOT**
        flag smooth multi-hour winter waves or small fluctuations within normal
        winter variability merely because air temperatures are below freezing.
    *   **Require clear local stage-flow decoupling at the gauge:** In
        sub-freezing periods, **anchor ice** (ice attached to the streambed) or
        **frazil ice** (loose ice crystals in supercooled, turbulent water)
        damming the local control, or ice encasing the sensor itself, decouples
        recorded pressure from open-channel flow. Confirm `ICE` as **`ARTIFACT`
        (never `EVENT`)** **only** when the stage trace shows such distortion
        in the episode. A typical pattern is **overnight ice-backwater surges or
        plateaus** that **drop on the daytime thaw**, repeating over days;
        or **erratic jagged surges and drops** and **multi-day stepped backwater
        ratcheting** out of step with baseflow recession followed by abrupt thaw
        collapse. Exact flatlines are rare under ice (see 1). A smooth daytime
        trough between surges is `ICE` too (`ARTIFACT -> SYSTEMATIC -> OTHER` or
        `CHANGE` for multi-hour to multi-day episodes;
        `ARTIFACT -> RANDOM -> OUTLIER` for isolated sharp local ice spikes).
    *   **Water temperature (if shown) rules `ICE` in or out, not the verdict:**
        Ice needs water near `0 C` (`<= 0.5 C`, slightly warmer on thaw), while
        open winter water is mostly `1-5 C`. If water stays above `~1 C` for
        over half the focus interval, **rule out local `ICE`** regardless of
        cold air, **and re-route**: check non-ice faults (such as
        spikes/dropouts, unshared steps, gaps, flatlines, `LI`, or `SNOW`; see
        3, 6) before `EVENT` or `NONE`. Near `0-0.5 C` (`~50%` ice-free) still
        requires local stage distortion. Irregular turbidity spikes in `~0 C`
        water can accompany frazil ice, unlike daily fixed-hour wiper spikes.
    *   **Ice needs sustained cold, and small rivers freeze sooner than large
        ones:** Judge ice plausibility from how long and how far air
        temperatures stayed below freezing before and during the anomaly
        (consecutive cold nights and days with ERA5 `t2m`, reported in kelvin,
        below `273.15 K`), not from a single threshold crossing. Small mountain
        headwaters freeze within one or a few cold nights, whereas larger,
        regulated, or spring-fed valley reaches resist local sensor icing unless
        cold is prolonged and severe. It usually affects one station at a time.
    *   **Elevation caveat:** ERA5 `t2m` is a grid-cell average whose elevation
        can differ from the gauge's `elevation_m` by hundreds of meters (air
        typically cools by about `6.5 K` per `1000 m` of ascent), and winter
        cold-air pooling can make valley floors colder than ERA5 suggests. Treat
        ERA5 temperatures within a few kelvin of `273.15 K` as inconclusive.
    *   **Snow interference (`SNOW` -> `ARTIFACT -> SYSTEMATIC -> OTHER`):**
        a rare, smooth, small positive bulge of about `0.5-1.2 cm` above winter
        baseflow, lasting days, with normal sonde readings and no flatlines.

6.  **Datum Steps, Temporary Offsets & Drift (`CAL`, `CHANGE` vs `TREND`):**

    *   **One-way datum step (`ARTIFACT -> SYSTEMATIC -> CHANGE`):** An abrupt
```

```
        step unshared by an unobstructed neighbor (`dam_between: false`) after
        its travel time -- often in working hours or with a pull-out, gap, or
        sonde jump -- is a datum/maintenance step: flag the step transition
        itself. Smooth interiors of one-way or staircase datum re-ties are
        `NONE` (or `EVENT` for real waves), not `ARTIFACT`.
    *   **Short temporary offset (boxcar, up to about a day):** A multi-`cm`
        excursion returning to baseline within hours is `ARTIFACT` over the
        displaced span when an unobstructed neighbor stays flat over the lagged
        span or sonde traces gap/jump at its edges (see 3). On multi-day
        plateaus, flag only bounding steps unless active corruption persists
        inside.
    *   **Drift (`ARTIFACT -> SYSTEMATIC -> TREND`):** Flag a slow ramp only
        when `MAIN` diverges progressively from neighbors over days to weeks and
        typically ends at an abrupt reset, not during shared seasonal recession.
    *   **Diaphragm scaling:** Smooth daily waves tracking water temperature and
        exceeding neighbors' daily `cm` swings indicate `PTSCL` (see 4), even
        with normal conductance cycles or seasonal offsets from the median.
    *   **Stuck-logger flatlines vs. baseflow:** Unless real (1), flag
        multi-hour zero-variance freezes or placeholders (`SYSTEMATIC -> OTHER`
        or `RANDOM -> FILLER`), not smooth recession or quantization steps.
    *   **Linear interpolation (`ARTIFACT -> RANDOM -> INTERPOLATION`):** Flag
        multi-hour constant-slope segments lacking natural micro-variance (often
        a plotted bridge across missing data); bad samples that technicians
        interpolate over usually appear as short dropouts or spikes (see 3).

## How to Use the Supporting Panels

*(Supporting guides, not exhaustive checklists; empty panels mean no data.)*

### How to use the neighbor panels

*   **Check `MAIN` health first (see 2):** Real waves pass through compromised
    sensors (such as `ICE`, `PTSCL`, offsets, `SM`, or `LI`); co-movement never
    clears them.
*   **Verify timing, sign, and `cm` size:** Panels auto-scale to own datums;
    true routing matches the label travel time (`+/- 1 h`, upstream earlier,
    downstream later), sign, and comparable `cm` size (waves may shrink or grow
    somewhat between gauges as channel or inflows change; check y-ticks, and
    judge same-day crew pull-outs by shape/sonde, not timing).
*   **Check y-axis span before claiming "flat":** Outer 14-day jumps, spikes,
    ice, or storms can squash `1-5 cm` waves into a few pixels; check y-ticks.
*   **Short pulses vs. persistent steps (3, 6):** Silence is weak on `< 2 h` or
    small pulses, but strong at an unobstructed mainstem gauge for `>= 6 h`
    multi-`cm` steps (`CHANGE`), unless a diversion explains a modest drop
    (below confluences, check both upstream branches).
*   **Respect dams (`dam` on label, `dam_between: true`; 3, 5):** Dams block
    waves and ice; do not use cross-dam silence for `ARTIFACT` or import ice
    into `> ~1 C` water.
*   **Confluences & gaps:** Larger mainstems dilute tributary pulses and carry
    unrelated waves (lean on waveform/sonde cues); gaps != flat baseflow.

### How to use the co-located sensor panels

*   **Water temperature rules `ICE` in/out -- re-route, do not stop:** A shaded
    `0-0.5 C` band and dashed `1 C` line (drawn when the water is cold) mark
    freezing thresholds; `> ~1 C` for over half the focus interval rules out
    `ICE`, so check non-ice faults (e.g. spikes, steps, gaps, flatlines, `LI`,
    or `SNOW`; 3, 5, 6). Near `0-0.5 C` still requires `MAIN` stage distortion.
*   **Runoff chemistry != healthy `MAIN`:** Dilution/turbidity rises back real
    flow only after ruling out `MAIN` faults (e.g. `PTSCL`, `ICE`, `CAL`, `SM`,
    `LI`; 2, 4-6); flat chemistry never rules out gate, canal, or baseflow.
*   **A calm sonde never proves a healthy PT:** Separate instruments; PT-only
    faults (e.g. `PTSCL`, `CAL`, `SM`, `SNOW`, `LI`, steps, or shallow `LWT`
    above a deeper sonde) routinely leave sonde traces smooth (see 1, 2, 4-6).
*   **Sonde-only glitches & wiper spikes != `MAIN` fault:** Error codes (e.g.
    `7999`), sonde drift, off-scale markers, and daily fixed-hour wiper
```

```
    turbidity spikes are sonde-only unless `MAIN` faults synchronously.
*   **Synchronous platform faults corroborate `MAIN`:** Concurrent `cond -> 0`,
    air-temp jumps, or joint gaps support shared faults such as `MNT`, `LWT`,
    `PF`, or `LI` (check off-scale markers or zoom captions if clipped; 1-3).
*   **`detected_in: "MULTI"`:** Use only when `MAIN` is `ARTIFACT` and another
    panel shares that fault at once; `"MAIN"` for PT-only, else `"NONE"` (2).

### How to use the extended-period panel

*   **Spot `PTSCL` and `TREND` via resets:** Look in `+/- 60 d` for weeks of
    thermal daily waves collapsing across a cleaning step/spike/gap (4), or a
    slow ramp diverging from neighbors and snapping back (6).
*   **Flag steps, not re-tied plateaus (3, 6):** Scan around the blue band
    before excusing smooth offsets as seasonal, but flag only unshared step
    edges or `<= ~1 d` boxcars, not clean multi-day re-tied interiors.
*   **Datum step != `PTSCL` reset (4, 6):** Scaling resets collapse daily stage
    swings while water temperature keeps cycling; unchanged swings != `PTSCL`.
*   **Judge short spikes in `MAIN`, not `+/- 60 d` (3):** The `120 d` panel
    compresses `cm` about `7x` and may drop isolated points, so `1-2 h` impulses
    shrink or vanish there. Red off-scale markers flag values beyond y-limits
    (in `+/- 60 d` also clipped short excursions): they show where data were
    cut, not whether the data are faulty; use `+/- 60 d` for multi-week context.
*   **Summaries & resets:** When present, the pre-fetched summary states exact
    sizes, ratios and windows; prefer it over plot heights if they disagree. As
    `+/- 60 d` shows `MAIN` only, check others via `rerender_plot` (`~15-45 d`).
```

## S2.4 Grounding-Tool Specifications

```
- query_era5: Hourly summary statistics (min/max/mean/std/sum over the query period and ±30
min around the focus flag) plus hourly climatology percentiles and anomalies at the nearest
0.25° ERA5 grid point (1940-01-01 to present; mean sea-level pressure (MSLP) and 10 m
wind/Beaufort summaries for coastal tide gauges; total precipitation tp, 2 m air temperature
t2m, snowmelt smlt, and snowfall sf for river stage gauges; optional mode='plot' series
rendering).
- query_cap_alerts: Common Alerting Protocol meteorological, hydrological, and geological
hazard warnings within a configurable radius (default 50 km; 2007-08-01 to present; sparse
before 2012).
- lookup_events: Historical flood and storm-surge records near station or query coordinates:
SurgeWatch, National Oceanic and Atmospheric Administration (NOAA), and news coastal flood
records (2015-01-02 to 2025-07-04; default 50 km radius, counts to 300 km) for coastal tide
gauges, and Groundsource news-reported flood polygons (2000-01-01 to 2026-02-03; default 25 km
radius) for river stage gauges.
- google_search: Open-web environmental, meteorological, seismic, and station metadata search
summarized via Gemini 3.5 Flash-Lite (unconstrained date coverage).
```

# S3. Detailed UNESCO IOC Dataset Properties, Sensitivity Tests, and Oracle Matrices

Supplementary Figure S1 summarizes the spatial, hardware, duration, and seasonal distributions of the native ground-truth annotations in the UNESCO IOC tide gauge dataset (99,447 `ARTIFACT` intervals and 167 auxiliary `EVENT` records prior to 6-hour merging). Geographically, `ARTIFACT` labels concentrate in dense European and Indian Ocean networks, led by the Mediterranean, Indian Ocean, and Baltic/North Sea, with France and the USA as the largest national contributors. Human-labeled `ARTIFACT` and `EVENT` intervals exhibit sharp timescale and seasonal separation: 82.2% of `ARTIFACT` annotations last less than 1 hour (53.2% are isolated 1-minute spikes) and occur uniformly across seasons. In contrast, 100% of `EVENT` annotations exceed 1 hour (84.5% lasting >1 day, including 72.5% at 1–7 days), cluster along the Pacific Ring of Fire, and concentrate around the January 2022 Hunga Tonga and July 2025 Kamchatka tsunamis. Because this auxiliary `EVENT` tag (0.32% of merged annotations across 29 episodes, with Hunga Tonga at 56 stations and Kamchatka at 58 stations accounting for 73%) primarily captures 10 major tsunamis (83.3% of intervals) alongside sporadic meteotsunamis, seiches, and other non-tsunami events rather than systematically marking meteorological extremes, and reflects valid physical sea-level observations rather than sensor defects, these intervals are mapped to non-`ARTIFACT` (`NONE`) during binary daily-binned quality-control evaluation. Across hardware families (n = 445 stations), radar (rad, 45.4% of stations and 52.1% of artifacts), pressure (prs, 12.6% and 14.5%), and primary water-level (pwl, 10.1% and 9.4%) sensors dominate, whereas pneumatic bubblers (bub, 7.2% and 0.6%), Aquatrak acoustic (aqu, 4.5% and 1.3%), and Deep-ocean Assessment and Reporting of Tsunamis (DART) bottom-pressure recorders (prt, 2.7% and 0.0%) contribute smaller shares.

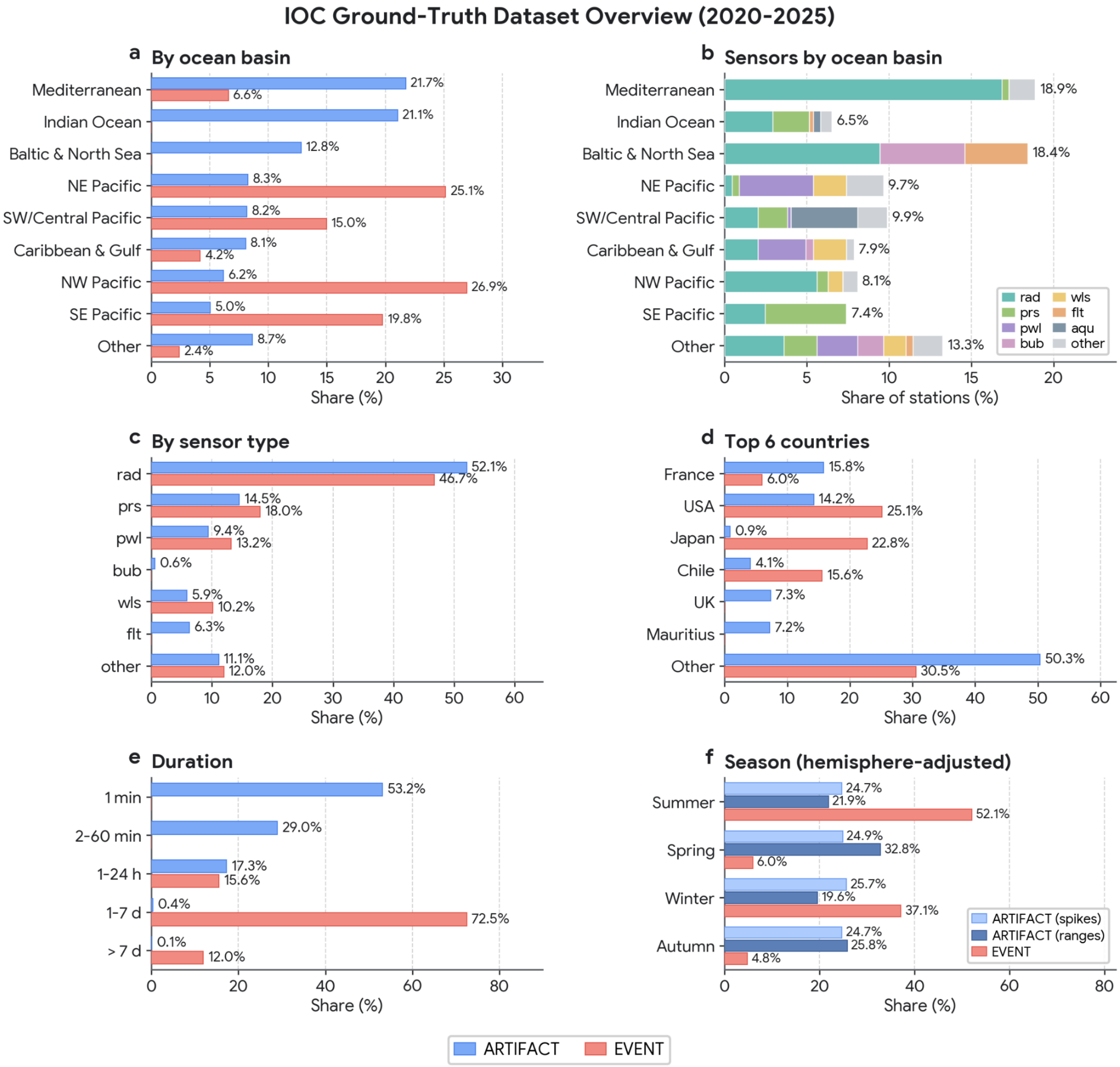

**[Supplementary Figure S1]** *Overview statistics of the annotated UNESCO IOC tide gauge dataset (n = 445 stations): (a) category share by ocean basin, (b) share of stations (%) by* *ocean basin and sensor family, (c) share of ARTIFACT and EVENT annotations (%) by sensor type, (d) top countries and territories, (e) native annotation duration distribution, and (f) hemisphere-adjusted seasonality.*

**Cross-parameterization statistical hypothesis tests.** Complementing the main end-to-end sensitivity curves (Figure 3a,b), at the $\alpha = 0.005$ significance threshold, agent-attributable TPR reduction is non-significant at low (unpaired Welch $t = -0.59$, $p = 0.55$) and moderate ($t = -2.01$, $p = 0.044$) sensitivity and modest at high sensitivity ($t = -2.93$, $p = 0.0035$). At low sensitivity, large between-station spread masks the net F1 gain in an unpaired Welch test ($t = +1.47$, $p = 0.14$), whereas a paired station test detects the consistent within-gauge improvement (paired $t = +3.81$, $p = 1.6 \times 10^{-4}$, Wilcoxon $p = 1.3 \times 10^{-4}$), and an unpaired Mann–Whitney *U* test captures the skewed FPR reduction ($p = 9.0 \times 10^{-6}$ vs. Welch $t = -1.53$, $p = 0.13$). All moderate- and high-sensitivity cross-condition F1 and FPR improvements are highly significant across both parametric and non-parametric tests.

**Consensus rule comparison.** Supplementary Figure S2 compares single-rater, majority voting, and unanimous veto aggregation across the three sensitivity parameterizations relative to the single-rater baseline. Majority voting slightly outperforms single-rater inference on F1 across all three tiers, whereas veto consensus matches single-rater F1 at low sensitivity ($\Delta F1 = -0.0022$, 95% bootstrap confidence interval (CI) $[-0.0063, +0.0008]$, $p = 0.20$, where precision already exceeds 90%) and achieves the steepest F1 gains at moderate (+2.1%) and high sensitivity (>4.5% relative improvement) by delivering the strongest false-positive suppression at a modest recall trade-off.

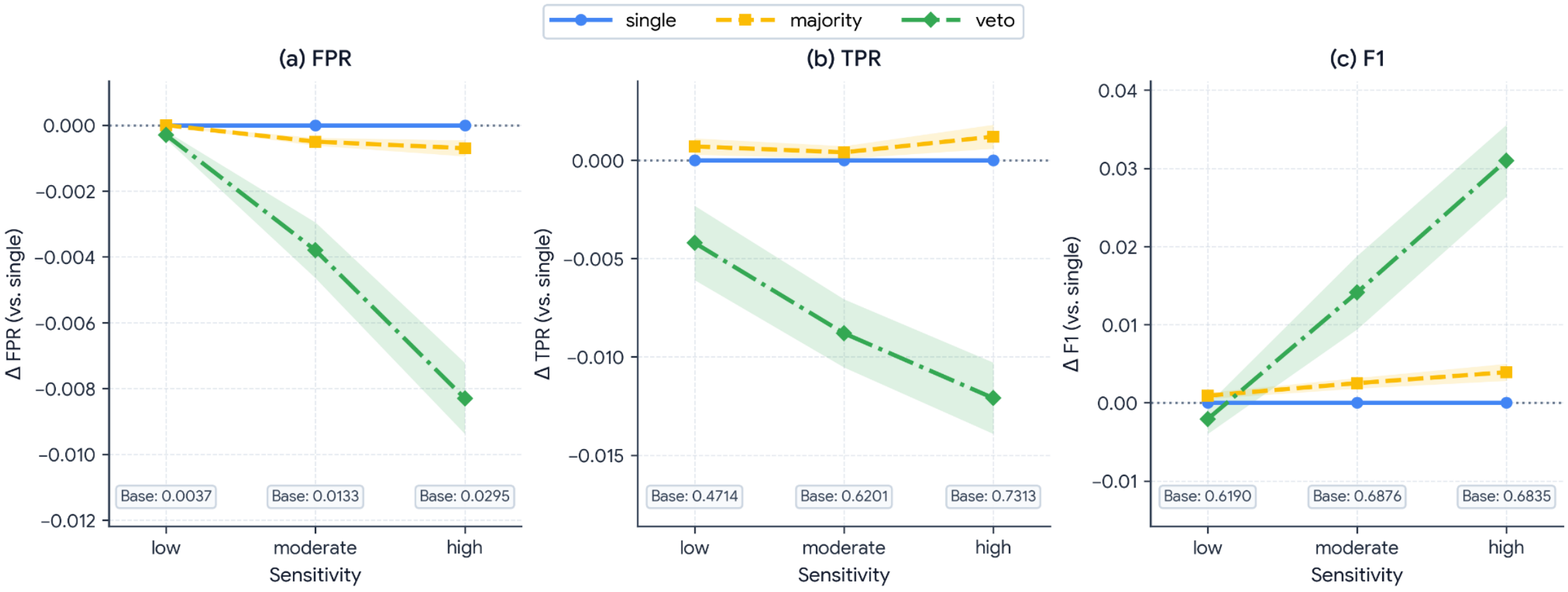

**[Supplementary Figure S2]** *Impact of consensus aggregation strategy across low, moderate, and high Stage 1 sensitivity tiers in terms of (a) FPR, (b) TPR, and (c) F1 relative to single-rater performance (zero baseline).*

**Taxonomic and seasonal distribution of Stage 2 classifications.** Supplementary Figure S3 details the taxonomic, geographic, hardware, and temporal properties of veto-filtered Stage 2 diagnoses on the 156,973 high-sensitivity IOC candidate episodes. Overall, 55.0% of candidates are dismissed as `NONE`; 36.5% are retained as `ARTIFACT: RANDOM` (Spike/Noise) and 0.8% as `ARTIFACT: SYSTEMATIC`; and 5.0% are classified as `EVENT: MACRO` (Surge/Tsunami), 2.3% as `EVENT: MICRO` (Seiche/Meteo), and 0.4% as `EVENT` (tied 1:1), where two concurring `EVENT` raters split evenly between MACRO and MICRO (62.7% rejected as `non-ARTIFACT` overall, matching the main text). Confirmed `ARTIFACT` predictions closely mirror ground-truth basin shares (18.1% Mediterranean, 14.1% Baltic/North Sea, 13.9% NE Pacific), sub-daily duration (95.5% ≤ 24 h), and seasonal uniformity (~25% per season). By contrast, agent `EVENT` diagnoses span multi-hour to multi-day synoptic windows (57.3% at 1–24 h, 21.6% > 1 d), concentrate in storm-prone European basins (53.7% Mediterranean, 13.8% Baltic/North Sea), distribute steadily across 2020–2025 (9.6%–20.5%/yr vs. 77.6% of merged ground-truth `EVENT` intervals in 2022 and 2025), and peak in meteorological winter (27.4%) and autumn (27.4%). Consequently, 95.6% of daily bins classified by the ensemble as `EVENT` correspond to meteorological storm surges, seiches, and barometric anomalies left unannotated as `NONE` in the tsunami-focused ground-truth reference. Across the daily-binned end-to-end evaluation, these `EVENT` classifications account for 17.0% of all Stage 1 false-positive bins removed by Stage 2 filtering.

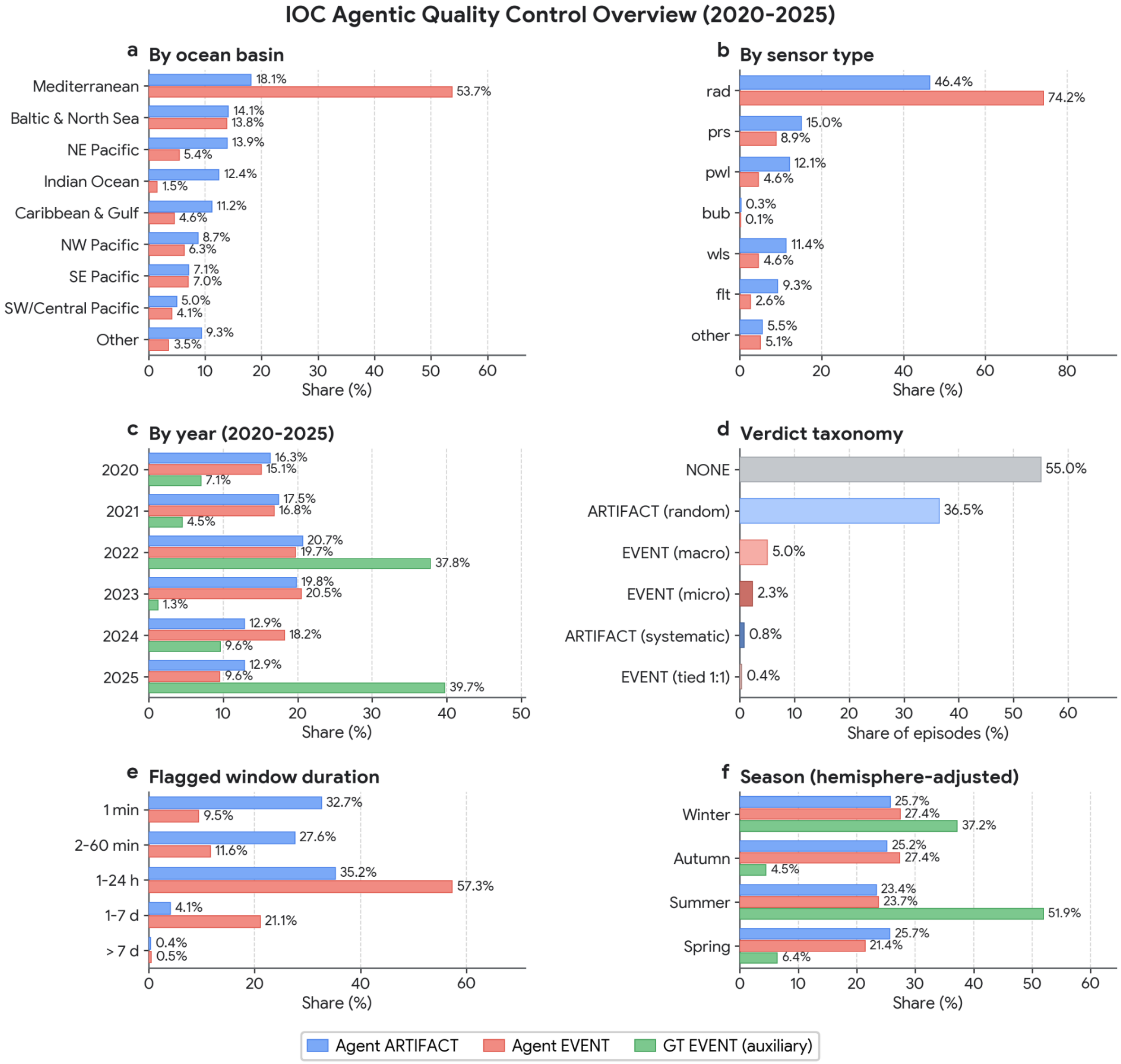

**[Supplementary Figure S3]** *Overview of veto-filtered Stage 2 agentic classifications on high-sensitivity IOC candidate episodes: (a) `ARTIFACT` and `EVENT` share by ocean basin, (b) `ARTIFACT` and `EVENT` share by sensor type, (c) inter-annual distribution versus merged ground-truth EVENT intervals, (d) episode-level verdict taxonomy (subcategories assigned by majority vote among concurring raters, retaining 1:1 MACRO/MICRO ties as `EVENT` (tied 1:1)), (e) flagged window duration, and (f) hemisphere-adjusted seasonality.*

**Flag-level IOC oracle confusion matrices.** Conditioning inspector agents directly on the 48,320 merged IOC ground-truth episodes (`ARTIFACT` and auxiliary `EVENT` without background `NONE` bins) yields $2 \times 3$ confusion matrices across the three consensus strategies (Supplementary Figure S4). Moving from single-rater to majority and veto consensus trades slightly lower `ARTIFACT` retention (93.5% → 88.0%) for higher true `EVENT` recognition (77.6% → 91.7%).

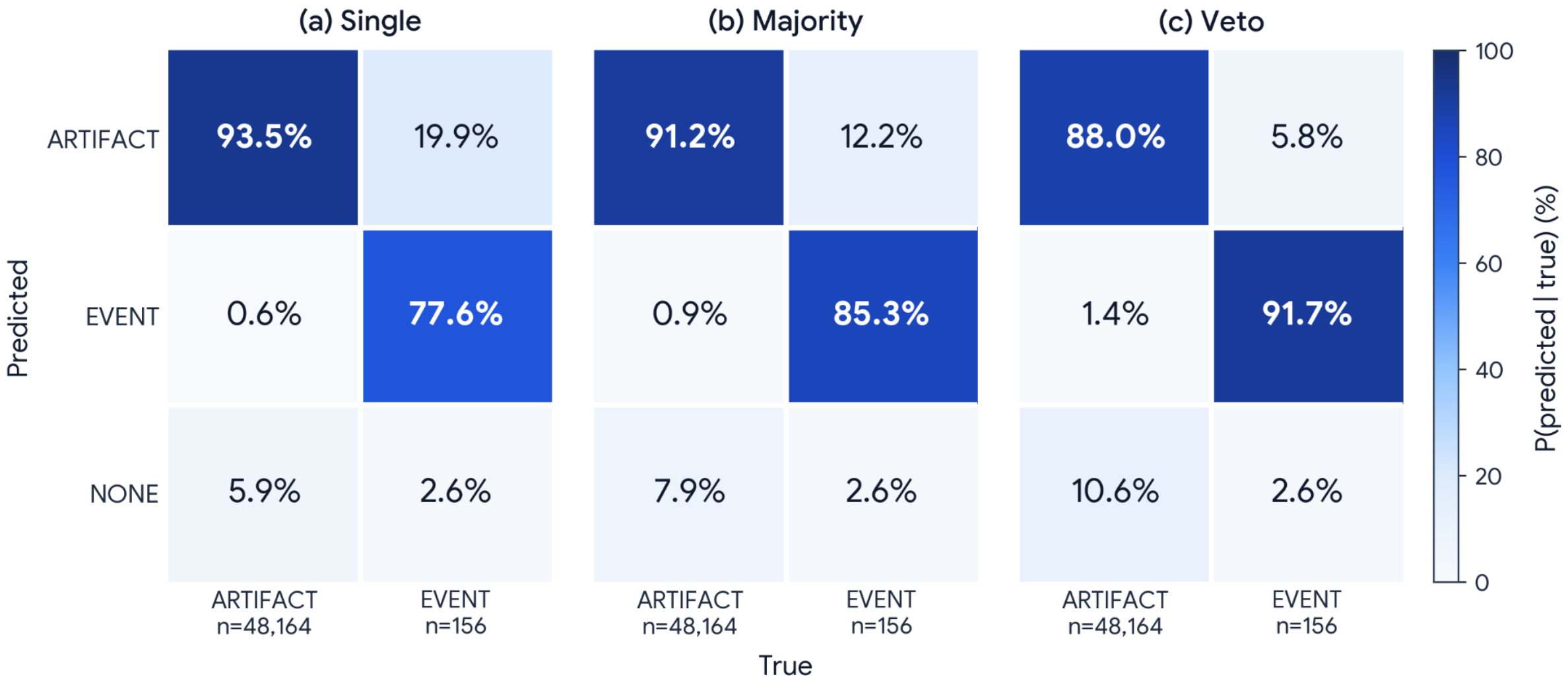

**[Supplementary Figure S4]** *Flag-level oracle confusion matrices on UNESCO IOC ground-truth episodes across (a) Single, (b) Majority, and (c) Veto consensus rules.*

## S4. Geospatial and Sensor-Family Stratification on UNESCO IOC Tide Gauge Data

**False-positive concentration and ranked station F1.** Driven by long-tailed noisy gauges, the station-level daily false-positive Gini coefficient increases from 0.665 for Stage 1 flag-only (12.8% of stations hold 50% of all FPs; the top 10 hold 15.0%) to 0.812 after Stage 2 veto filtering (4.9% of stations hold 50% of remaining FPs; the top 10 hold 33.7%), while the fraction of gauges achieving F1 $\geq$ 0.50 nearly doubles (Supplementary Figure S5).

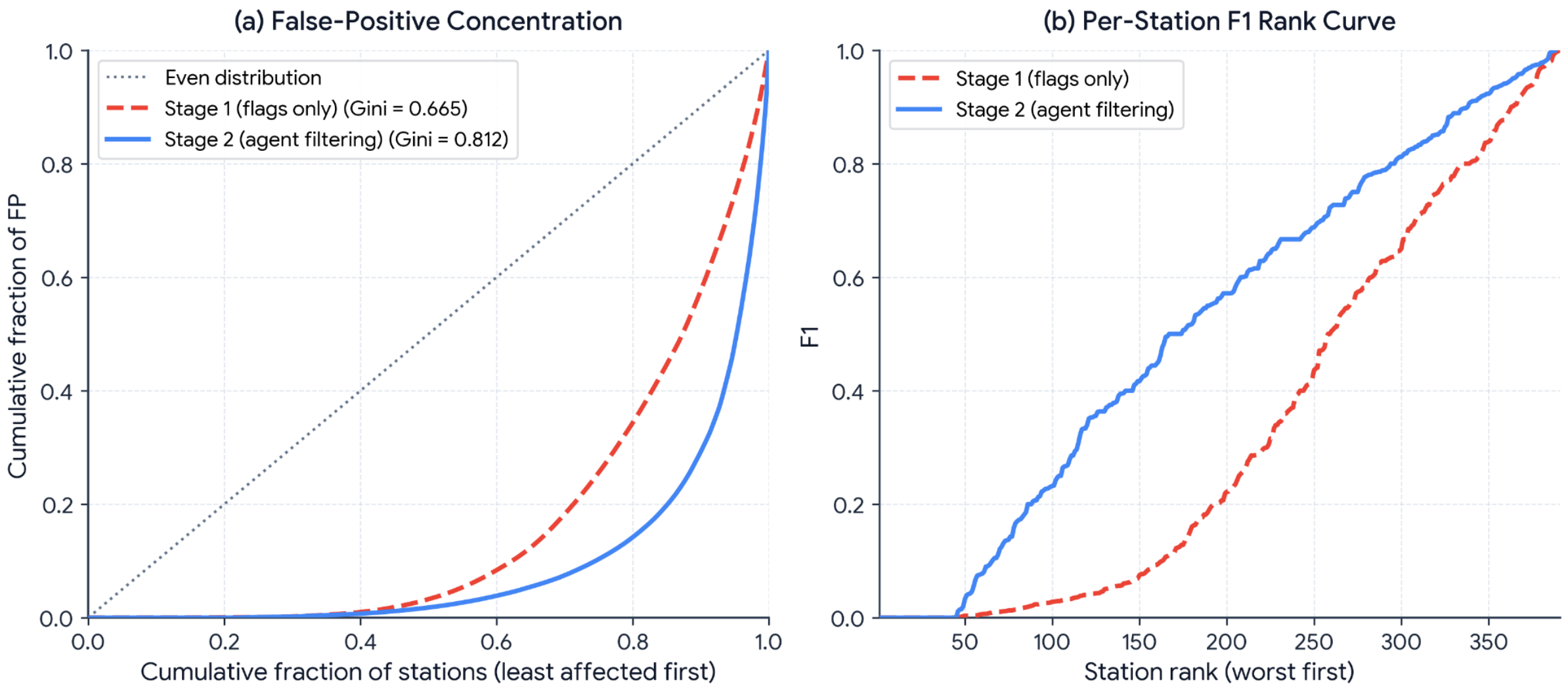

**[Supplementary Figure S5]** *(a) Lorenz concentration curves of daily false-positive bins before (Stage 1: Gini = 0.665, 50 stations hold 50% of FP) and after Stage 2 veto filtering (Gini = 0.812, 19 stations hold 50% of FP). (b) Ranked station F1 distribution across n = 391 IOC stations comparing single-stage flagging (median F1 = 0.202) against two-stage filtering (median F1 = 0.559).*

**Geographic and sensor variance decomposition.** Decomposing station-to-station F1 variance via one-way ANOVA (unconditionally and nested within sensor families, capturing both main effects and factor × sensor interactions) reveals strong geographic structure once uneven national hardware deployment is controlled for (Supplementary Figure S6 and Supplementary Table S3). Nested within sensor type, latitude band explains substantial post-filter variance ($\eta^2 = 0.194$, $p < 10^{-5}$; median F1 rising from 0.100 to 0.534 in 20°N–40°N and 0.128 to 0.500 in 40°N–60°N) and ocean region explains ΔF1 variance ($\eta^2 = 0.318$, $p < 10^{-10}$), representing medium and large effects even after adjusting for degrees of freedom (adjusted $R^2 = 0.12$ and 0.23 vs. Cohen's 0.06 and 0.14 benchmarks for effect size).

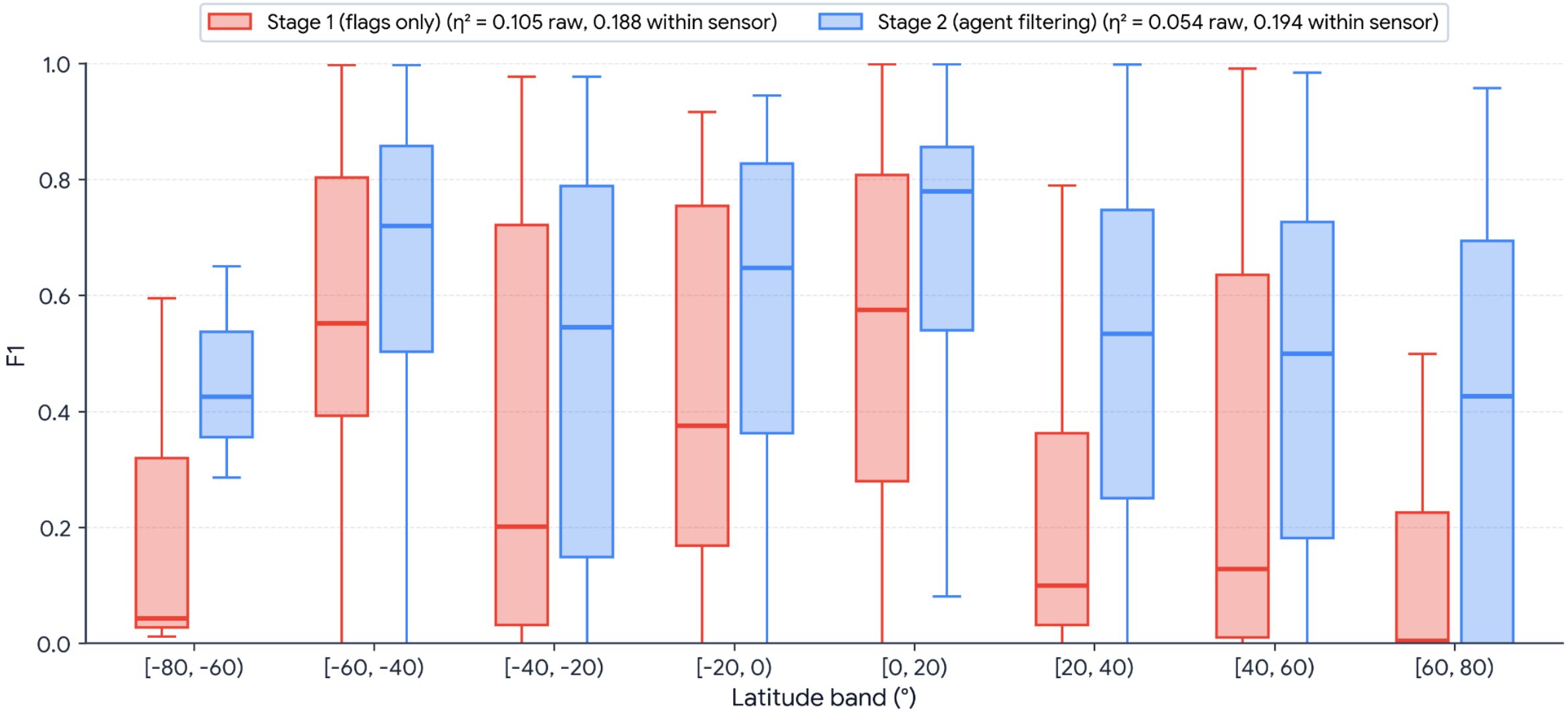

**[Supplementary Figure S6]** *Latitude stratification of Stage 1 baseline (red) versus Stage 2 agent-filtered (blue) station-level F1 distributions across eight signed 20° latitude bands on UNESCO IOC data records.*

**[Supplementary Table S3]** *Proportion of station-level F1 variance explained ($\eta^2$) by geographic and instrument groupings on UNESCO IOC, unconditional versus nested within sensor families.*

| Grouping Factor | Baseline $\eta^2$ (Unconditional / Within-Sensor) | Agent-Filtered $\eta^2$ (Unconditional / Within-Sensor) | ΔF1 $\eta^2$ (Unconditional / Within-Sensor) |
| --- | --- | --- | --- |
| **20° Latitude Band (8 levels)** | 0.105 / 0.188 | 0.054 / 0.194 | 0.067 / 0.158 |
| **Top-10 Country (11 levels)** | 0.186 / 0.222 | 0.175 / 0.211 | 0.241 / 0.225 |
| **Ocean Region (14 levels)** | 0.105 / 0.221 | 0.100 / 0.207 | 0.235 / 0.318 |
| **Sensor Type Alone (14 levels)** | 0.056 / — | 0.070 / — | 0.102 / — |

**Qualitative station trajectories.** Across unpooled stations with active flags, 44.8% achieve free wins (FP removed with zero TP lost), 50.7% exhibit FP/TP trade-offs, and only 4.5% lose TPs with zero FP removed (80% located in Western Europe, Supplementary Figure S7).

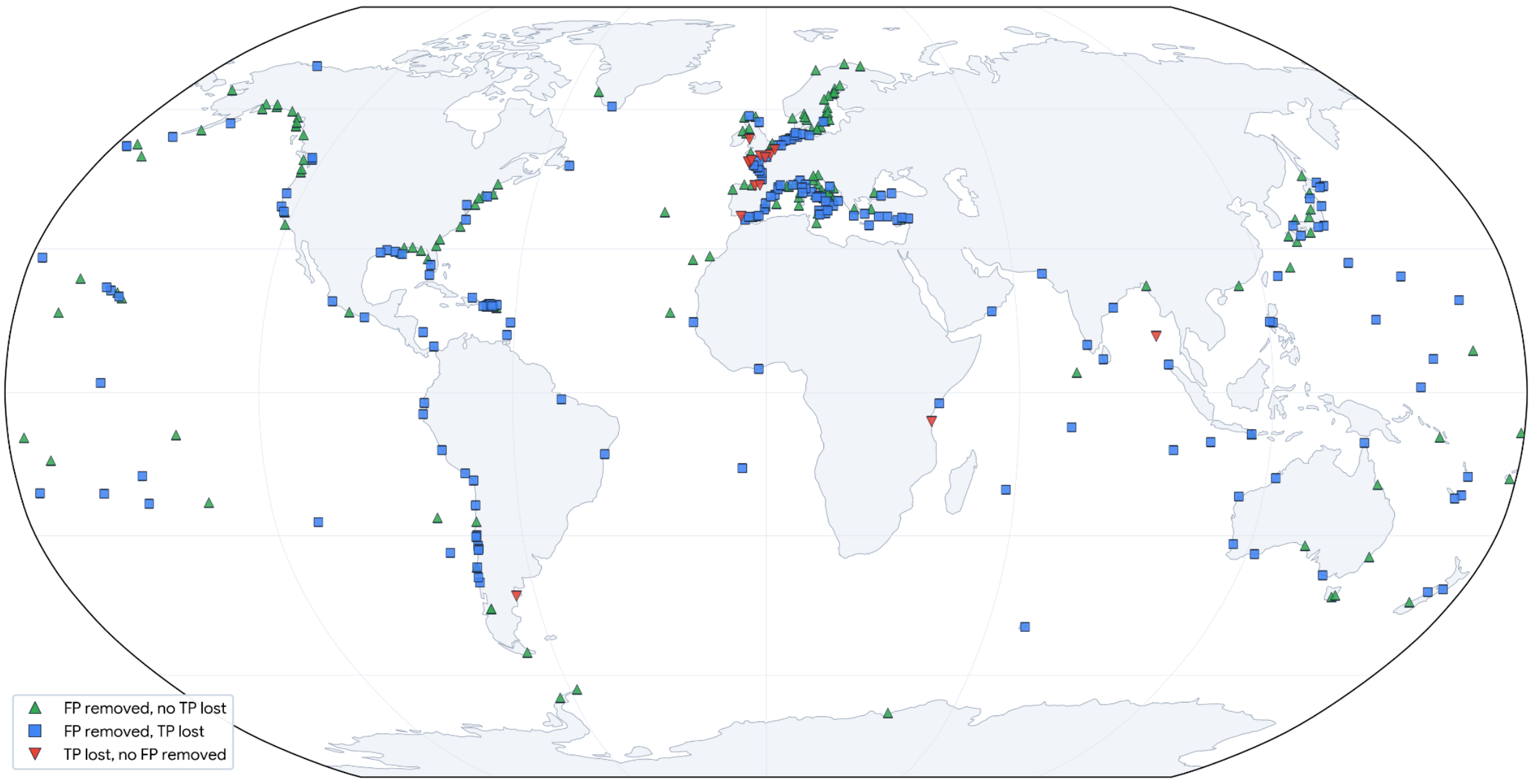

**[Supplementary Figure S7]** *Qualitative per-station filtering outcomes across the global IOC network distinguishing free wins (FP reduced, $\Delta TP = 0$), trade-offs, and pure TP losses.*

**Instrument-family stratification.** Stratifying performance by tide-gauge sensor family across the $n = 391$ active stations explains regional heterogeneity (Supplementary Table S4): radar gauges (47.1% share) generate 64.4% of all Stage 1 false positives and realize a +0.393 pooled F1 jump (−89.3% FP), whereas mechanical float gauges (flt) start from a clean 0.775 baseline F1 and advance to 0.934.

**[Supplementary Table S4]** *Pooled F1 performance (± station SD) and false-positive suppression grouped by major UNESCO IOC tide-gauge sensor families.*

| Sensor Type | Station Share | Baseline F1 ± SD | Agent-Filtered F1 ± SD | ΔF1 & FP Reduction |
|---|---|---|---|---|
| **Radar (rad)** | 47.1% | 0.307 ± 0.329 | 0.700 ± 0.306 | +0.393 (−89.3% FP) |
| **Pressure (prs)** | 11.3% | 0.435 ± 0.323 | 0.675 ± 0.303 | +0.239 (−82.2% FP) |
| **Primary Water Level (pwl)** | 11.0% | 0.426 ± 0.334 | 0.721 ± 0.314 | +0.295 (−86.5% FP) |
| **Bubbler (bub)** | 7.9% | 0.547 ± 0.320 | 0.567 ± 0.325 | +0.020 (−77.3% FP) |
| **Water Level (wls)** | 7.2% | 0.474 ± 0.300 | 0.700 ± 0.316 | +0.226 (−70.7% FP) |
| **Aquatrak (aqu)** | 5.1% | 0.229 ± 0.335 | 0.595 ± 0.286 | +0.366 (−94.8% FP) |
| **Float (flt)** | 5.1% | 0.775 ± 0.409 | 0.934 ± 0.406 | +0.159 (−85.8% FP) |
| **Other (bwl, enc, ra2, etc.)** | 5.4% | 0.428 ± 0.314 | 0.698 ± 0.364 | +0.270 (−86.1% FP) |

# S5. Detailed Autonomous Tool-Calling Statistics

Supplementary Tables S5–S7 and Supplementary Figure S8 report the full marginal and verdict-conditioned tool-usage statistics across the 1,129,352 autonomous tool calls in the high-sensitivity IOC experiment. Station-level concentration in candidate flag volume (Gini = 0.587) pulls the sample-weighted Micro-Mean call count (2.07) below the station-weighted Macro-Mean (2.39) exclusively within the `ARTIFACT` class because a small subset of noisy gauges generates concentrated mechanical spikes (Gini = 0.767 vs. 0.677 for `NONE` and 0.716 for `EVENT`) that agents resolve rapidly after querying ERA5.

**[Supplementary Table S5]** *Marginal tool-call counts (Micro-Mean ± SD across assessments, Macro-Mean ± SD across stations) stratified by verdict category.*

| Verdict Category | Micro-Mean ± SD | Macro-Mean ± SD |
| --- | --- | --- |
| **`ARTIFACT`** | 2.07 ± 0.74 | 2.39 ± 0.38 |
| **`NONE`** | 2.48 ± 0.75 | 2.49 ± 0.37 |
| **`EVENT`** | 3.42 ± 0.77 | 3.38 ± 0.35 |

**[Supplementary Table S6]** *Overall tool invocation volume, assessment usage percentage, and per-using-assessment repeat rate on the high-sensitivity IOC benchmark.*

| Tool | Total Calls | Assessments Using | Usage % | Repeat Rate |
| --- | --- | --- | --- | --- |
| **ERA5 Query** | 469,831 | 469,353 | 99.7% | 1.00 |
| **Event Lookup** | 356,333 | 356,131 | 75.6% | 1.00 |
| **CAP Query** | 190,521 | 190,419 | 40.4% | 1.00 |
| **Google Search** | 112,667 | 99,442 | 21.1% | 1.13 |

**[Supplementary Table S7]** *Per-tool usage percentage and mean call counts (Micro / Macro Mean) conditioned on the episode-level veto consensus verdict category.*

| Tool | `ARTIFACT` Usage (Micro / Macro) | `NONE` Usage (Micro / Macro) | `EVENT` Usage (Micro / Macro) |
| --- | --- | --- | --- |
| **ERA5 Query** | 99.6% (1.00 / 1.00) | 99.8% (1.00 / 1.00) | 98.8% (0.99 / 0.96) |
| **Event Lookup** | 70.5% (0.71 / 0.82) | 78.5% (0.79 / 0.79) | 79.8% (0.80 / 0.80) |
| **CAP Query** | 27.0% (0.27 / 0.44) | 46.7% (0.47 / 0.48) | 60.7% (0.61 / 0.59) |
| **Google Search** | 8.9% (0.10 / 0.13) | 20.0% (0.22 / 0.23) | 88.1% (1.03 / 1.04) |

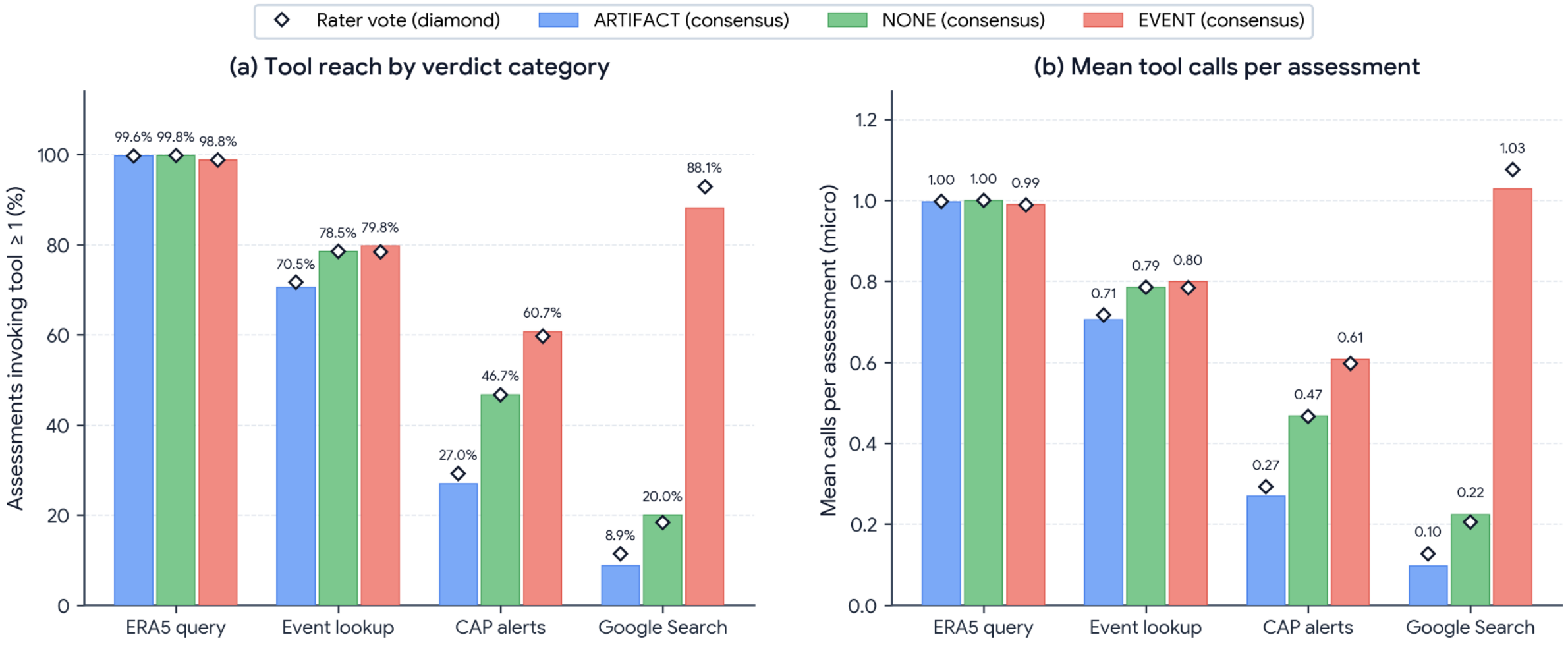

**[Supplementary Figure S8]** *Verdict-conditioned tool usage: (a) tool reach by verdict category and (b) mean tool calls per assessment.*

## S6. Representative 20-Station IOC Ablation Subset

To iterate efficiently on model variants while preserving statistical power and representativeness, eligible IOC gauges were filtered to F1 $\in$ [0.6, 0.8], TP ≥ 10, FP ≥ 10, and scored daily bins (n_bins) ≥ 1,500 (33 stations), from which 20 stations (AN15_rad, acnj_wls, apfl_pwl, apla_wls, bapj_rad, cent_rad, cher_rad, chrs_rad, coch_prs, ftfr_rad, iaix_rad, juan_rad, kapi_rad, mata_prs, midx_bwl, quir2_rad, sala_rad, sthl2_ra2, stjo_enc, syow_prs) were randomly sampled without replacement (random seed = 1, Supplementary Table S8).

**[Supplementary Table S8]** *Station metadata and high-sensitivity daily-binned confusion counts (TP, FP, FN, TN) for the 20-station UNESCO IOC ablation subset.*

| Station | Sensor | Region | Country | F1 | TP | FP | FN | TN |
| --- | --- | --- | --- | --- | --- | --- | --- | --- |
| AN15_rad | rad | Mediterranean | Italy | 0.688 | 11 | 10 | 0 | 2,158 |
| acnj_wls | wls | NW Atlantic | USA | 0.727 | 16 | 12 | 0 | 2,086 |
| apfl_pwl | pwl | Caribbean and Gulf | USA | 0.766 | 18 | 11 | 0 | 2,008 |
| apla_wls | wls | Caribbean and Gulf | USA | 0.701 | 207 | 172 | 5 | 1,519 |
| bapj_rad | rad | SW Pacific | Australia | 0.675 | 28 | 24 | 3 | 2,127 |
| cent_rad | rad | Mediterranean | France | 0.678 | 139 | 106 | 26 | 1,781 |
| cher_rad | rad | NE Atlantic / Channel | France | 0.688 | 65 | 32 | 27 | 2,053 |
| chrs_rad | rad | Indian Ocean | Australia | 0.601 | 164 | 193 | 25 | 1,769 |
| coch_prs | prs | Indian Ocean | India | 0.789 | 552 | 193 | 103 | 1,290 |
| ftfr_rad | rad | Caribbean and Gulf | France | 0.691 | 28 | 23 | 2 | 2,040 |
| iaix_rad | rad | Mediterranean | France | 0.613 | 133 | 92 | 76 | 1,546 |
| juan_rad | rad | SE Pacific | Chile | 0.739 | 331 | 98 | 136 | 1,626 |
| kapi_rad | rad | SW Pacific | Micronesia | 0.760 | 749 | 129 | 345 | 806 |

| Station | Sensor | Region | Country | F1 | TP | FP | FN | TN |
|---|---|---|---|---|---|---|---|---|
| mata_prs | prs | SE Pacific | Peru | 0.725 | 162 | 91 | 32 | 1,781 |
| midx_bwl | bwl | NE Pacific | USA | 0.746 | 222 | 130 | 21 | 1,728 |
| quir2_rad | rad | SE Pacific | Chile | 0.780 | 154 | 24 | 63 | 1,916 |
| sala_rad | rad | Indian Ocean | Oman | 0.671 | 363 | 148 | 208 | 1,000 |
| sthl2_ra2 | ra2 | SW Atlantic | Saint Helena | 0.655 | 329 | 314 | 33 | 1,345 |
| stjo_enc | enc | NW Atlantic | Canada | 0.632 | 12 | 10 | 4 | 2,096 |
| syow_prs | prs | Southern Ocean | Antarctica | 0.650 | 39 | 27 | 15 | 1,743 |
| Sum / Pooled | 7 types | 10 basins | — | 0.715 | 3,722 | 1,839 | 1,124 | 34,418 |

## S7. Northern Utah River Stage Metadata and Evaluation Curation

Supplementary Table S9 documents the geographic coordinates, elevations, hydraulic regulation status, and per-station daily-binned Stage 1 baseline and Stage 2 agentic veto F1 scores across the six 15-minute river stage gauges of the Logan River Observatory (Panel A; Main ref. 13), together with the Observations Data Model (ODM) technician qualifier categories retained as ground-truth `ARTIFACT` targets (Panel B: LI, SM, PF, ICE, SNOW, MNT, and LWT). Evaluation is restricted to each gauge's active, datum-calibrated record, omitting pre-installation padding and uncalibrated spans where the technician-curated stage series (stage_cor) is missing.

**[Supplementary Table S9]** *Logan River Observatory (LRO) 15-minute river stage gauge metadata (Panel A) and ODM technician qualifier taxonomy defining ground-truth defect classes (Panel B).*

**Panel A. Station metadata and daily-binned F1.**

| Station (`SiteCode`) | Lat, Lon (°) | Elevation (m) | Years | Reach Regime & Regulation | Baseline / Agent F1 |
|---|---|---|---|---|---|
| FranklinBasin (LR_FB_BA) | 41.9502, –111.5806 | 2,110.3 | 2014–2019 | Unregulated headwater alpine karst snowmelt reach | 0.317 / 0.750 |
| TonyGrove (LR_TG_BA) | 41.8758, –111.5645 | 1,886.1 | 2014–2019 | Unregulated upper canyon mainstem; heavy winter ice | 0.577 / 0.806 |
| WaterLab (LR_WaterLab_AA) | 41.7390, –111.7957 | 1,414.0 | 2014–2019 | Regulated canyon mouth below Logan First Dam & Utah Water Research Laboratory (UWRL) diversion | 0.061 / 0.278 |
| MainStreet (LR_MainStreet_BA) | 41.7211, –111.8351 | 1,377.0 | 2014–2019 | Urban Cache Valley transition reach below canal diversions | 0.136 / 0.524 |
| Mendon (LR_Mendon_AA) | 41.7205, –111.8869 | 1,353.5 | 2014–2019 | Low-gradient agricultural Cache Valley backwater reach | 0.158 / 0.603 |
| BlackSmithFork (BSF_CONF_BA) | 41.7044, –111.8508 | 1,366.0 | 2015–2019 | Major southern tributary above Logan River confluence | 0.281 / 0.726 |

**Panel B. Retained ODM technician qualifier taxonomy.**

| ODM Code (ID) | Technician Qualifier Definition |
| --- | --- |
| **LI (1)** | Linear interpolation across bad or missing raw points |
| **SM (2)** | Sensor malfunction |
| **PF (3)** | Power failure |
| **ICE (5)** | Ice interference with sensor |
| **SNOW (6)** | Snow interference with sensor |
| **MNT (7)** | Erroneous or missing data due to maintenance |
| **LWT (9)** | Data suspicious due to low water, sensor likely dry |

**Omitted ODM qualifier categories.** Three additional ODM qualifier codes present in the HydroShare archive are omitted from ground-truth `ARTIFACT` targets and neutralized at the 15-minute timestep level during evaluation. These categories are excluded from both defect masks and the scoring mask, so that full 24-hour calendar bins composed solely of omitted timesteps are neither rewarded nor penalized. Mixed boundary days remain `ARTIFACT` if any remaining timestep carries an evaluated defect or technician step repair and remain non-`ARTIFACT` otherwise. The omitted categories and exclusion rationales are summarized in Supplementary Table S10.

**[Supplementary Table S10]** *Omitted Logan River Observatory (LRO) ODM technician qualifier categories neutralized during evaluation and their exclusion rationales.*

| ODM Code | ID | Official Definition & Evaluation-Time Omission Rationale |
| --- | --- | --- |
| S | 4 | *Suspicious values*. Ambiguous catch-all sensitivity tag (130 days across the archive, 105 pure-S daily bins neutralized) in which 48.2% of annotated timesteps carry zero adjustment in technician-curated stage_cor beyond the active datum tie. Another 43.8% of pure-S days correspond to inconsistently labeled pre-2018 diaphragm scaling. |
| CAL | 10 | *Improper or erroneous calibration*. Extended calibration and datum-offset spans (51 days, including a 50-day run at FranklinBasin, 49 pure-CAL daily bins neutralized) whose smooth interior hydrographs are locally indistinguishable from normal river stage apart from their bounding step transitions. |
| PTSCL | 16 | *Scale accumulation on PT [pressure transducer] diaphragm, values outside daily mean suspicious*. Annotated by LRO operators exclusively in 2018 (138 days across MainStreet and TonyGrove, 134 PTSCL daily bins neutralized) while physically identical summer scaling episodes in 2015–2017 and 2019 were corrected by technicians during pre-cleaning without setting quality flags (quality-flag column stage_qual ≤ 0). |

**Periods corrected or neutralized at evaluation time.** To account for archival annotation gaps and annual file-boundary artifacts across the 35 station-year CSV files, the following post-processing rules were applied to the manual annotations when constructing the 11,264 scored daily bins (821 `ARTIFACT` and 10,443 non-`ARTIFACT` after consolidating positive timesteps within ≤6 hours). Neutralization rules only omit unannotated timesteps from scoring and neither create `ARTIFACT` positives nor override technician step repairs.

- **Unflagged technician step and pull-out repairs corrected to `ARTIFACT` (235 daily bins):** Applied when technicians left raw stage unannotated (stage_qual ≤ 0) within a gauge's calibrated span, yet technician-curated stage_cor explicitly repairs an abrupt sensor discontinuity at the same time (|Δstage| ≥ 1.0 cm, datum-offset shift |Δ(stage_cor − stage)| ≥ 1.0 cm within ≤6 hours, and |Δstage_cor| < |Δstage|) or censors a short (≤24-hour) maintenance pull-out excursion to NaN across ≥1.0 cm stage jumps. In these cases, we set pre-curated annotation timesteps to `ARTIFACT`. Two-sided spikes or notches returning within ≤6 hours mark the full excursion interior, whereas isolated one-way datum re-ties mark only the single transition changepoint step so that subsequent stable plateaus remain non-`ARTIFACT`.
- **Uncoded summer diaphragm-scaling look-alikes neutralized (98 uncoded daily bins across 100 local days):** Quality flag PTSCL (16) was pre-annotated only in 2018 and systematically missing in other years (2015–2017 and 2019). To account for this, we neutralize unannotated (stage_qual ≤ 0) warm-season timesteps (May–September) within 60 days preceding a technician cleaning reset (identified by a ≥0.5 cm shift in daily median stage_cor − stage paired with a ≥50% reduction in 7-day median daily stage range from a pre-reset median ≥2.0 cm) whenever linearly detrended daily stage–water-temperature correlation satisfies |r(stage, temp)| ≥ 0.85 and daily peak-to-peak stage range reaches ≥1.3× the median range of connected neighbor gauges (preserving any co-occurring technician step repairs as `ARTIFACT`).
- **Uncoded annual-file-seam cold-water ice days neutralized (44 daily bins):** Because LRO released records in annual <Site><Year>.csv files, 44 winter freeze-up surge days in 2015 (25 days) and 2017 (19 days) were left with stage_qual = −1 across midnight Dec 31 / Jan 1 file boundaries (17 of which carry ICE qualifiers on co-located water-quality sondes). To correct for artificial file-dependent transition artifacts in the annotations, fully uncoded days exhibiting sub-freezing or near-freezing water (daily median temp ≤ 0.5 °C), macroscopic stage surges (daily range ≥ 5.0 cm), and spatial decoupling (≥ 3.0× the median daily range of unobstructed ice-free neighbor gauges) are neutralized at evaluation time. In the four non-seam years (2014, 2016, 2018, and 2019), 135 of 135 (100%) days meeting this criterion were coded ICE by LRO technicians, whereas all 44 uncoded matches occur in 2015 and 2017 across <Site><Year>.csv midnight boundaries (e.g., TonyGrove2015.csv ending uncoded at 23:45 Dec 31 while TonyGrove2016.csv starts coded ICE at 00:30 Jan 1 mid-surge).

# S8. Representative Time Series and Classification Visualizations

## S8.1 Representative Ground-Truth Visualizations Across Tide Gauge Use Cases

Supplementary Figures S9 and S10 illustrate representative human-annotated `ARTIFACT` and auxiliary `EVENT` occurrences in the 1-minute UNESCO IOC dataset and provider-flagged `ARTIFACT` occurrences across multi-decadal hourly GESLA4 stations.

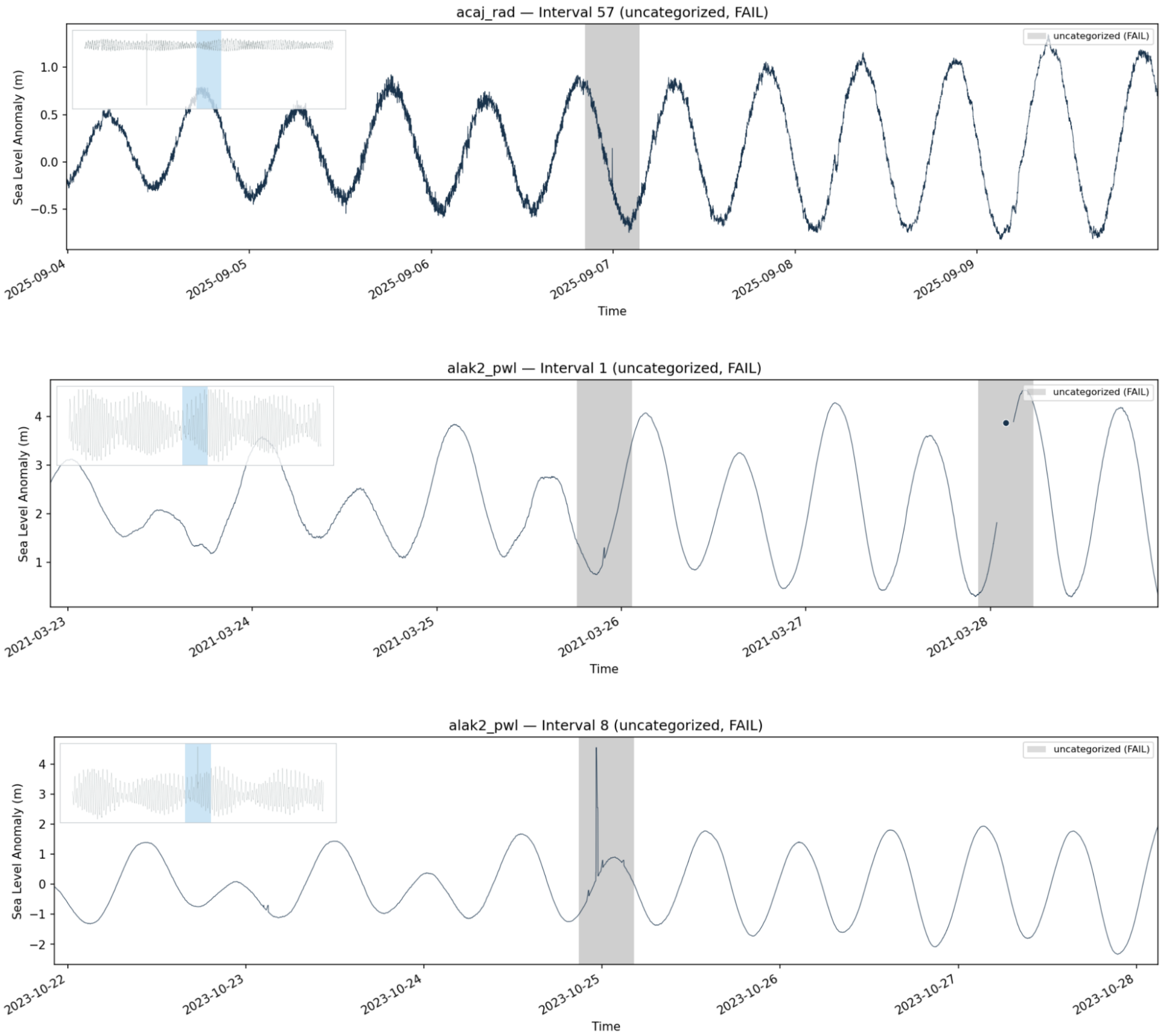

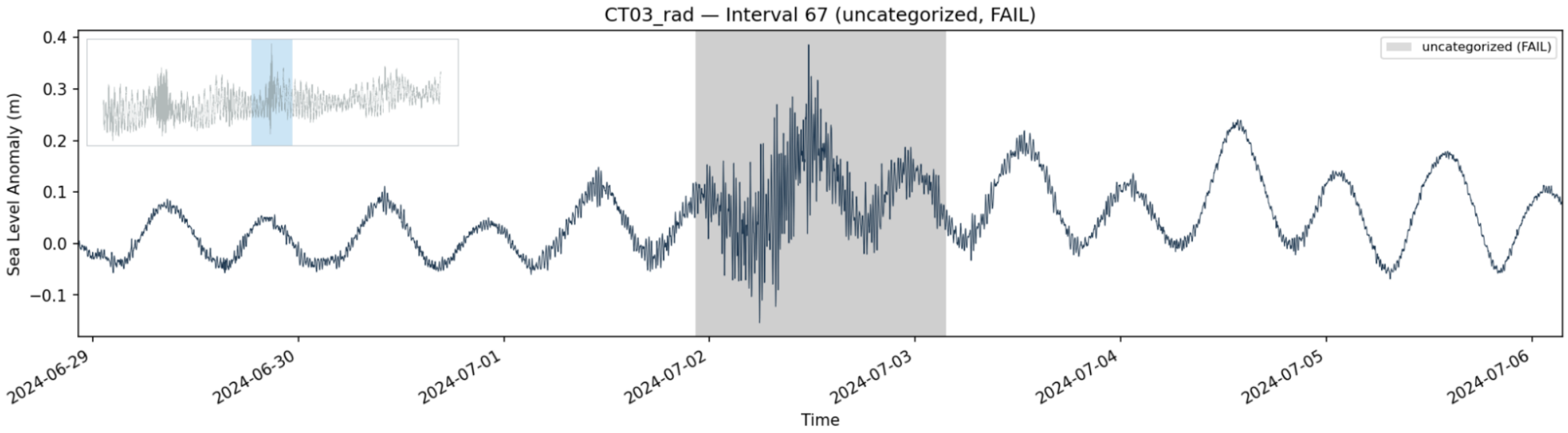

**[Supplementary Figure S9]** *Representative human-annotated `ARTIFACT` episodes (top three panels) and a meteotsunami `EVENT` episode (bottom panel) in the 1-minute UNESCO IOC tide gauge benchmark.*

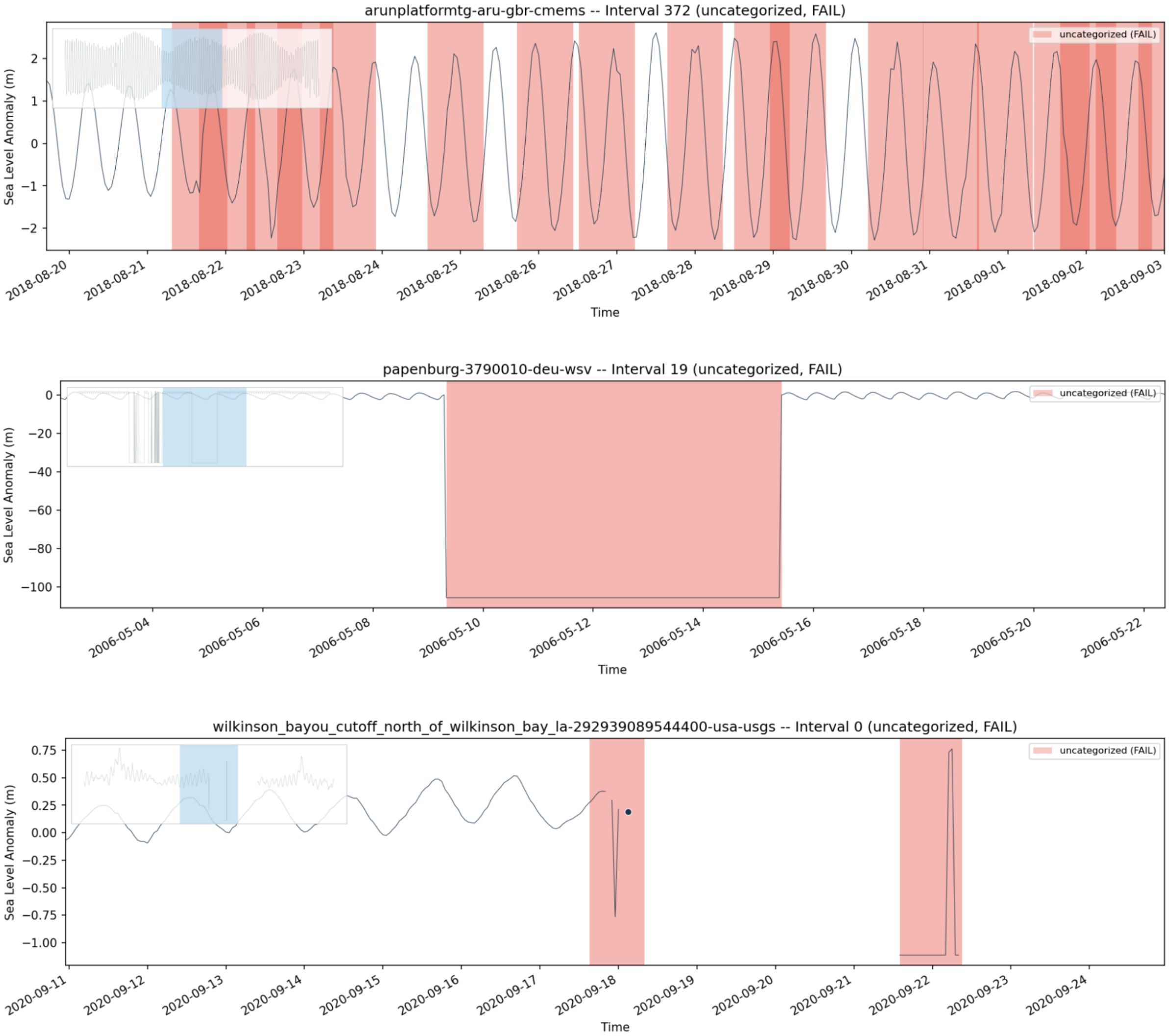

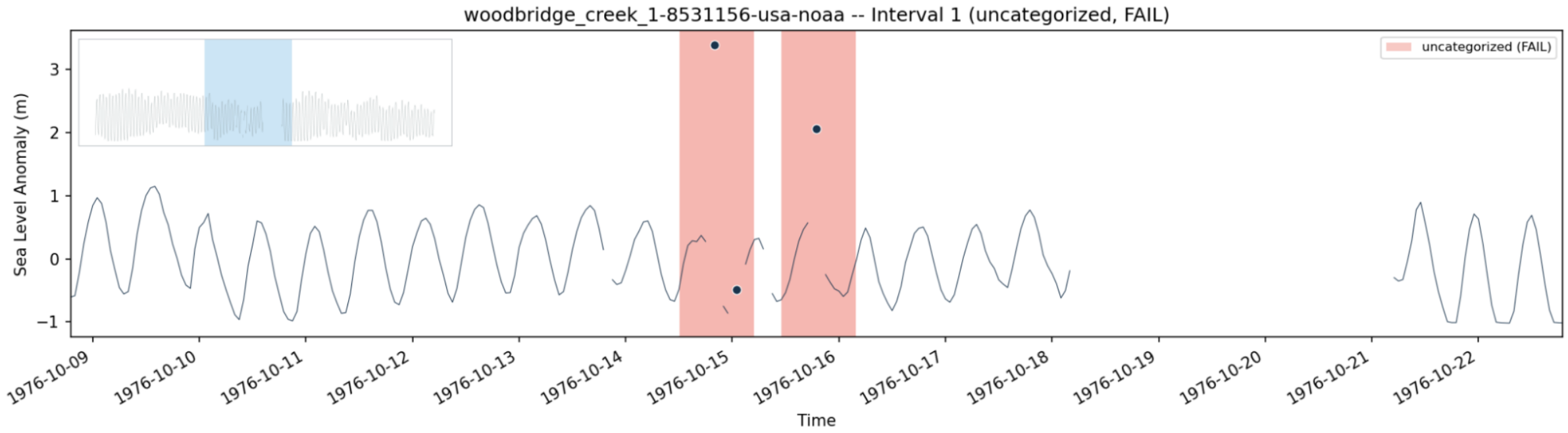

**[Supplementary Figure S10]** *Four representative visualizations of provider-annotated `ARTIFACT` occurrences across coastal stations in the GESLA4 tide gauge archive.*

## S8.2 Representative Input Data Visualizations for the River Gauge Use Case

Supplementary Figures S11–S13 illustrate representative input visualizations given to agents for assessment, based on records provided in the 15-minute LRO dataset (spanning a confirmed systematic ice `ARTIFACT`, a local hydraulic-management `EVENT`, and a synoptic storm-runoff `EVENT`). The top panel features stage-level time series (±7-day viewport, in cm relative to each gauge's local datum) and the yellow-highlighted focus artifact candidate to be assessed. Panels beneath present nearby up- or downstream river gauges annotated with hydraulic travel-time lags (empty panels indicate unavailable records, as for pre-deployment BlackSmithFork in late 2014). Below, co-located water-quality sensors on the same platform (water temperature, specific conductance, and turbidity) are shown, with a shaded 0–0.5 °C band and 1 °C dashed line drawn whenever water approaches freezing. At the bottom, an extended ±60-day context panel situates the main viewport (blue band) and focus interval (yellow band), while red edge triangles with numeric labels mark off-scale excursions clipped to preserve vertical resolution.

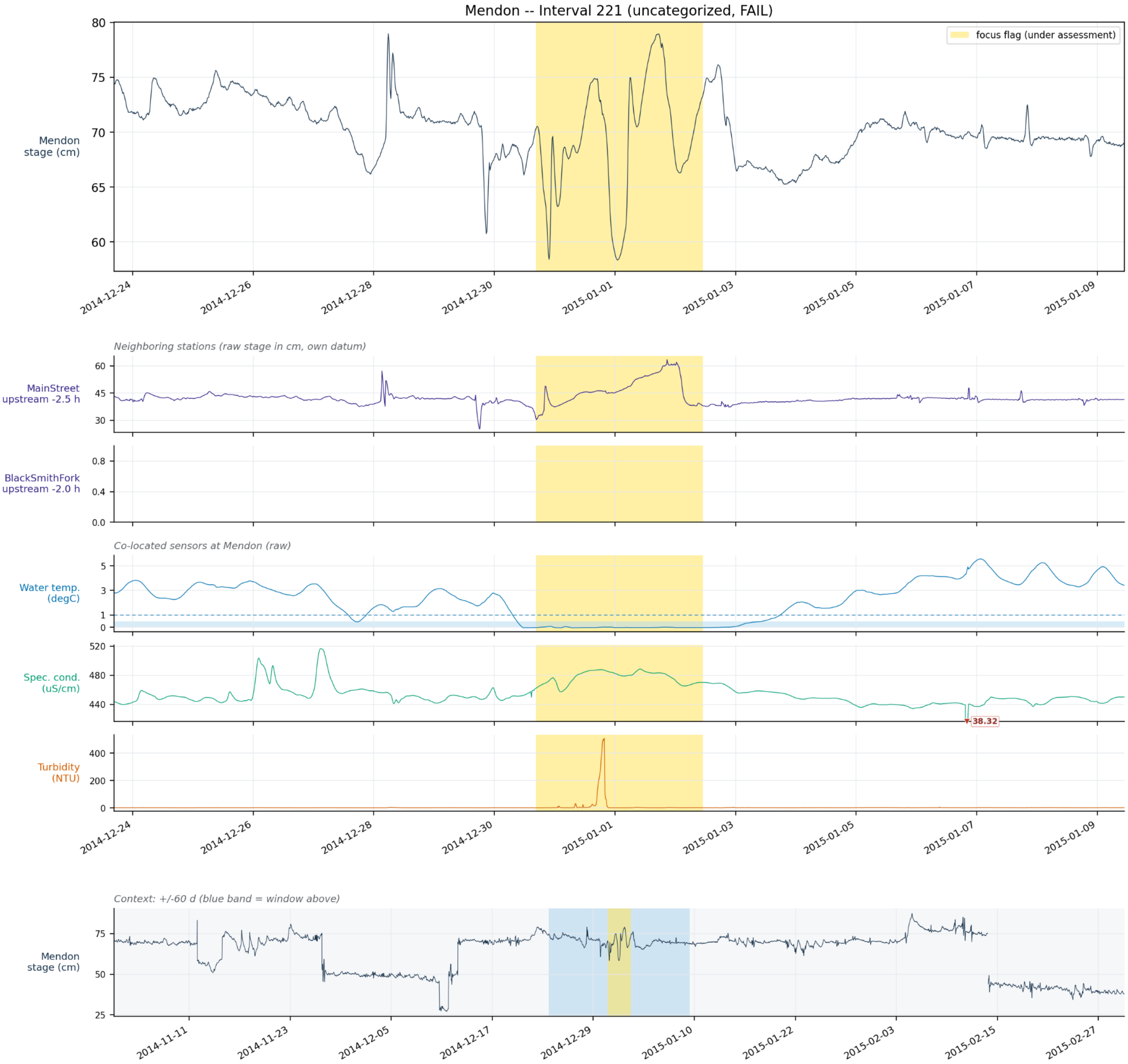

**[Supplementary Figure S11]** *Candidate flag at Mendon (2014-12-30 16:30 to 2015-01-02 10:45 UTC), unanimously classified by all three inspector agents as `ARTIFACT` (winter ice interference, ICE). Inspectors integrated ERA5 evidence of a severe dry cold snap (air temperatures down to −25.1 °C with zero precipitation or snowmelt) with erratic multi-day stage swings between 58.4 and 79.0 cm in the main panel. Co-located sensors confirmed supercooled water pinned near 0 °C (−0.04 to 0.09 °C) alongside a simultaneous 508 NTU (nephelometric turbidity units) frazil-ice turbidity spike, while upstream MainStreet exhibited concurrent ice-induced stage distortion (pre-installation BlackSmithFork appears empty), establishing that anchor and frazil ice decoupled pressure readings from open-channel flow.*

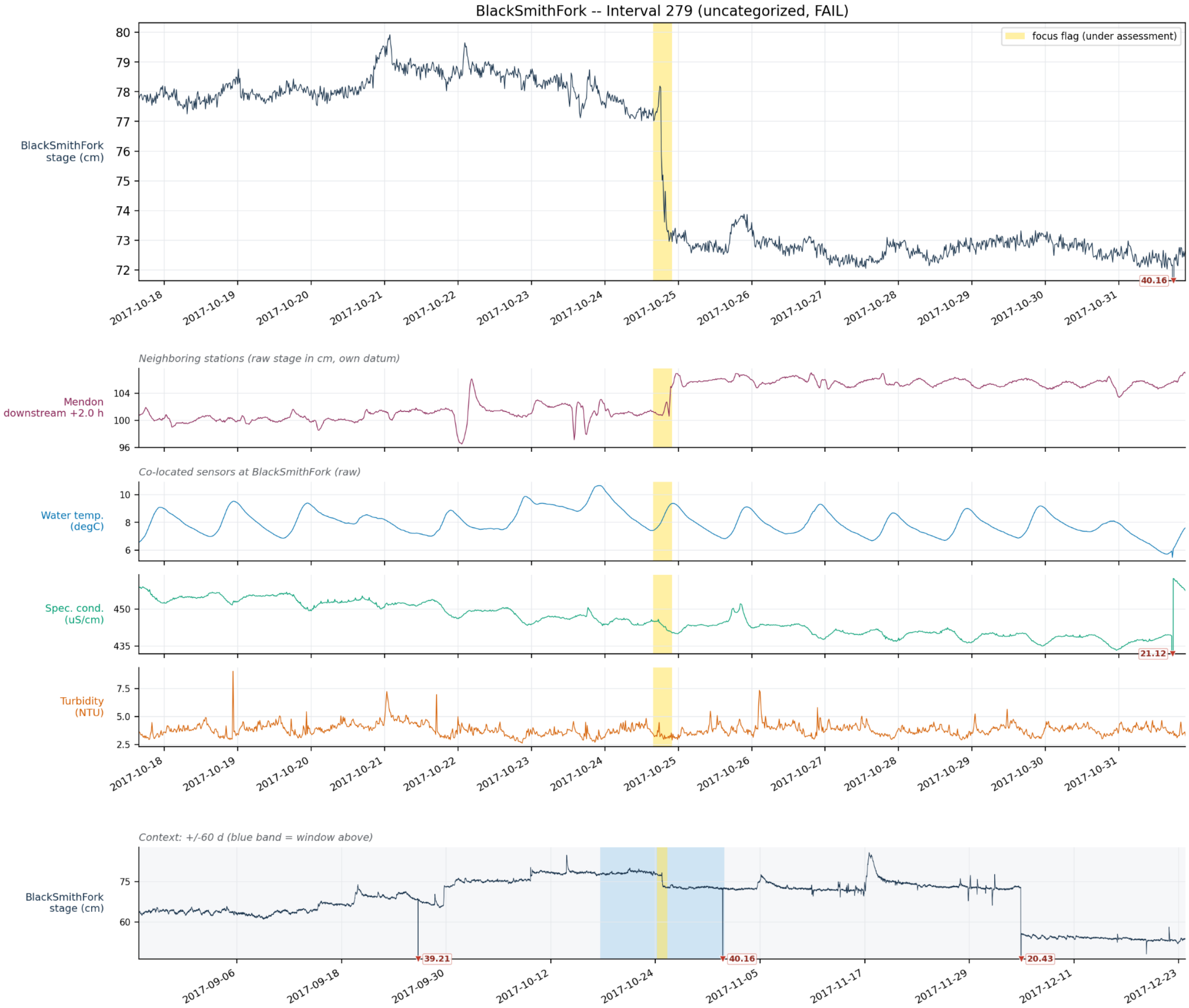

**[Supplementary Figure S12]** *Candidate flag at BlackSmithFork (2017-10-24 15:45–21:45 UTC), unanimously classified by agents as a micro-scale EVENT. All three inspectors noted that the ~4.7 cm stepped stage drawdown (77.5 to 72.8 cm) transitions across multiple 15-minute timesteps while preserving natural water-surface micro-variance under dry ERA5 conditions (0.0 mm precipitation). Co-located water temperature (~7.4–9.4 °C), specific conductance (~445 μS/cm), and turbidity remain smooth and uncorrupted. Based on this, agents ruled out ice, sensor pull-outs, or electronic recalibration, interpreting the transition as an autumn canal or headgate operation (note that the concurrent ~5 cm raw step rise at downstream Mendon reflects a +6.7 cm field-maintenance datum shift masking a ~2–3 cm drop in corrected stage, which one of the three inspectors cited as a matching rise).*

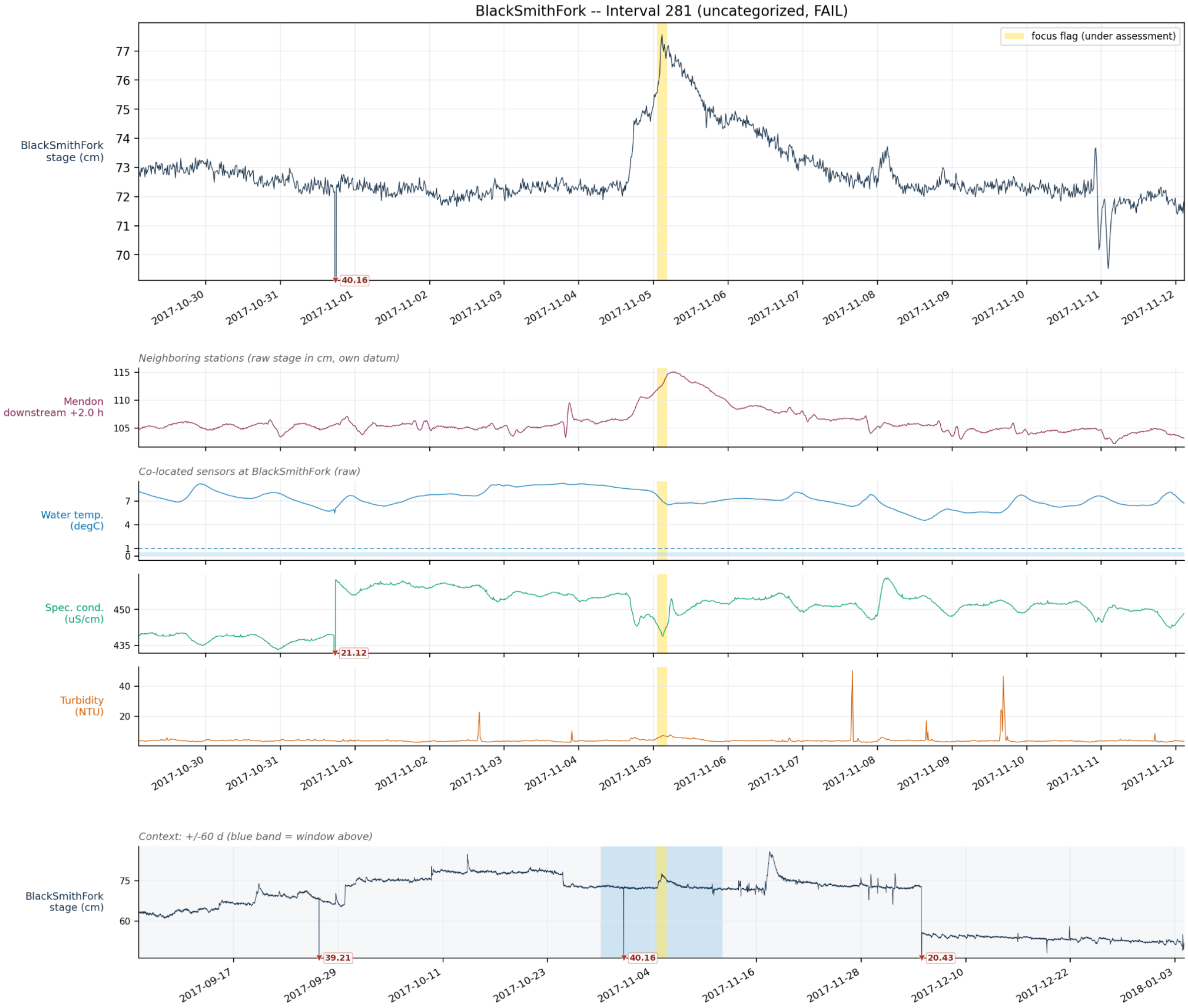

**[Supplementary Figure S13]** *Candidate flag at BlackSmithFork (2017-11-05 02:30–02:45 UTC), which two agents classified as a basin-wide macro-scale `EVENT` and the third inspector rated as `NONE` (unanimously rejecting `ARTIFACT`). All three inspectors recognized the 77.6 cm focus peak as the crest of a classic asymmetric storm-runoff hydrograph with a smooth multi-day recession, backed by 30.6 mm of regional ERA5 precipitation across November 4–5. Downstream Mendon mirrors the flood wave after the 2.0-hour travel lag, and co-located sensors corroborate stormwater runoff through a synchronous –17 μS/cm specific conductance dilution trough (456 to 439 μS/cm), a concurrent turbidity rise, and mild (~7.1 °C) water temperatures.*

### S8.3 Representative Full Time Series Visualizations Across Datasets

This subsection includes three figures (Supplementary Figures S14–S16), depicting two overview time series for each of the three evaluated datasets in the order presented in the main text (IOC, LRO, and GESLA4). Every figure shows two time series for two example stations of the dataset and accompanying agent assessments. Main plots illustrate multi-year records of the station as distributed in the respective dataset. The colored lines beneath indicate timestamps of final agent verdicts (`ARTIFACT`, `EVENT` or `NONE`), where each framed period or isolated bar indicates an assessed time window or time point. The joint presentation of representative time series across datasets is meant to convey the diversity of the assessed records.

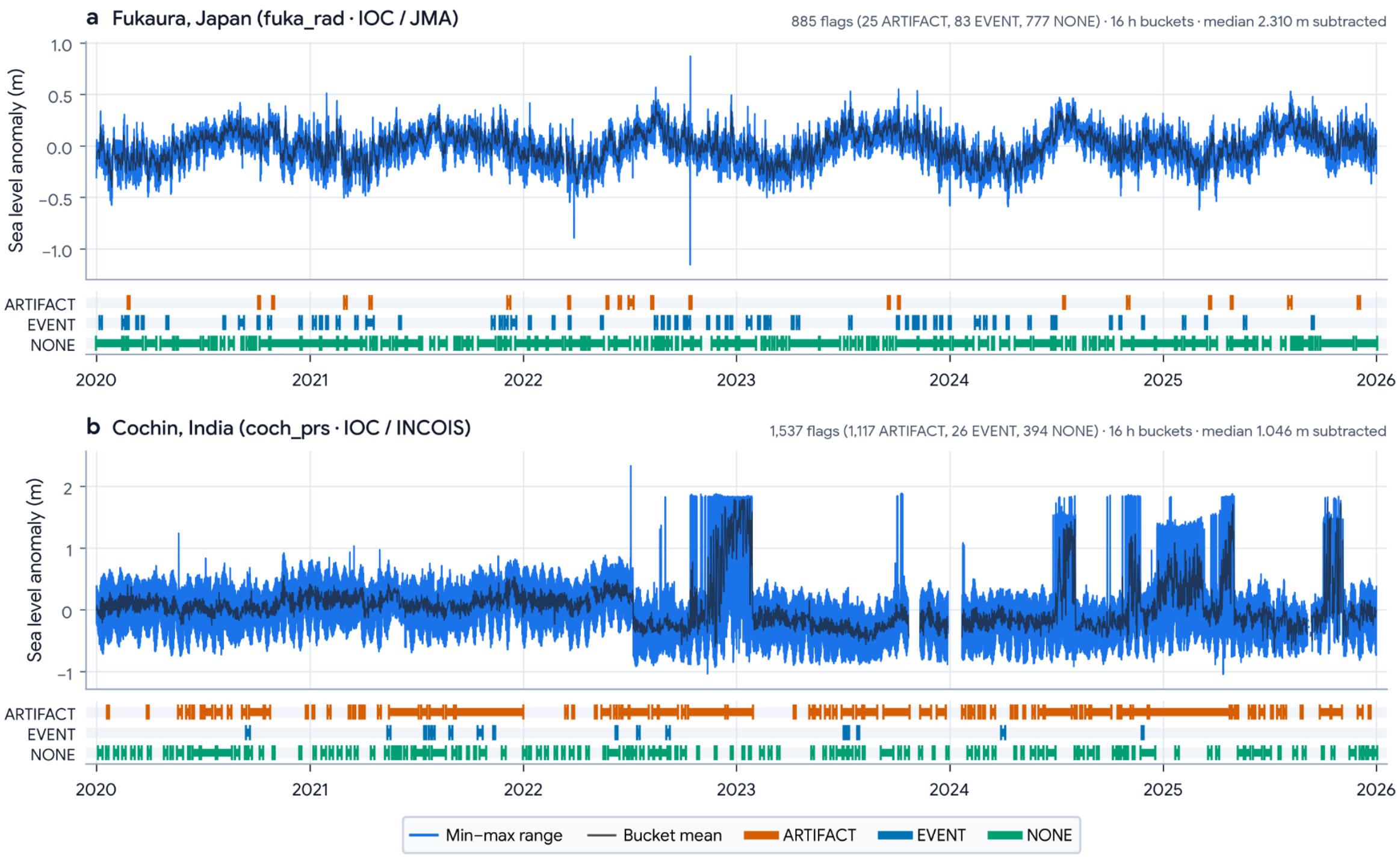

**[Supplementary Figure S14]** *Overview of time series and agent classifications for two real-time IOC tide gauges. The two visualized stations are Fukaura (a; Japan, Japan Meteorological Agency [JMA]) and Cochin (b; India, Indian National Centre for Ocean Information Services [INCOIS]). Note the differences in range and site-specific artifact characteristics. One-minute real-time data streams are delivered year-round under tight timelines and can thus exhibit particular sensitivity to demanding environmental conditions.*

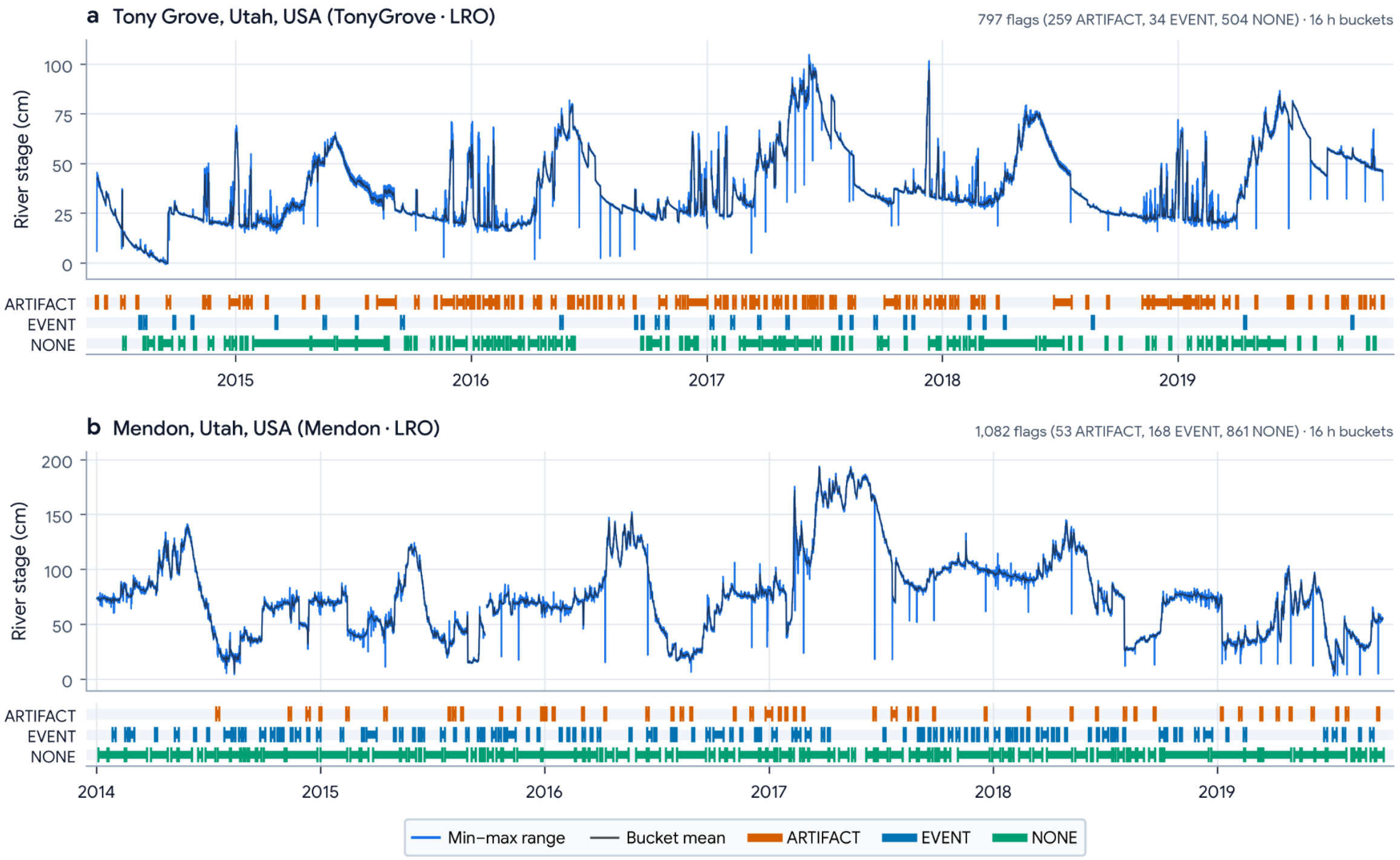

**[Supplementary Figure S15]** *Overview of raw time series and agent classifications for two LRO river gauges. The two visualized stations are Tony Grove (a; USA, LRO) and Mendon (b; USA, LRO). Note the differences in overall river stage dynamics and frequency of artifacts as well as occurrences of events. High-frequency river stage records are volatile, subject to seasonal forcing and environmental modulation.*

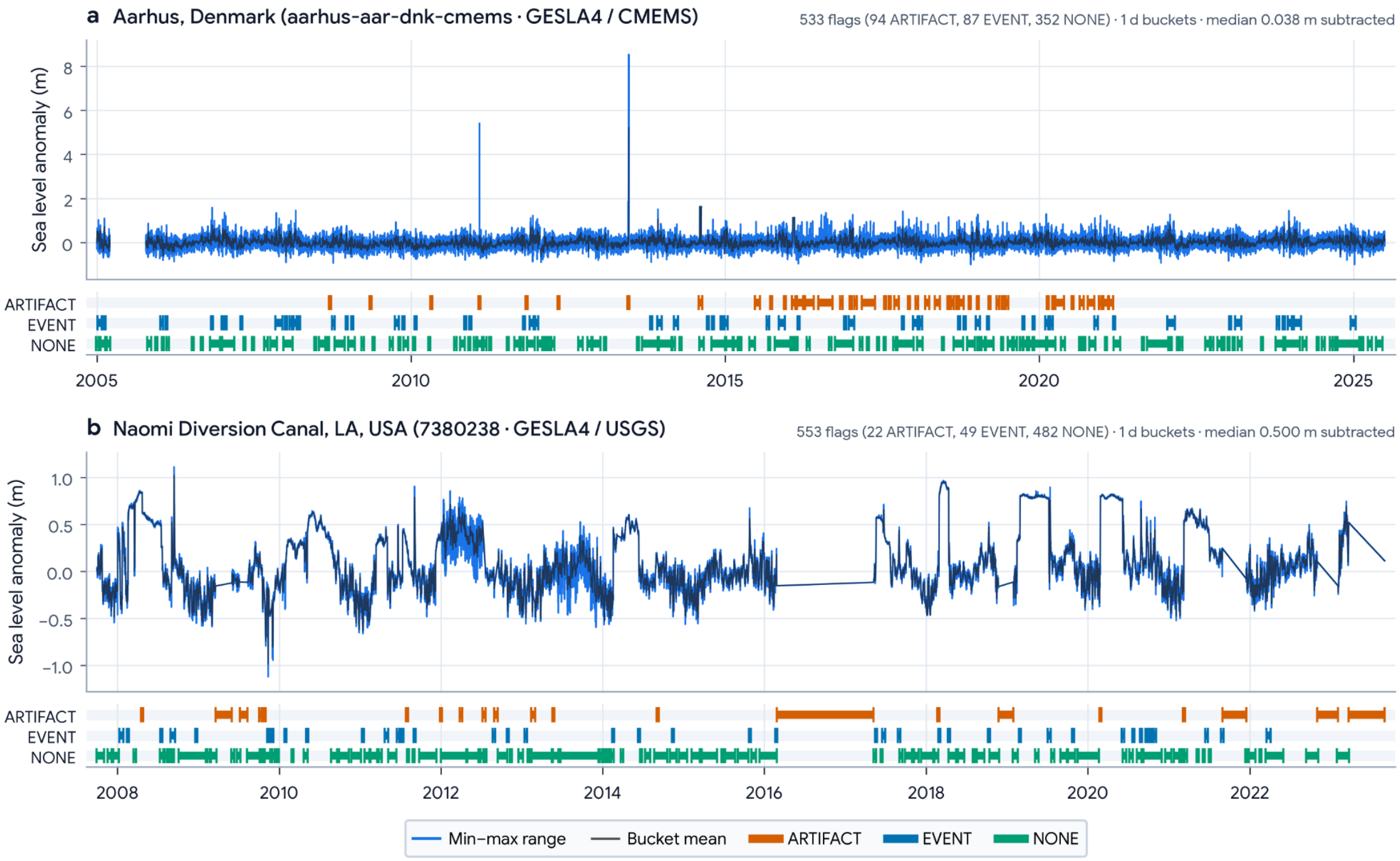

**[Supplementary Figure S16]** *Overview of time series and agent classifications for two multi-decadal GESLA4 sea level archive records. The two visualized stations are Aarhus (a; Denmark, Copernicus Marine Environment Monitoring Service [CMEMS]) and Naomi Diversion Canal (b; USA, U.S. Geological Survey [USGS]). Note the differences in range and site-specific artifact characteristics. The challenge of multi-decadal archives combining contributions across data providers is unifying different data handling practices, quality flag encoding formats and conventions.*